\documentclass[11pt]{article}

\usepackage[preprint]{acl}

\usepackage{times}
\usepackage{latexsym}
\usepackage{amsmath,amssymb,amsthm}

\theoremstyle{plain}          % 斜体正文：定理类结论
\newtheorem{theorem}{Theorem}
\newtheorem{proposition}{Proposition}
\newtheorem{lemma}{Lemma}

\theoremstyle{definition}     % 正体正文：假设、定义
\newtheorem{assumption}{Assumption}

\theoremstyle{remark}
\newtheorem{remark}{Remark}

\usepackage[T1]{fontenc}
\usepackage[utf8]{inputenc}

\usepackage{microtype}

\usepackage{inconsolata}

\usepackage{graphicx}

\usepackage{booktabs}  % 表 1、表 2 的 \toprule \midrule \bottomrule \cmidrule
\usepackage{xcolor}    % 表 2 里超过 δ 的违约率用 \textcolor{red}{...} 标红
\usepackage{graphicx}  % 插图；ACL 模板通常已加载，重复加载不影响

\usepackage{algorithm}
\usepackage{algpseudocode}

\usepackage{subcaption}
\usepackage{booktabs}   % \toprule \midrule \bottomrule
\usepackage{multirow}   % 合并的 LLM 单元格
\usepackage{xcolor}     % 红色（违反保证）
\usepackage{colortbl}   % Ours 行的灰底 \cellcolor
\usepackage{adjustbox}  % 表格过宽时自动缩到页宽
\usepackage{placeins}   % \FloatBarrier：实验部分的图表在 Conclusion 之前排完
\usepackage{pifont}
\usepackage{enumitem}
\newcommand{\fail}[1]{\underline{#1}\rlap{\kern0.6pt\raisebox{-0.55ex}{\scalebox{0.5}{\ding{55}}}}}
\definecolor{methEst}{HTML}{ECECEC}
\definecolor{methConf}{HTML}{E6E3F6}
\definecolor{methOracle}{HTML}{FCE8D5}
\definecolor{methOurs}{HTML}{F9DADB}
\definecolor{oursRow}{HTML}{EAF1FA}
\newlength{\methw}
\newcommand{\methbox}[2]{{\setlength{\fboxsep}{1pt}\colorbox{#1}{\makebox[\methw][l]{\vphantom{Ag}#2}}}}
\usepackage{tcolorbox}
\tcbuselibrary{listings,breakable}
\newtcblisting{promptbox}[1][]{listing only,breakable,colback=gray!4,colframe=gray!55,boxrule=0.5pt,arc=2pt,left=3pt,right=3pt,top=2pt,bottom=2pt,fonttitle=\bfseries\scriptsize,coltitle=black,colbacktitle=gray!18,toptitle=1pt,bottomtitle=1pt,listing options={basicstyle=\ttfamily\scriptsize,breaklines=true,breakindent=0pt,columns=fullflexible,keepspaces=true},#1}
\definecolor{viol}{HTML}{C62828}
    \title{Score-Stratified Risk Control for Large Language Models under Distribution Shift}

\author{
 \textbf{Yuanchang Ye\textsuperscript{1}},
 \textbf{Zhiyuan Wang\textsuperscript{2}},
 \textbf{Hao Cheng\textsuperscript{3}},
 \textbf{Weiyu Chen\textsuperscript{4}},\\
 \textbf{Bhavya Kailkhura\textsuperscript{5}},
 \textbf{Yu Liu\textsuperscript{1,*}},
 \textbf{Kaidi Xu\textsuperscript{2,4,*}}
\\
 \textsuperscript{1}National University of Singapore,
 \textsuperscript{2}City University of Hong Kong,\\
 \textsuperscript{3}Hong Kong University of Science and Technology,\\
 \textsuperscript{4}Hong Kong Institute of AI for Science,\\
 \textsuperscript{5}Lawrence Livermore National Laboratory
\\
 \small{
   \textbf{*Correspondence:}
    \href{mailto:yu_liu@nus.edu.sg}{yu\_liu@nus.edu.sg}, \href{mailto:kaidixu@cityu.edu.hk}{ kaidixu@cityu.edu.hk}
 }
}

\begin{document}
\maketitle

\begin{abstract}
Risk guarantees for selective prediction in large language models (LLMs) may fail under distribution shift, even when the conditional error rate at each uncertainty score remains unchanged. 
Yet existing approaches often depend on density ratio estimation, whose errors can compromise risk guarantees or substantially reduce acceptance. 
We propose Score-Stratified Risk Control (S\textsuperscript{2}RC), a framework that transfers risk guarantees using labeled calibration data and unlabeled target scores without estimating a continuous density ratio. Our key insight is that the ordering of uncertainty scores enables risk transfer even when score distributions shift within individual bins. 
Specifically, S\textsuperscript{2}RC bounds the error rate of each target bin using the calibration error rate of the next higher bin and aggregates these bounds according to target bin frequencies. Under a shared, nondecreasing conditional error function, we establish finite-sample, high-probability guarantees on target selective risk and quantify their degradation when this assumption fails. Across five question-answering benchmarks and 13 LLMs, S\textsuperscript{2}RC satisfies the empirical risk criterion in all evaluated semi-synthetic settings and achieves the highest acceptance among eligible deployable methods in 81\% of 429 rank-tilt settings.
\end{abstract}

%Introduction
\section{Introduction}

\begin{figure}[t]
\centering
\includegraphics[width=\columnwidth]{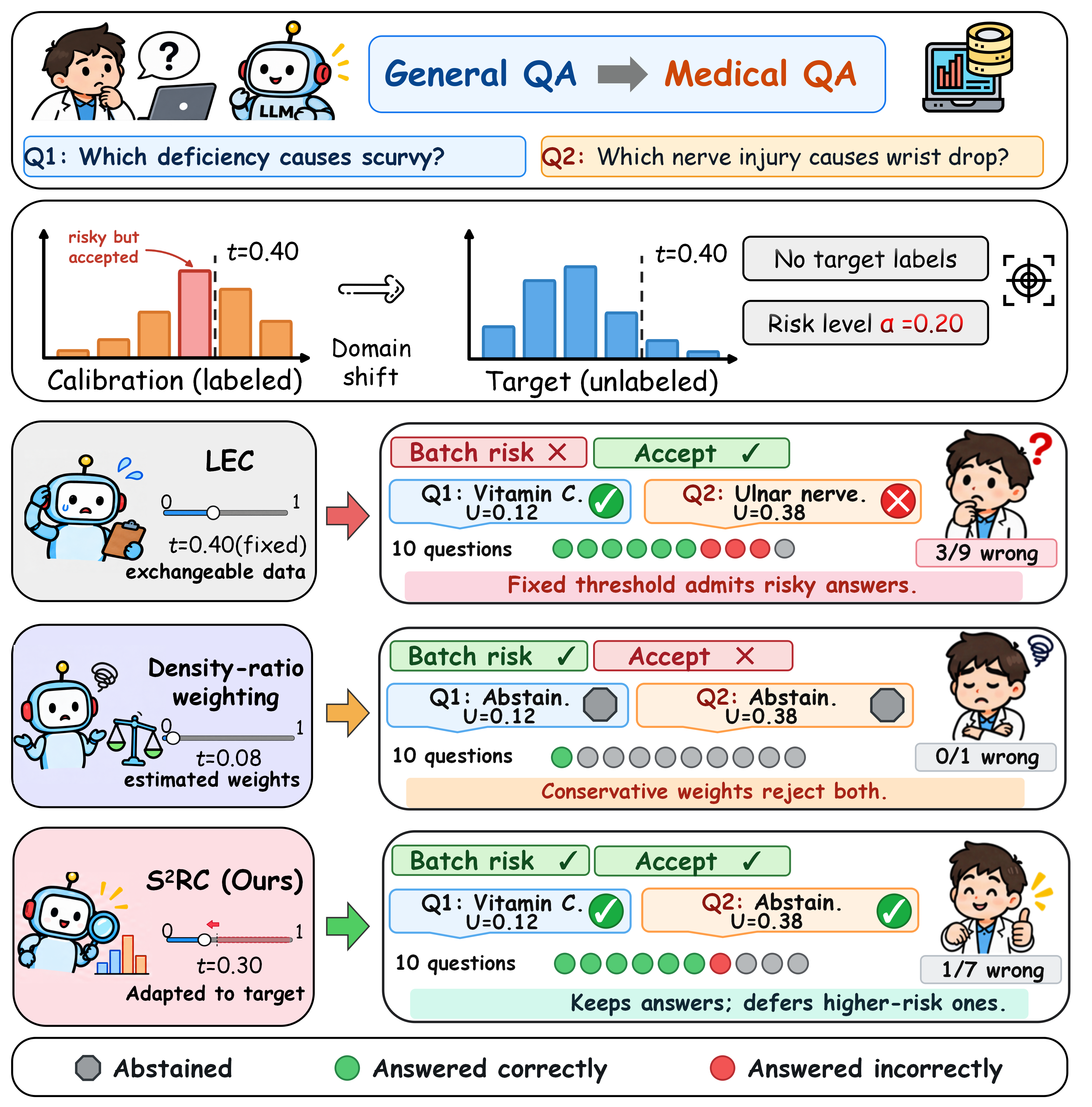}
\caption{Selective prediction under uncertainty score shift. A fixed threshold can violate the risk budget, while density ratio estimation can lead to excessive abstention. S\textsuperscript{2}RC adapts the threshold using unlabeled target scores. Green, red, and gray circles represent correct answers, incorrect answers, and abstentions, respectively.}
\label{fig:motivation}
\end{figure}

Despite the strong performance across open-ended generation and domain-specific reasoning~\citep{touvron2023llamaopenefficientfoundation,bai2023qwentechnicalreport,singhal2025toward}, large language models (LLMs) can produce plausible yet incorrect responses~\citep{10.1145/3703155,farquhar2024detecting}. To mitigate this risk, selective prediction allows LLMs to abstain from answering when their predictions are uncertain~\citep{geifman2017selective}. In practice, uncertainty estimation assigns each response a score reflecting its likelihood of being incorrect~\citep{WANG2025109553,duan-etal-2024-shifting,10.1145/3744238}, and responses whose scores exceed a predefined threshold are withheld or referred for human review~\citep{wen-etal-2025-know}. 
A central challenge is to calibrate this threshold to control the error rate among accepted responses while answering as many queries as possible. 
This issue becomes particularly pronounced when the distribution of queries changes between calibration and deployment.

Under exchangeability between calibration and test examples, existing risk control methods, such as LEC~\citep{wang2026lec,wang2026stability}, use labeled calibration data to select an abstention threshold that controls the error rate among accepted responses at a user-specified level~\citep{bates2021distribution,angelopoulos2025learntest}. However, queries at deployment may originate from different domains~\citep{seegmiller-preum-2026-measuring}, inducing a shift in the distribution of uncertainty scores that violates exchangeability~\citep{tibshirani2019covariate,barber2023beyond}. Crucially, even when the conditional error rate at each score remains unchanged, a shift in the score distribution among accepted responses can increase selective risk. As Figure~\ref{fig:motivation} illustrates, a model calibrated on general questions may encounter more medical questions near the abstention threshold, where errors are more frequent. Consequently, the original threshold may no longer satisfy the risk requirement~\citep{almeida2025highprobability,bakman-etal-2025-reconsidering,salem2026hierarchicalgroupconditionalconformalrisk}.

To account for this shift, existing approaches reweight calibration examples by the density ratio between the target and calibration distributions~\citep{tibshirani2019covariate,almeida2025highprobability}. With the true ratio, weighted conformal selection controls the expected fraction of errors among selected examples in finite samples~\citep{jin2026modelfree}. However, estimating this ratio is challenging for high-dimensional text inputs~\citep{NEURIPS2025_17aa7069,lin2026domainshiftaware}. Estimation errors can weaken risk guarantees~\citep{jin2026modelfree}, some of which hold only asymptotically~\citep{bai2026score}. Even for scalar uncertainty scores, large weights can widen confidence bounds and substantially reduce acceptance (Table~\ref{tab:main-weights}). This raises a natural question: \emph{Can we control target risk in finite samples while maintaining high acceptance without estimating a continuous density ratio?}

To address this question, we propose Score-Stratified Risk Control (S\textsuperscript{2}RC), which partitions uncertainty scores into ordered bins and estimates their target frequencies from unlabeled scores. Simply reweighting calibration error rates by these frequencies can underestimate target risk, as the score distribution may shift even within each bin. To overcome this limitation, we introduce \emph{one-bin-forward risk transfer}. When both domains share a nondecreasing conditional error function, the calibration error rate in the next higher bin upper-bounds the target error rate in the current bin. Aggregating these bounds by target frequencies and accounting for sampling uncertainty in both domains, S\textsuperscript{2}RC selects the largest threshold whose risk upper bound does not exceed $\alpha$. Our contributions are summarized as follows:
\begin{itemize}
\item We introduce one-bin-forward risk transfer, which exploits the ordering of uncertainty scores to control target risk without estimating a continuous density ratio.
\item We establish a finite-sample, high-probability guarantee on target selective risk and quantify its degradation under violations of risk invariance or monotonicity.
\item Across five QA datasets and 13 LLMs, S\textsuperscript{2}RC satisfies the empirical risk criterion in all evaluated semi-synthetic settings and achieves the highest acceptance among eligible deployable methods in 81\% of 429 rank-tilt settings.
\end{itemize}

%Related Work
\section{Related Work}
\label{sec:Related Work}

\noindent \textbf{Risk-Controlled Selective Prediction.}
    Selective prediction improves reliability by abstaining on uncertain inputs at the cost of reduced coverage~\citep{geifman2017selective}. Risk-controlling prediction sets, Learn-then-Test, and conformal risk control provide finite-sample guarantees for a broad class of predictive risks~\citep{bates2021distribution,angelopoulos2025learntest,ICLR2024_f3549ef9}. For LLMs, these frameworks have been extended to uncertainty-based abstention, selective QA, alignment, human-agreement judging, routing, and cascaded generation~\citep{wang2025sconu,wang2026coin,gui2024conformal,ICLR2025_08dabd53,wang2026lec,jia2026balancerag}. However, guarantees established under exchangeability may fail to transfer when the distribution of uncertainty scores changes at deployment.

\noindent \textbf{Risk Control Under Distribution Shift.}
To relax the exchangeability assumption underlying classical conformal guarantees~\citep{angelopoulos2024theoretical}, prior work has developed weighted conformal prediction~\citep{tibshirani2019covariate,lin2026domainshiftaware} and extensions to nonexchangeable data and selective inference~\citep{barber2023beyond,jin2026modelfree}. Importance weighting also enables high-probability and selective conformal risk control under covariate shift~\citep{almeida2025highprobability,bai2026score}. However, finite-sample validity with estimated density ratios remains unresolved in the original conformal risk control framework~\citep{ICLR2024_f3549ef9}, while recent coverage guarantees require bounded density ratios~\citep{liu2026certifyrefusecrossmodelmap}. Group-conditional methods instead control risk within predefined groups~\citep{10.1093/jrsssb/qkaf008,NEURIPS2024_d02ff1ae,salem2026hierarchicalgroupconditionalconformalrisk}, but shifts within groups can still invalidate risk transfer.

In this work, S\textsuperscript{2}RC combines post-stratification with one-bin-forward risk transfer~\citep{10.2307/2344652}. By exploiting the ordering of uncertainty scores, it accounts for within-bin shifts and provides finite-sample risk guarantees without estimating a continuous density ratio.

%Methodology
\section{Methodology}

\subsection{Problem Setup}
\label{sec:setup}

\noindent \textit{Selective Prediction with LLMs.}
Given an input prompt, a pretrained LLM generates an answer with a scalar uncertainty estimate \(U\), where higher values indicate greater uncertainty. For a threshold \(t\), we accept the answer if \(U\le t\) and abstain otherwise. Let \(E\in\{0,1\}\) denote the error indicator, with \(E=1\) if the answer is incorrect according to the task-specific evaluation criterion.

Let \(P_{\mathrm{cal}}\) and \(P_{\mathrm{test}}\) denote the calibration and target distributions of \((U,E)\), respectively. Under distribution shift, their score marginals \(P^U_{\mathrm{cal}}\) and \(P^U_{\mathrm{test}}\) may differ. We observe two independent samples: \(n\) labeled calibration pairs \(\mathcal D_{\mathrm{cal}}=\{(U_i,E_i)\}_{i=1}^n\) drawn i.i.d.\ from \(P_{\mathrm{cal}}\) and \(m\) unlabeled target scores \(\mathcal D_{\mathrm{test}}=\{U'_j\}_{j=1}^m\) drawn i.i.d.\ from \(P^U_{\mathrm{test}}\).

\noindent \textit{PAC-Style Target Risk Control.}
Our objective is to maximize acceptance while controlling the error rate among accepted answers in the target population. Let \(\mu(t)=P_{\mathrm{test}}(U\le t,E=1)\) denote the probability of accepting an incorrect answer and \(\nu(t)=P_{\mathrm{test}}(U\le t)\) the acceptance rate. For \(\nu(t)>0\), we define the target selective risk as
\begin{equation}
R_{\mathrm{test}}(t)
=P_{\mathrm{test}}(E=1\mid U\le t)
=\frac{\mu(t)}{\nu(t)}.
\label{eq:accepted-risk}
\end{equation}
Let \(R_{\mathrm{test}}(t)=0\) when \(\nu(t)=0\). This risk measures the probability that an accepted answer to a fresh target query is incorrect.

Given a risk level \(\alpha\in(0,1)\) and failure probability \(\delta\in(0,1)\), we seek a data-dependent threshold \(\widehat t\) satisfying
\begin{equation}
\Pr\!\left(R_{\mathrm{test}}(\widehat t)>\alpha\right)\le\delta.
\label{eq:guarantee}
\end{equation}
This probably approximately correct (PAC) guarantee~\citep{bates2021distribution} ensures that, with probability at least \(1-\delta\) over the samples used to select \(\widehat t\), the error rate among accepted target answers does not exceed \(\alpha\). If no threshold can be certified, we set \(\widehat t=-\infty\) and abstain on all queries.

\noindent \textbf{Risk Transfer Across Domains.}
The central challenge is that unlabeled target scores reveal the score distribution but cannot identify the conditional error rate \(r_d(u)=P_d(E=1\mid U=u)\), where \(d\in\{\mathrm{cal},\mathrm{test}\}\). Indeed, two target populations can have identical score distributions while all answers are correct in one and incorrect in the other. Without assumptions linking their conditional error rates to the calibration domain, satisfying~\eqref{eq:guarantee} for every target error law requires zero target acceptance with probability at least \(1-\delta\) (Proposition~\ref{prop:impossibility}). We therefore impose the following assumption.

\begin{assumption}[Score-Level Risk Invariance]
\label{assump:invariance}
For every score \(u\) in the common support of \(P^U_{\mathrm{cal}}\) and \(P^U_{\mathrm{test}}\), \(r_{\mathrm{cal}}(u)=r_{\mathrm{test}}(u)\).
\end{assumption}

The assumption allows uncertainty scores to occur with different frequencies across domains while preserving the error rate at each score. Yet the selective risk at a fixed threshold may still change as the distribution of scores within the accepted region shifts.
% Section~\ref{sec:oracle} first treats the ideal case of a known density ratio, Section~\ref{sec:poststrat} presents S\textsuperscript{2}RC for an unknown density ratio, and Section~\ref{sec:misspec} studies violations of the assumptions.

\subsection{Oracle: Risk Control with a Known Score Density Ratio}
\label{sec:oracle}

Under Assumption~\ref{assump:invariance}, changes in selective risk arise solely from shifts in the score distribution. We first consider an oracle setting in which the score density ratio is known, allowing us to correct for this shift through importance weighting. Before observing the calibration sample, we fix \(K\) candidate thresholds \(\Lambda=\{t_1,\ldots,t_K\}\) in increasing order.

\noindent \textbf{Weighted Risk Estimation.}
Suppose \(P^U_{\mathrm{test}}\ll P^U_{\mathrm{cal}}\) and the density ratio \(w^\star=\mathrm dP^U_{\mathrm{test}}/\mathrm dP^U_{\mathrm{cal}}\) is bounded above by \(B<\infty\). Reweighting calibration examples by \(w^\star\) recovers the target score distribution. Since the conditional error rate at each score remains unchanged, the same weighting recovers both quantities in~\eqref{eq:accepted-risk}:
\[
\begin{aligned}
\mu(t)&=\mathbb E_{\mathrm{cal}}[w^\star(U)\,\mathbf 1\{U\le t\}E],\\
\nu(t)&=\mathbb E_{\mathrm{cal}}[w^\star(U)\,\mathbf 1\{U\le t\}].
\end{aligned}
\]
We can therefore estimate the target error and acceptance probabilities using only labeled calibration data:
\begin{equation}
\begin{aligned}
\widehat\mu_w(t)&=\frac{1}{n}\sum_{i:\,U_i\le t}w^\star(U_i)E_i,\\
\widehat\nu_w(t)&=\frac{1}{n}\sum_{i:\,U_i\le t}w^\star(U_i).
\end{aligned}
\label{eq:weighted-estimates}
\end{equation}

\noindent \textbf{Upper Confidence Bound and Threshold Selection.}
To control target selective risk, we upper-bound \(\mu(t)\) and lower-bound \(\nu(t)\) simultaneously over all candidate thresholds. Since each summand in~\eqref{eq:weighted-estimates} lies in \([0,B]\), Hoeffding's inequality~\citep{hoeffding1963probability} and a union bound over the \(2K\) one-sided deviations yield a common confidence radius \(c_n=B\sqrt{\log(2K/\delta)/(2n)}\). The resulting weighted upper confidence bound (WUCB) is
\begin{equation}
  \mathrm{WUCB}(t)=\frac{\widehat\mu_w(t)+c_n}{\widehat\nu_w(t)-c_n},
  \label{eq:wucb}
\end{equation}
where \(\mathrm{WUCB}(t)=+\infty\) if \(\widehat\nu_w(t)\le c_n\). Since acceptance is nondecreasing in \(t\), selecting the largest threshold satisfying \(\mathrm{WUCB}(t)\le\alpha\) maximizes acceptance among certified candidates without requiring monotonicity of the risk. If no threshold qualifies, we abstain on all outputs.

\begin{theorem}[Risk Control with a Known Score Density Ratio]
\label{thm:oracle}
Suppose Assumption~\ref{assump:invariance} holds, \(P^U_{\mathrm{test}}\ll P^U_{\mathrm{cal}}\), and \(0\le w^\star(u)\le B\) for all \(u\). The threshold selected above from \(\mathcal D_{\mathrm{cal}}\) satisfies the PAC guarantee~\eqref{eq:guarantee}.
\end{theorem}

Theorem~\ref{thm:oracle} establishes that importance weighting enables finite-sample risk transfer. However, the true density ratio \(w^\star\) is generally unknown, and substituting an estimate can invalidate the guarantee. Moreover, the confidence radius grows linearly with \(B\), potentially reducing acceptance under substantial shifts. These limitations motivate S\textsuperscript{2}RC, which exploits the ordering of uncertainty scores to bound target risk directly from calibration errors and unlabeled target bin frequencies.

\subsection{\texorpdfstring{S\textsuperscript{2}RC}{S²RC}: Score-Stratified Risk Control}
\label{sec:poststrat}

To avoid estimating the continuous density ratio, S\textsuperscript{2}RC exploits the ordering of uncertainty scores to transfer risk across domains. The key idea is to estimate how frequently each score interval occurs in the target domain and use the next higher calibration interval to bound its error rate.

\noindent \textbf{Score Stratification.}
We draw an independent sample \(\mathcal D_{\mathrm{bin}}\) of i.i.d.\ unlabeled calibration scores from \(P^U_{\mathrm{cal}}\). Its distinct empirical quantiles at levels \(j/J_0\), \(j=1,\ldots,J_0-1\), partition the score space into \(J\le J_0\) ordered bins \(\mathcal B_j=(a_{j-1},a_j]\), with \(a_0=-\infty\) and \(a_J=+\infty\). We restrict candidate thresholds to \(\Lambda=\{a_1,\ldots,a_J\}\), so that \(t=a_k\) accepts the first \(k\) bins.

Let \(q_j=P^U_{\mathrm{test}}(\mathcal B_j)\) denote the target probability mass of bin \(j\), estimated by the fraction \(\widehat q_j\) of the \(m\) unlabeled target scores falling in that bin.

\noindent \textbf{One-Bin-Forward Risk Transfer.}
Let \(\rho_j\) denote the calibration error rate in bin \(j\) whenever it has positive calibration mass. A natural approach is to reweight each \(\rho_j\) by its corresponding target mass \(q_j\). However, score-level risk invariance does not imply bin-level risk invariance. A shift toward higher uncertainty scores within a bin can increase its average error rate even when the conditional error rate at every score remains unchanged. Consequently, same-bin reweighting can underestimate target risk even with infinitely many samples.

To address this limitation, we exploit the ordering of scores under the following assumption.

\begin{assumption}[Risk-Monotone Score]
\label{assump:monotone}
There exists a nondecreasing function \(r:\mathbb R\to[0,1]\) such that, for each \(d\in\{\mathrm{cal},\mathrm{test}\}\), \(r_d(u)=r(u)\) for \(P^U_d\)-almost every \(u\).
\end{assumption}

Since every score in \(\mathcal B_{j+1}\) exceeds every score in \(\mathcal B_j\), Assumption~\ref{assump:monotone} ensures that \(\rho_{j+1}\) upper-bounds the target error rate in \(\mathcal B_j\), regardless of how scores are distributed within either bin. We call this mechanism \emph{one-bin-forward risk transfer}. If the next bin has zero calibration mass or \(j=J\), we conservatively set \(\rho_{j+1}=1\). Aggregating these bounds over the accepted bins at \(t=a_k\) yields
\begin{equation}
\mu(t)\le\sum_{j\le k}q_j\rho_{j+1}.
\label{eq:forward-bound}
\end{equation}
For example, accepting the first two of three bins yields the bound \(q_1\rho_2+q_2\rho_3\). The target masses remain aligned with the accepted bins, while only the calibration error rates shift forward by one bin.

Let \(\widehat\rho_j\) denote the empirical error rate among labeled calibration examples in bin \(j\). We set \(\widehat\rho_j=1\) for empty calibration bins and \(\widehat\rho_{J+1}=1\). We estimate the upper bound in~\eqref{eq:forward-bound} and the target acceptance rate, respectively, by
\begin{equation}
\begin{aligned}
\widehat\mu(t)&=\sum_{j\le k}\widehat q_j\widehat\rho_{j+1},\\
\widehat\nu(t)&=\sum_{j\le k}\widehat q_j.
\end{aligned}
\label{eq:bin-estimates}
\end{equation}

\noindent \textbf{Upper Confidence Bound and Threshold Selection.}
Unlike the oracle estimator, \(\widehat\mu(t)\) depends on two sources of sampling uncertainty: calibration error rates and target bin frequencies. To account for both, we construct a correction \(\Delta_\mu(t)\) by applying Bernstein's inequality~\citep{boucheron2013concentration} in two stages. First, conditional on bin memberships and target scores, we bound the estimation error of the weighted calibration labels. Each label in bin \(j+1\) receives an equal share of \(\widehat q_j\), so the correction accounts for both the variance and the largest individual weight. Second, we bound the additional error from estimating target bin masses using unlabeled scores.

Since acceptance depends only on target scores, we obtain a one-sided Clopper--Pearson lower bound \(\widehat\nu(t)-\Delta_\nu(t)\) on \(\nu(t)\)~\citep{clopper1934use}. Combining these corrections yields the stratified weighted upper confidence bound
\begin{equation}
  \mathrm{WUCB}_{\mathrm{S}}(t)=\frac{\widehat\mu(t)+\Delta_\mu(t)}{\widehat\nu(t)-\Delta_\nu(t)},
  \label{eq:wucb-ps}
\end{equation}
which we set to \(+\infty\) when the denominator is nonpositive. Following Section~\ref{sec:oracle}, we select the largest \(t\in\Lambda\) satisfying \(\mathrm{WUCB}_{\mathrm{S}}(t)\le\alpha\), or abstain on all outputs if none qualifies.

\begin{theorem}[Score-Stratified Risk Control]
\label{thm:poststrat}
Suppose Assumption~\ref{assump:monotone} holds. Let \(\mathcal D_{\mathrm{cal}}\), \(\mathcal D_{\mathrm{test}}\), and \(\mathcal D_{\mathrm{bin}}\) be drawn independently as above. Construct the bins and \(\Lambda\) solely from \(\mathcal D_{\mathrm{bin}}\). Then the threshold selected using~\eqref{eq:wucb-ps} satisfies \(\Pr\!\left(R_{\mathrm{test}}(\widehat t)>\alpha\right)\le\delta\).
\end{theorem}

Conditional on \(\mathcal D_{\mathrm{bin}}\), the confidence bounds hold simultaneously over all candidate thresholds, ensuring validity after adaptive threshold selection. Averaging over \(\mathcal D_{\mathrm{bin}}\) yields the stated PAC guarantee. S\textsuperscript{2}RC thus achieves finite-sample risk control without knowledge of the density ratio or its global bound, relying instead on the shared risk ordering in Assumption~\ref{assump:monotone}. We next examine how departures from this assumption affect the guarantee.

\subsection{Risk Control under Assumption Violations}
\label{sec:misspec}

In practice, the conditional error rate at a given score may vary across domains, or higher uncertainty scores may correspond to lower error rates. While either violation can invalidate the forward bound in~\eqref{eq:forward-bound}, the sampling corrections in Theorem~\ref{thm:poststrat} remain valid for the transferred error mass \(\sum_{j\le k}q_j\rho_{j+1}\). The resulting degradation in risk control therefore depends on how much this quantity underestimates the true target error mass.

For \(t=a_k\) with \(\nu(t)>0\), we define the \emph{forward transfer excess} as
\begin{equation}
  \eta(t)=\frac{\max\{0,\,\mu(t)-\sum_{j\le k}q_j\rho_{j+1}\}}{\nu(t)}.
  \label{eq:forward-excess}
\end{equation}
We set \(\eta(t)=0\) when \(\nu(t)=0\). Taking the positive part after aggregation allows conservative bounds in some bins to offset underestimation in others. Normalizing by \(\nu(t)\) converts the residual error mass into an additive penalty on target selective risk.

\begin{theorem}[Graceful Degradation under Assumption Violations]
\label{thm:misspec}
Let the samples and bins be as in Theorem~\ref{thm:poststrat}, without Assumptions~\ref{assump:invariance} and~\ref{assump:monotone}. Then
\begin{equation}
  \Pr\!\left(R_{\mathrm{test}}(\widehat t)>\alpha+\eta(\widehat t)\right)\le\delta.
  \label{eq:misspec-guarantee}
\end{equation}
\end{theorem}

Theorem~\ref{thm:misspec} preserves the confidence level \(1-\delta\) while relaxing the risk bound by \(\eta(\widehat t)\). Under Assumption~\ref{assump:monotone}, \eqref{eq:forward-bound} implies \(\eta(t)=0\), recovering Theorem~\ref{thm:poststrat}. For natural shifts, we use target labels only after threshold selection to estimate the maximum excess across candidate thresholds. This diagnostic, \(\hat\eta\), supports sensitivity analysis and is distinct from the population excess \(\eta(\widehat t)\).

\noindent \textbf{Selective Prediction with an LLM.}
At deployment, S\textsuperscript{2}RC uses unlabeled target scores to select \(\widehat t\) and accepts subsequent answers whenever \(U\le\widehat t\), without retraining or target labels. Appendices~\ref{app:algorithm} and~\ref{app:proofs} provide the algorithm, confidence corrections, and proofs.

% Figures 2 and 3 are defined here so that they float to the top of the first Experiments page
\begin{figure*}[!t]
\centering
\newcommand{\fdrpanel}[3]{%
  \begin{subfigure}[t]{0.245\textwidth}
    \centering
    #1
    \caption{#3, \(\gamma=#2\)}
  \end{subfigure}}
\fdrpanel{\includegraphics[width=\linewidth]{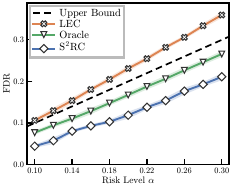}}{1}{Llama-3.1-8B}\hfill
\fdrpanel{\includegraphics[width=\linewidth]{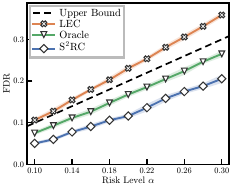}}{1}{Meta-Llama-3-8B}\hfill
\fdrpanel{\includegraphics[width=\linewidth]{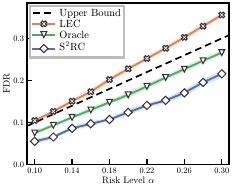}}{1}{Qwen2-7B}\hfill
\fdrpanel{\includegraphics[width=\linewidth]{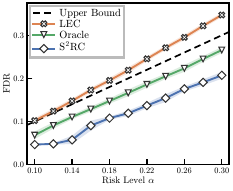}}{1}{Qwen2.5-3B}\\[2pt]
\fdrpanel{\includegraphics[width=\linewidth]{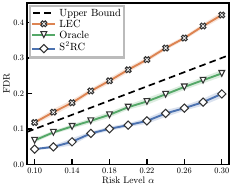}}{2}{Llama-3.1-8B}\hfill
\fdrpanel{\includegraphics[width=\linewidth]{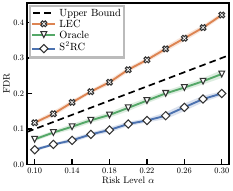}}{2}{Meta-Llama-3-8B}\hfill
\fdrpanel{\includegraphics[width=\linewidth]{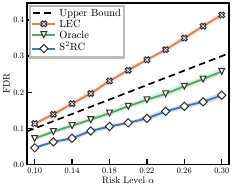}}{2}{Qwen2-7B}\hfill
\fdrpanel{\includegraphics[width=\linewidth]{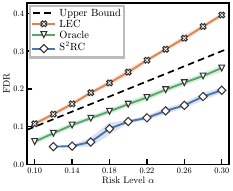}}{2}{Qwen2.5-3B}\\[2pt]
\fdrpanel{\includegraphics[width=\linewidth]{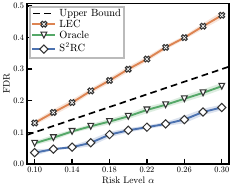}}{3}{Llama-3.1-8B}\hfill
\fdrpanel{\includegraphics[width=\linewidth]{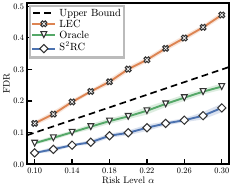}}{3}{Meta-Llama-3-8B}\hfill
\fdrpanel{\includegraphics[width=\linewidth]{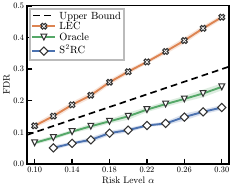}}{3}{Qwen2-7B}\hfill
\fdrpanel{\includegraphics[width=\linewidth]{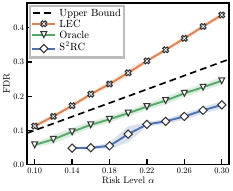}}{3}{Qwen2.5-3B}
\caption{Mean selective risk on MMLU under rank tilts \(\gamma=1,2,3\) (top to bottom). Shading indicates \(\pm1\) standard deviation over certified trials (at least 100 of 200). The dashed line marks \(\alpha\). Oracle uses a Bernstein bound.}
\label{fig:fdr-grid}

\end{figure*}

%Experiment
\section{Experiments}
\label{sec:experiments}

\begin{table*}[t]
\centering
\small
\setlength{\tabcolsep}{4.6pt}
\renewcommand{\arraystretch}{0.95}
\begin{adjustbox}{max width=\linewidth}
\begin{tabular}{@{}c@{\hspace{5pt}}llccccccccccc}
\toprule
 & \textbf{LLMs} & \textbf{Methods} / $\alpha$ & \textbf{0.10} & \textbf{0.12} & \textbf{0.14} & \textbf{0.16} & \textbf{0.18} & \textbf{0.20} & \textbf{0.22} & \textbf{0.24} & \textbf{0.26} & \textbf{0.28} & \textbf{0.30} \\
\midrule
\multirow{8}{*}{\rotatebox[origin=c]{90}{\textbf{CommonsenseQA}}} & \multirow{4}{*}{Qwen2.5-14B} & \methbox{methEst}{Est-logistic} & -- & 0.2 & 3.1 & 5.0 & 7.7 & 9.8 & 11.4 & 13.7 & 15.9 & 17.5 & 19.9 \\
 &  & \methbox{methConf}{WCS} & \fail{19.0} & \fail{22.6} & \fail{25.2} & \fail{28.0} & \fail{30.8} & \fail{33.4} & \fail{36.3} & \fail{39.8} & \fail{43.4} & 46.5 & 49.4 \\
 &  & \methbox{methOurs}{S\textsuperscript{2}RC} & \cellcolor{oursRow}\textbf{34.7} & \cellcolor{oursRow}\textbf{41.2} & \cellcolor{oursRow}\textbf{46.5} & \cellcolor{oursRow}\textbf{51.3} & \cellcolor{oursRow}\textbf{56.1} & \cellcolor{oursRow}\textbf{60.8} & \cellcolor{oursRow}\textbf{65.0} & \cellcolor{oursRow}\textbf{70.0} & \cellcolor{oursRow}\textbf{75.7} & \cellcolor{oursRow}\textbf{81.4} & \cellcolor{oursRow}\textbf{87.9} \\
\cmidrule[0.25pt]{3-14}
 &  & \methbox{methOracle}{\textit{Oracle}} & 43.6 & 49.9 & 55.1 & 60.9 & 65.7 & 70.3 & 76.6 & 82.5 & 88.9 & 95.7 & 100.0 \\
\cmidrule(lr){2-14}
 & \multirow{4}{*}{OpenChat-3.5} & \methbox{methEst}{Est-logistic} & -- & -- & 0.3 & 1.0 & 6.4 & 14.5 & 28.9 & 46.2 & 58.5 & 69.1 & 79.1 \\
 &  & \methbox{methConf}{WCS} & 21.9 & 24.5 & 27.1 & 29.8 & 32.4 & 33.9 & 35.3 & 36.9 & 38.4 & 39.7 & 41.3 \\
 &  & \methbox{methOurs}{S\textsuperscript{2}RC} & \cellcolor{oursRow}\textbf{31.1} & \cellcolor{oursRow}\textbf{35.5} & \cellcolor{oursRow}\textbf{41.4} & \cellcolor{oursRow}\textbf{45.9} & \cellcolor{oursRow}\textbf{51.1} & \cellcolor{oursRow}\textbf{54.8} & \cellcolor{oursRow}\textbf{59.2} & \cellcolor{oursRow}\textbf{64.7} & \cellcolor{oursRow}\textbf{69.9} & \cellcolor{oursRow}\textbf{76.2} & \cellcolor{oursRow}\textbf{82.3} \\
\cmidrule[0.25pt]{3-14}
 &  & \methbox{methOracle}{\textit{Oracle}} & 38.5 & 45.0 & 49.9 & 55.2 & 59.8 & 65.2 & 70.6 & 76.6 & 83.4 & 89.2 & 95.3 \\
\midrule
\multirow{8}{*}{\rotatebox[origin=c]{90}{\textbf{MMLU}}} & \multirow{4}{*}{Qwen2.5-32B} & \methbox{methEst}{Est-logistic} & -- & 2.4 & 6.8 & 10.8 & 15.3 & 21.7 & 30.1 & 37.6 & 44.6 & 51.9 & 60.4 \\
 &  & \methbox{methConf}{WCS} & 1.0 & 7.6 & 22.4 & 30.6 & 33.7 & 37.0 & 41.7 & 46.2 & 50.0 & 52.6 & 54.3 \\
 &  & \methbox{methOurs}{S\textsuperscript{2}RC} & \cellcolor{oursRow}\textbf{42.8} & \cellcolor{oursRow}\textbf{47.8} & \cellcolor{oursRow}\textbf{50.1} & \cellcolor{oursRow}\textbf{54.5} & \cellcolor{oursRow}\textbf{57.7} & \cellcolor{oursRow}\textbf{60.0} & \cellcolor{oursRow}\textbf{64.6} & \cellcolor{oursRow}\textbf{68.3} & \cellcolor{oursRow}\textbf{73.8} & \cellcolor{oursRow}\textbf{78.7} & \cellcolor{oursRow}\textbf{83.3} \\
\cmidrule[0.25pt]{3-14}
 &  & \methbox{methOracle}{\textit{Oracle}} & 50.8 & 54.1 & 58.6 & 61.8 & 65.7 & 70.1 & 75.2 & 80.3 & 84.9 & 90.7 & 97.9 \\
\cmidrule(lr){2-14}
 & \multirow{4}{*}{Qwen2.5-14B} & \methbox{methEst}{Est-logistic} & -- & 0.2 & 4.9 & 10.0 & 15.2 & 19.6 & 27.4 & 34.8 & 43.2 & 49.3 & 56.3 \\
 &  & \methbox{methConf}{WCS} & 7.2 & 10.8 & 15.4 & 21.2 & 27.7 & 30.7 & 33.1 & 35.5 & 38.1 & 40.9 & 44.5 \\
 &  & \methbox{methOurs}{S\textsuperscript{2}RC} & \cellcolor{oursRow}\textbf{30.6} & \cellcolor{oursRow}\textbf{35.0} & \cellcolor{oursRow}\textbf{40.3} & \cellcolor{oursRow}\textbf{45.0} & \cellcolor{oursRow}\textbf{47.1} & \cellcolor{oursRow}\textbf{50.4} & \cellcolor{oursRow}\textbf{54.2} & \cellcolor{oursRow}\textbf{56.9} & \cellcolor{oursRow}\textbf{60.2} & \cellcolor{oursRow}\textbf{65.2} & \cellcolor{oursRow}\textbf{69.6} \\
\cmidrule[0.25pt]{3-14}
 &  & \methbox{methOracle}{\textit{Oracle}} & 38.0 & 43.9 & 48.5 & 51.3 & 55.9 & 58.8 & 62.3 & 67.1 & 72.3 & 76.2 & 80.0 \\
\midrule
\multirow{8}{*}{\rotatebox[origin=c]{90}{\textbf{TriviaQA}}} & \multirow{4}{*}{Llama-3.1-70B} & \methbox{methEst}{Est-logistic} & 0.2 & 13.9 & 31.2 & 43.2 & 53.9 & 62.0 & 69.0 & 73.5 & 79.2 & 81.5 & 85.2 \\
 &  & \methbox{methConf}{WCS} & 8.9 & 15.1 & 20.9 & 26.7 & 30.7 & 33.9 & 37.2 & 40.8 & 43.4 & 45.1 & 46.8 \\
 &  & \methbox{methOurs}{S\textsuperscript{2}RC} & \cellcolor{oursRow}\textbf{59.9} & \cellcolor{oursRow}\textbf{68.7} & \cellcolor{oursRow}\textbf{76.1} & \cellcolor{oursRow}\textbf{84.3} & \cellcolor{oursRow}\textbf{89.0} & \cellcolor{oursRow}\textbf{91.6} & \cellcolor{oursRow}\textbf{94.4} & \cellcolor{oursRow}\textbf{94.5} & \cellcolor{oursRow}\textbf{99.6} & \cellcolor{oursRow}\textbf{100.0} & \cellcolor{oursRow}\textbf{100.0} \\
\cmidrule[0.25pt]{3-14}
 &  & \methbox{methOracle}{\textit{Oracle}} & 70.2 & 79.4 & 88.6 & 94.4 & 99.2 & 100.0 & 100.0 & 100.0 & 100.0 & 100.0 & 100.0 \\
\cmidrule(lr){2-14}
 & \multirow{4}{*}{Llama-3.1-8B} & \methbox{methEst}{Est-logistic} & -- & -- & -- & -- & -- & -- & -- & 0.5 & 13.9 & 30.1 & 39.3 \\
 &  & \methbox{methConf}{WCS} & \textbf{2.6} & \textbf{3.8} & 5.5 & 7.8 & 10.3 & 12.4 & 14.4 & 16.6 & 19.0 & 21.5 & 24.1 \\
 &  & \methbox{methOurs}{S\textsuperscript{2}RC} & \cellcolor{oursRow}-- & \cellcolor{oursRow}-- & \cellcolor{oursRow}\textbf{6.3} & \cellcolor{oursRow}\textbf{15.1} & \cellcolor{oursRow}\textbf{22.0} & \cellcolor{oursRow}\textbf{27.1} & \cellcolor{oursRow}\textbf{32.9} & \cellcolor{oursRow}\textbf{38.6} & \cellcolor{oursRow}\textbf{43.4} & \cellcolor{oursRow}\textbf{48.6} & \cellcolor{oursRow}\textbf{52.2} \\
\cmidrule[0.25pt]{3-14}
 &  & \methbox{methOracle}{\textit{Oracle}} & 8.8 & 15.2 & 21.6 & 27.1 & 33.3 & 39.2 & 44.4 & 50.1 & 54.8 & 58.4 & 63.3 \\
\bottomrule
\end{tabular}
\end{adjustbox}
\caption{Acceptance (\%) for two selected LLMs per benchmark at \(\gamma=2\). Bold marks the highest eligible acceptance, \ding{55} indicates risk violations, and a dash denotes acceptance below 0.05\%. Oracle is excluded from ranking.}
\label{tab:main-accept}
\end{table*}

\subsection{Experimental Settings}
\label{sec:exp-setup}

\noindent \textbf{Datasets and Models.} 
We evaluate S\textsuperscript{2}RC across 13 open-source instruction-tuned LLMs on four multiple-choice QA (MCQA) benchmarks, CommonsenseQA~\citep{talmor-etal-2019-commonsenseqa}, MMLU~\citep{hendrycks2021measuring}, MMLU-Pro~\citep{NEURIPS2024_ad236edc}, and MedMCQA~\citep{pmlr-v174-pal22a}, and open-ended TriviaQA~\citep{joshi-etal-2017-triviaqa}. We use normalized predictive entropy over answer options for MCQA~\citep{wang2026lec} and mean token entropy averaged over 20 sampled answers for TriviaQA~\citep{fadeeva-etal-2023-lm}.

\noindent \textbf{Distribution Shifts.}
Semi-synthetic shifts isolate the effect of score redistribution while preserving Assumption~\ref{assump:invariance} with known density ratios. Rank tilting increasingly favors uncertain questions as \(\gamma\) grows, while histogram matching induces nonmonotone density ratios. Natural shifts test robustness to changes in conditional error rates through transfer from MMLU to MMLU-Pro, medical MMLU to MedMCQA, and across held-out subjects within MMLU or MMLU-Pro.

\noindent \textbf{Baselines.}
LEC ignores distribution shift. Est-logistic, WCS~\citep{jin2026modelfree}, LTT-IW~\citep{almeida2025highprobability}, and SCoRE-SDR~\citep{bai2026score} use logistic density ratio estimates. WCS and SCoRE-SDR control FDR in expectation under their respective assumptions. Oracle uses the true density ratio as a nondeployable reference.

\noindent \textbf{Metrics and Protocol.}
We evaluate target risk~\citep{jin2026modelfree,gui2024conformal} and acceptance (\%)~\citep{wang2026lec,wang2026coin} on the full target population, assigning zero to both under complete abstention. A method passes if its risk exceeds \(\alpha\) in at most \(\delta=10\%\) of 200 trials in each evaluated population. We rank eligible deployable methods by mean acceptance, requiring at least 0.05\%. Each trial samples 5{,}000 binning scores, \(n=20{,}000\) labeled calibration data, and \(m=5{,}000\) unlabeled target scores with replacement. We set \(J_0=40\). Appendices~\ref{app:exp-details} and~\ref{app:more-results} provide further details.
\subsection{Risk Control under Covariate Shift}
\label{sec:exp-validity}

\begin{figure*}[t]
\centering
% #1 file in figure/theorem3/main, #2 model, #3 target, #4 eta_hat
\newcommand{\tpanel}[4]{%
  \begin{subfigure}[t]{0.245\textwidth}
    \centering
    #1
    \caption[#2]{\footnotesize #2\newline #3\(\hat\eta=#4\)}
  \end{subfigure}}
\tpanel{\includegraphics[width=\linewidth]{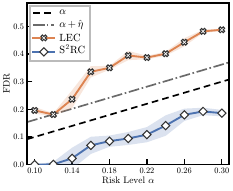}}{Llama-3.1-8B}{machine learning, }{0.06}\hfill
\tpanel{\includegraphics[width=\linewidth]{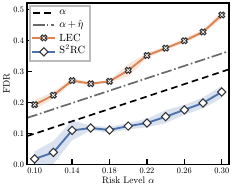}}{Meta-Llama-3-8B}{prof.\ accounting, }{0.06}\hfill
\tpanel{\includegraphics[width=\linewidth]{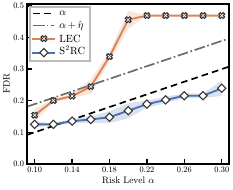}}{Qwen2.5-14B}{college chemistry, }{0.09}\hfill
\tpanel{\includegraphics[width=\linewidth]{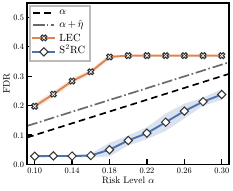}}{Qwen2.5-14B}{MedMCQA, }{0.04}
\caption{Mean selective risk (\(\pm1\) standard deviation) on selected MMLU subjects (a--c) and MedMCQA (d) over at least 100 certified trials. Dashed and dash-dotted lines indicate \(\alpha\) and \(\alpha+\hat\eta\), respectively.}
\label{fig:theorem3-natural}
\end{figure*}

\noindent \textbf{Statistical Validity.}
We first examine whether risk guarantees transfer as the score distribution shifts. As Figure~\ref{fig:fdr-grid} demonstrates, stronger rank tilts concentrate more accepted answers near the threshold, where error rates are higher. LEC ignores this redistribution and fails the empirical risk criterion in 81\% of 72 rank-tilt comparisons on MMLU and TriviaQA at \(\alpha=0.1,0.2,0.3\). 
By weighting forward-transferred risks according to target bin frequencies, S\textsuperscript{2}RC adapts to this redistribution as empirical error rates generally increase with uncertainty. Both S\textsuperscript{2}RC and Est-logistic pass in all reported semi-synthetic settings. Forward transfer can, however, introduce conservatism. On MMLU with Llama-3.1-8B at \(\gamma=2\) and \(\alpha=0.20\), S\textsuperscript{2}RC accepts 27.8\% of questions with mean FDR 0.111, compared with 34.9\% and 0.162 for Oracle.

\subsection{Acceptance under Valid Risk Control}
\label{sec:exp-acceptance}

\begin{table}[!t]
\centering
\small
\settowidth{\methw}{Est-logistic, cubic $\hat w$}
\setlength{\tabcolsep}{6pt}
\begin{adjustbox}{max width=\linewidth}
\begin{tabular}{lcccccc}
\toprule
 & \multicolumn{3}{c}{Tilt $\gamma=2$} & \multicolumn{3}{c}{Hist.\ match} \\
\cmidrule(lr){2-4}\cmidrule(lr){5-7}
\textbf{Methods} / $\alpha$ & \textbf{0.1} & \textbf{0.2} & \textbf{0.3} & \textbf{0.1} & \textbf{0.2} & \textbf{0.3} \\
\midrule
 \methbox{methEst}{Est-logistic, cubic $\hat w$} & -- & 12.7 & 48.6 & 2.8 & 20.2 & 28.8 \\
\methbox{methConf}{LTT-IW, cubic $\hat w$} & \fail{22.5} & \fail{42.2} & \fail{56.9} & \fail{24.9} & \fail{37.9} & \fail{39.8} \\
 \methbox{methOurs}{S\textsuperscript{2}RC} & \cellcolor{oursRow}\textbf{29.6} & \cellcolor{oursRow}\textbf{51.7} & \cellcolor{oursRow}\textbf{75.2} & \cellcolor{oursRow}\textbf{26.5} & \cellcolor{oursRow}\textbf{35.8} & \cellcolor{oursRow}\textbf{50.7} \\
\cmidrule[0.25pt]{1-7}
 \methbox{methConf}{\textit{LTT-IW, true $w^\star$}} & 22.2 & 37.4 & 53.4 & 30.1 & 40.4 & 40.8 \\
\bottomrule
\end{tabular}
\end{adjustbox}
\caption{Mean acceptance (\%) across six rank-tilt and five histogram-matching populations. Symbols follow Table~\ref{tab:main-accept}. Eligibility requires passing in every population. True weights are for reference only.}
\label{tab:main-weights}
\end{table}

\begin{table*}[t]
\centering
\small
\settowidth{\methw}{Est-logistic}
\setlength{\tabcolsep}{4.4pt}
\renewcommand{\arraystretch}{0.94}
\begin{adjustbox}{max width=\linewidth}
\begin{tabular}{@{}ll*{11}{c}@{}}
\toprule
\textbf{Transfer / LLM} & \textbf{Method} / $\alpha$ & \textbf{0.10} & \textbf{0.12} & \textbf{0.14} & \textbf{0.16} & \textbf{0.18} & \textbf{0.20} & \textbf{0.22} & \textbf{0.24} & \textbf{0.26} & \textbf{0.28} & \textbf{0.30} \\
\midrule
\multirow{3}{*}{\shortstack[l]{\textbf{MMLU $\to$ MMLU-Pro}\\Qwen2.5-32B}} & \methbox{methEst}{Est-logistic} & -- & -- & -- & -- & 2.2 & 15.3 & 29.2 & 37.4 & \fail{43.0} & \fail{49.2} & 53.7 \\
 & \methbox{methConf}{WCS} & 0.1 & 1.4 & 8.8 & 17.1 & 21.5 & 25.1 & 30.7 & 36.9 & 40.7 & 43.1 & 46.6 \\
 & \methbox{methOurs}{S\textsuperscript{2}RC} & \cellcolor{oursRow}\textbf{26.9} & \cellcolor{oursRow}\textbf{31.8} & \cellcolor{oursRow}\textbf{35.4} & \cellcolor{oursRow}\textbf{36.8} & \cellcolor{oursRow}\textbf{40.3} & \cellcolor{oursRow}\textbf{43.8} & \cellcolor{oursRow}\textbf{45.4} & \cellcolor{oursRow}\textbf{47.1} & \cellcolor{oursRow}\textbf{51.0} & \cellcolor{oursRow}\textbf{55.2} & \cellcolor{oursRow}\textbf{59.5} \\
\cmidrule(lr){1-13}
\multirow{3}{*}{\shortstack[l]{\textbf{MMLU medical $\to$ MedMCQA}\\Qwen2.5-14B}} & \methbox{methEst}{Est-logistic} & -- & -- & -- & -- & 0.2 & 0.8 & 2.1 & 4.7 & 9.9 & \fail{14.7} & \fail{20.2} \\
 & \methbox{methConf}{WCS} & -- & -- & -- & -- & -- & -- & -- & -- & -- & -- & -- \\
 & \methbox{methOurs}{S\textsuperscript{2}RC} & \cellcolor{oursRow}\textbf{5.8} & \cellcolor{oursRow}\textbf{6.5} & \cellcolor{oursRow}\textbf{9.5} & \cellcolor{oursRow}\textbf{12.4} & \cellcolor{oursRow}\textbf{18.0} & \cellcolor{oursRow}\textbf{26.0} & \cellcolor{oursRow}\textbf{31.4} & \cellcolor{oursRow}\textbf{38.5} & \cellcolor{oursRow}\textbf{46.9} & \cellcolor{oursRow}\textbf{55.4} & \cellcolor{oursRow}\textbf{61.9} \\
\cmidrule(lr){1-13}
\multirow{3}{*}{\shortstack[l]{\textbf{MMLU $\to$ formal logic}\\Qwen2.5-32B}} & \methbox{methEst}{Est-logistic} & -- & 1.0 & 2.2 & 5.4 & 6.9 & 10.6 & 15.1 & 19.7 & 25.4 & 31.6 & 37.8 \\
 & \methbox{methConf}{WCS} & 8.7 & 25.0 & 36.5 & 39.8 & 45.3 & 50.1 & 50.8 & 51.1 & 52.1 & 53.4 & 55.8 \\
 & \methbox{methOurs}{S\textsuperscript{2}RC} & \cellcolor{oursRow}\textbf{52.1} & \cellcolor{oursRow}\textbf{54.4} & \cellcolor{oursRow}\textbf{57.0} & \cellcolor{oursRow}\textbf{61.2} & \cellcolor{oursRow}\textbf{63.2} & \cellcolor{oursRow}\textbf{67.4} & \cellcolor{oursRow}\textbf{72.4} & \cellcolor{oursRow}\textbf{76.0} & \cellcolor{oursRow}\textbf{80.4} & \cellcolor{oursRow}\textbf{84.2} & \cellcolor{oursRow}\textbf{91.7} \\
\cmidrule(lr){1-13}
\multirow{3}{*}{\shortstack[l]{\textbf{MMLU-Pro $\to$ biology}\\Qwen2.5-32B}} & \methbox{methEst}{Est-logistic} & -- & -- & 39.7 & 65.1 & 67.7 & 71.2 & 73.1 & 76.2 & 79.3 & 84.9 & 91.7 \\
 & \methbox{methConf}{WCS} & \textbf{49.1} & 53.0 & 56.3 & 57.7 & 59.9 & 63.0 & 64.3 & 65.1 & 66.0 & 66.5 & 66.8 \\
 & \methbox{methOurs}{S\textsuperscript{2}RC} & \cellcolor{oursRow}40.1 & \cellcolor{oursRow}\textbf{58.8} & \cellcolor{oursRow}\textbf{66.4} & \cellcolor{oursRow}\textbf{71.2} & \cellcolor{oursRow}\textbf{74.6} & \cellcolor{oursRow}\textbf{79.2} & \cellcolor{oursRow}\textbf{83.1} & \cellcolor{oursRow}\textbf{86.8} & \cellcolor{oursRow}\textbf{90.5} & \cellcolor{oursRow}\textbf{95.0} & \cellcolor{oursRow}\textbf{98.2} \\
\bottomrule
\end{tabular}
\end{adjustbox}
\caption{Acceptance (\%) under four natural shifts at nominal level \(\alpha\). Bold marks the highest eligible acceptance. Symbols follow Table~\ref{tab:main-accept}.}
\label{tab:accept-natural-strict-main}
\end{table*}

\paragraph{Acceptance at Matched Risk Levels.}
We next examine whether risk control comes at the cost of excessive abstention. Table~\ref{tab:main-accept} highlights the two LLMs per benchmark where S\textsuperscript{2}RC leads most frequently at \(\gamma=2\), breaking ties by mean acceptance. This leads in 64 of 66 settings, achieving a median acceptance ratio of 0.85 relative to Oracle. On MMLU with Qwen2.5-32B at \(\alpha=0.20\), S\textsuperscript{2}RC accepts 60.0\% of questions versus 37.0\% for WCS. However, on TriviaQA with Llama-3.1-8B at \(\alpha\le0.12\), it abstains entirely while Oracle accepts up to 15.2\%. 
Across 13 model--benchmark pairs, three tilt strengths, and 11 risk levels, S\textsuperscript{2}RC leads in 346 of 429 settings. Est-logistic leads in 38, all under the weakest tilt, and WCS in 28. No deployable method qualifies in the remaining 17.

\paragraph{Benefits of Avoiding Density Ratio Estimation.}
Table~\ref{tab:main-weights} illustrates how density ratio estimation can compromise both validity and acceptance. LTT-IW passes with true weights but fails at every reported risk level with estimated weights. Under histogram matching at \(\alpha=0.10\) and \(0.20\), S\textsuperscript{2}RC achieves the highest eligible acceptance of 26.5\% and 35.8\%, respectively.
Est-logistic maintains validity but its confidence radius scales with the largest estimated weight. By directly estimating target bin masses, S\textsuperscript{2}RC avoids this global penalty. At \(\gamma=2\) and \(\alpha=0.20\), it achieves 51.7\% acceptance versus 12.7\% for Est-logistic and 37.4\% for LTT-IW with true weights. As \(\gamma\) increases from 1 to 3, acceptance drops from 63.5\% to 0.1\% for Est-logistic but only from 69.0\% to 36.9\% for S\textsuperscript{2}RC.

\paragraph{Label Efficiency and Correct Answers.}
On CommonsenseQA, S\textsuperscript{2}RC leads at \(\alpha=0.20,0.30\) with 2{,}000 calibration labels and at all three levels with 5{,}000. Without target labels, it often matches the acceptance of a Clopper--Pearson certificate using 500--1{,}000 target labels. At \(\gamma=2\) and \(\alpha=0.18\), its higher acceptance translates into 2{,}144 correct answers per 5{,}000 queries, compared with 350 for Est-logistic.

\subsection{Robustness under Natural Shifts}
\label{sec:exp-natural}

\noindent \textbf{Graceful Degradation.}
Unlike semi-synthetic shifts, natural shifts can violate risk invariance. Theorem~\ref{thm:misspec} quantifies the resulting degradation through the forward transfer excess at the selected threshold. For sensitivity analysis, we use target labels only after selection to estimate the maximum excess \(\hat\eta\) across thresholds.
On MMLU to MMLU-Pro transfer across 12 LLMs at \(\alpha=0.1,0.2,0.3\), S\textsuperscript{2}RC fails the empirical criterion in 64\% of settings at the nominal level \(\alpha\) but in none at the adjusted level \(\alpha+\hat\eta\). In the examples shown in Figure~\ref{fig:theorem3-natural}, mean FDR remains below the adjusted level for S\textsuperscript{2}RC but can exceed it for LEC. Across 377 natural shifts and 11 risk levels, S\textsuperscript{2}RC exceeds the adjusted level in at most 5\% of trials per setting. In comparison, LTT-IW and SCoRE-SDR fail the adjusted criterion in 15\%--61\% of evaluated settings across shift types.

\noindent \textbf{Acceptance under Nominal Risk Control.}
At the stricter nominal level \(\alpha\), S\textsuperscript{2}RC leads across all reported risk levels on three of the four transfers in Table~\ref{tab:accept-natural-strict-main}. At \(\alpha=0.20\), it accepts 67.4\% of formal logic questions versus 50.1\% for WCS. On MedMCQA, only S\textsuperscript{2}RC accepts answers at \(\alpha\le0.16\), while WCS leads on biology at \(\alpha=0.10\). Across 2{,}981 settings with eligible methods, WCS ranks first outright in 47\% and S\textsuperscript{2}RC in 28\%. In the 1{,}086 settings where S\textsuperscript{2}RC qualifies without winning outright, its median acceptance gap to the best eligible method is 5.8 percentage points.

%Conclusion
\section{Conclusion}
\label{sec:conclusion}

In this paper, we show that shifts in uncertainty scores can invalidate selective risk guarantees even when conditional error rates remain unchanged. To address this challenge, we introduce S\textsuperscript{2}RC, which exploits score ordering through one-bin-forward risk transfer to account for within-bin distribution shifts without estimating continuous density ratios. Under a shared, nondecreasing conditional error function, we establish finite-sample, high-probability risk control and further quantify how violations of this assumption affect the guarantee. Across five QA benchmarks and 13 LLMs, S\textsuperscript{2}RC achieves the highest eligible acceptance in 81\% of the evaluated rank-tilt settings. These findings highlight the potential of uncertainty ordering for transferring risk guarantees using only unlabeled target scores and labeled calibration data.

\section*{Limitations}

The finite-sample guarantee of S\textsuperscript{2}RC relies on a shared, nondecreasing conditional error function across domains. In practice, distribution shifts may alter the error rate at a given score, and uncertainty scores may imperfectly order prediction risks. As our natural-shift experiments demonstrate, these violations can compromise nominal risk control. Theorem~\ref{thm:misspec} quantifies the resulting degradation, but estimating the transfer excess requires target labels, limiting its use to post hoc sensitivity analysis. Proposition~\ref{prop:impossibility} establishes the fundamental difficulty of controlling risk under arbitrary conditional error shifts using unlabeled target scores alone.

S\textsuperscript{2}RC may also yield conservative thresholds when calibration labels or unlabeled target scores are scarce, or when the underlying LLM has a high error rate. Our experiments focus on entropy-based uncertainty scores for multiple-choice and short open-ended QA. Semi-synthetic shifts reweight existing questions, while natural shifts cover MMLU, MMLU-Pro, and MedMCQA. Extending the framework to long-form generation, alternative uncertainty measures, and more general loss functions remains an important direction for future work.

% \section*{Acknowledgments} % restore for the camera-ready version

% This document has been adapted
% by Steven Bethard, Ryan Cotterell and Rui Yan
% from the instructions for earlier ACL and NAACL proceedings, including those for
% ACL 2019 by Douwe Kiela and Ivan Vuli\'{c},
% NAACL 2019 by Stephanie Lukin and Alla Roskovskaya,
% ACL 2018 by Shay Cohen, Kevin Gimpel, and Wei Lu,
% NAACL 2018 by Margaret Mitchell and Stephanie Lukin,
% Bib\TeX{} suggestions for (NA)ACL 2017/2018 from Jason Eisner,
% ACL 2017 by Dan Gildea and Min-Yen Kan,
% NAACL 2017 by Margaret Mitchell,
% ACL 2012 by Maggie Li and Michael White,
% ACL 2010 by Jing-Shin Chang and Philipp Koehn,
% ACL 2008 by Johanna D. Moore, Simone Teufel, James Allan, and Sadaoki Furui,
% ACL 2005 by Hwee Tou Ng and Kemal Oflazer,
% ACL 2002 by Eugene Charniak and Dekang Lin,
% and earlier ACL and EACL formats written by several people, including
% John Chen, Henry S. Thompson and Donald Walker.
% Additional elements were taken from the formatting instructions of the \emph{International Joint Conference on Artificial Intelligence} and the \emph{Conference on Computer Vision and Pattern Recognition}.



\newpage

\appendix

\section{Algorithm}
\label{app:algorithm}

\subsection{Post-Stratified Risk Control}
\label{app:alg-poststrat}

Algorithm~\ref{alg:poststrat} summarizes the procedure of Section~\ref{sec:poststrat}. It takes three independent samples, namely the unlabeled calibration scores \(\mathcal D_{\mathrm{bin}}\) of size \(n_{\mathrm{bin}}\) that fix the bins, the labeled calibration data \(\mathcal D_{\mathrm{cal}}\), and the unlabeled target scores \(\mathcal D_{\mathrm{test}}\). It uses neither target labels nor a density ratio. It returns the largest certified threshold, or abstains on all outputs when no threshold is certified, and Theorem~\ref{thm:poststrat} bounds the probability that the returned threshold has target risk above \(\alpha\) by \(\delta\). An optional minimum empirical acceptance rate \(\kappa\) excludes candidates with \(\widehat\nu(t)<\kappa\). Since this filter only removes candidates, Theorem~\ref{thm:poststrat} is unaffected (Appendix~\ref{app:proof-poststrat}).

\begin{algorithm}[h]
\small
\caption{Score-stratified risk control (S\textsuperscript{2}RC).}
\label{alg:poststrat}
\begin{algorithmic}[1]
\Require \(\mathcal D_{\mathrm{bin}}\), \(\mathcal D_{\mathrm{cal}}\), \(\mathcal D_{\mathrm{test}}\); \(\alpha\), \(\delta\), \(J_0\), \(\kappa\)
\Ensure \(\widehat t\), or abstention on all outputs
\Statex \textit{Partition, from \(\mathcal D_{\mathrm{bin}}\) only}
\State Form the bins \(\mathcal B_1,\ldots,\mathcal B_J\) from the \(j/J_0\)-quantiles of \(\mathcal D_{\mathrm{bin}}\), merging duplicates
\State Set \(\Lambda=\{a_1,\ldots,a_J\}\), \(K=J\), \(L_\delta=\log(4K/\delta)\), and \(\beta=\delta/(4K)\)
\Statex \textit{Bin statistics}
\For{\(j=1,\ldots,J\)}
  \State Count \(n_j\) examples and \(e_j\) errors in calibration bin \(j\), and set \(\widehat\rho_j\) and the Clopper--Pearson bound \(\overline\rho_j\)
  \State Set \(\widehat q_j\) to the fraction of \(\mathcal D_{\mathrm{test}}\) in \(\mathcal B_j\)
\EndFor
\State Set \(n_{J+1}=0\) and \(\widehat\rho_{J+1}=\overline\rho_{J+1}=1\)
\Statex \textit{Certificate, by cumulative sums over \(k\)}
\For{\(k=1,\ldots,K\) and \(t=a_k\)}
  \State \(\widehat\mu(t)\gets\sum_{j\le k}\widehat q_j\widehat\rho_{j+1}\) and \(\widehat\nu(t)\gets\sum_{j\le k}\widehat q_j\)
  \State Compute \(\Delta_\mu(t)\) and \(\Delta_\nu(t)\) as in Section~\ref{app:certificate}
  \State \(\mathrm{WUCB}_{\mathrm{S}}(t)\gets\bigl(\widehat\mu(t)+\Delta_\mu(t)\bigr)/\bigl(\widehat\nu(t)-\Delta_\nu(t)\bigr)\), or \(+\infty\) if the denominator is nonpositive
\EndFor
\Statex \textit{Selection}
\State \(\widehat\Lambda\gets\{t\in\Lambda:\mathrm{WUCB}_{\mathrm{S}}(t)\le\alpha,\ \widehat\nu(t)\ge\kappa\}\)
\State \Return \(\widehat t=\max\widehat\Lambda\) if \(\widehat\Lambda\neq\varnothing\), and abstain on all outputs otherwise
\end{algorithmic}
\end{algorithm}

\paragraph{Computational cost.}
The partition sorts \(\mathcal D_{\mathrm{bin}}\) once, and each calibration and target score finds its bin by binary search. The estimates and radii of all \(K\) candidates then follow from cumulative sums and running maxima over the bins, plus one beta quantile per bin and per candidate. The procedure thus runs in \(O(n_{\mathrm{bin}}\log n_{\mathrm{bin}}+(n+m)\log J+K)\) time and fits no model, whereas Est-logistic and WCS first fit a density-ratio estimate. Remark~\ref{rem:bin-invariant} gives the unshifted variant, which replaces \(\widehat\rho_{j+1}\), \(\overline\rho_{j+1}\), and \(n_{j+1}\) by \(\widehat\rho_j\), \(\overline\rho_j\), and \(n_j\).

\subsection{Closed Forms of the Corrections}
\label{app:certificate}

The two corrections in~\eqref{eq:wucb-ps} are
\[
 \Delta_\mu(t)=c(t)+\varepsilon_\mu(t),\qquad
 \Delta_\nu(t)=\varepsilon_\nu(t).
\]
Conditional on the partition, let \(K=J\) be the number of candidate thresholds, set \(L_\delta=\log(4K/\delta)\) and \(\beta=\delta/(4K)\), and let \(Q_{\mathrm{Beta}(a,b)}(\tau)\) denote the \(\tau\)-quantile of a beta distribution.

\paragraph{Bin-risk bounds.}
For each calibration bin, set \(\overline\rho_j=Q_{\mathrm{Beta}(e_j+1,n_j-e_j)}(1-\beta)\) when \(n_j>0\) and \(e_j<n_j\), and \(\overline\rho_j=1\) otherwise, including \(\overline\rho_{J+1}=1\). Let \(\overline\rho_{(k)}=\max_{j\le k}\overline\rho_{j+1}\) denote the largest forward bound among the accepted bins.

\paragraph{Label radius.} We use Bernstein concentration~\citep{boucheron2013concentration}.
Let \(I_k=\{j\le k:n_{j+1}>0\}\), and define
\[
c(t)=\sqrt{2V(t)L_\delta}+\frac{M(t)L_\delta}{3},
\]
where \(V(t)=\sum_{j\in I_k}\widehat q_j^{\,2}\overline\rho_{j+1}/n_{j+1}\) upper-bounds the conditional variance of the label error on the bin-risk coverage event, and \(M(t)=\max_{j\in I_k}\widehat q_j/n_{j+1}\) is the largest weight assigned to a calibration example. If \(I_k\) is empty or all weights vanish, set \(V(t)=M(t)=c(t)=0\). Write \(\widehat\mu_c(t)=\widehat\mu(t)+c(t)\).

\paragraph{Target-mass radius.}
With \(h_t=\overline\rho_{(k)}L_\delta/m\), define
\[
\varepsilon_\mu(t)
=
\frac{4h_t}{3}
+
\sqrt{2h_t\widehat\mu_c(t)+\frac{5h_t^2}{3}}.
\]
It solves the self-bounded Bernstein inequality \(x\le\widehat\mu_c(t)+\sqrt{2h_tx}+h_t/3\) for \(x=\sum_{j\le k}q_j\gamma^{\uparrow}_j\), where \(\gamma^{\uparrow}_j\) is the forward risk defined in Appendix~\ref{app:proof-bin-transfer}, as derived in Appendix~\ref{app:proof-poststrat}.

\paragraph{Acceptance radius.} We invert the one-sided binomial test~\citep{clopper1934use}.
With \(N_t=\sum_{\ell=1}^m\mathbf 1\{U'_\ell\le t\}\sim\mathrm{Binomial}(m,\nu(t))\), set \(\nu^-(t)=Q_{\mathrm{Beta}(N_t,m-N_t+1)}(\beta)\) when \(N_t>0\) and \(\nu^-(t)=0\) otherwise, and \(\varepsilon_\nu(t)=\widehat\nu(t)-\nu^-(t)\).

\paragraph{Effective sample size.}
The forward-bin weights \(\widehat q_j/n_{j+1}\) have effective sample size
\[
n_{\mathrm{eff}}(t)
=
\frac{\left(\sum_{j\in I_k}\widehat q_j\right)^2}
{\sum_{j\in I_k}\widehat q_j^{\,2}/n_{j+1}}
\]
when at least one weight is positive. Then \(\widehat\nu(t)>0\). Since \(\overline\rho_{j+1}\le1\) and \(\sum_{j\in I_k}\widehat q_j\le\widehat\nu(t)\), we have \(V(t)\le\widehat\nu(t)^2/n_{\mathrm{eff}}(t)\). Hence
\[
 \frac{c(t)}{\widehat\nu(t)}
 \le \sqrt{\frac{2L_\delta}{n_{\mathrm{eff}}(t)}}
   +\frac{M(t)L_\delta}{3\widehat\nu(t)}.
\]
Only the square-root term uses \(n_{\mathrm{eff}}(t)\).

% \subsection{Computational Cost}
% \label{app:compute}
% A.3 (written later, kept commented out until the authors decide): measured running time of each method
% (Ours, Est-logistic, Conformal, Oracle) per trial and per risk level, and the cost of the post-stratified certificate.

\section{Proofs}
\label{app:proofs}
% B: proofs in the order of the main text: Proposition 1, Lemma change-of-measure, Lemma concentration,
% Theorem 1, Lemma bin-transfer, Theorem 2, Theorem 3.

\subsection{Proof of Proposition~\ref{prop:impossibility}}
\label{app:proof-impossibility}

Target scores reveal the distribution of uncertainty scores but do not identify the conditional error rate given the score. The following proposition characterizes the resulting limit.

\begin{proposition}[Impossibility under Arbitrary Conditional Risk Shift]
\label{prop:impossibility}
Let a threshold-based method observe labeled calibration data and unlabeled target uncertainty scores but no target labels, and fix \(P_{\mathrm{cal}}\) and \(P^U_{\mathrm{test}}\). If the method satisfies \eqref{eq:guarantee} at some \(\alpha<1\) for every target conditional error rate \(r_{\mathrm{test}}\), then
\begin{equation}
\Pr\!\left(\nu(\widehat t)>0\right)\le\delta .
\label{eq:impossibility}
\end{equation}
\end{proposition}

Without relating \(r_{\mathrm{test}}\) to \(r_{\mathrm{cal}}\), no method can reliably accept outputs.

\begin{proof}
Fix \(\alpha\in(0,1)\). Let \(\mathcal A\) be any, possibly randomized, procedure that observes \(\mathcal D_{\mathrm{cal}}\), \(\mathcal D_{\mathrm{bin}}\), \(\mathcal D_{\mathrm{test}}\), and internal randomness \(\xi\), but no target labels, and write
\[
\widehat t
=
\mathcal A(
\mathcal D_{\mathrm{cal}},
\mathcal D_{\mathrm{bin}},
\mathcal D_{\mathrm{test}},
\xi).
\]
Consider two target distributions \(Q_1\) and \(Q_2\) with
\[
Q_1^U=Q_2^U=Q^U,
\]
and
\[
Q_1(E=0\mid U=u)=Q_2(E=1\mid U=u)=1,
\]
for \(Q^U\)-almost every \(u\), with the same calibration distribution and law of \(\xi\). Since \(\mathcal A\) observes no target labels,
\[
\begin{aligned}
&\mathcal L_{Q_1}\!\left(
\mathcal D_{\mathrm{cal}},
\mathcal D_{\mathrm{bin}},
\mathcal D_{\mathrm{test}},
\xi
\right)\\
&\quad=
\mathcal L_{Q_2}\!\left(
\mathcal D_{\mathrm{cal}},
\mathcal D_{\mathrm{bin}},
\mathcal D_{\mathrm{test}},
\xi
\right).
\end{aligned}
\]
where \(\mathcal L_Q\) is the joint law of the inputs under target \(Q\). Coupling the two experiments on the same inputs gives
\[
\widehat t_{Q_1}
=
\widehat t_{Q_2}
\qquad
\text{almost surely}.
\]
For a realized threshold \(t\), let
\[
\nu_Q(t)=\mathbb P_Q(U\le t)
\]
so that
\[
\nu_{Q_1}(t)
=
\nu_{Q_2}(t)
=
Q^U(U\le t).
\]
If it is positive, then
\[
\begin{aligned}
R_{Q_1}(t)
&=
\frac{
\mathbb E_{Q_1}[E\mathbf1\{U\le t\}]
}{
\mathbb P_{Q_1}(U\le t)
}\\
&=
\frac{0}{\nu_{Q_1}(t)}
=
0.
\end{aligned}
\]
and
\[
\begin{aligned}
R_{Q_2}(t)
&=
\frac{
\mathbb E_{Q_2}[E\mathbf1\{U\le t\}]
}{
\mathbb P_{Q_2}(U\le t)
}\\
&=
\frac{
\mathbb E_{Q_2}[\mathbf1\{U\le t\}]
}{
\mathbb P_{Q_2}(U\le t)
}\\
&=
1.
\end{aligned}
\]
Since \(\alpha<1\),
\[
\left\{
\nu_{Q_2}(\widehat t)>0
\right\}
\subseteq
\left\{
R_{Q_2}(\widehat t)>\alpha
\right\}.
\]
so
\[
\Pr_{Q_2}\!\left(
R_{Q_2}(\widehat t)>\alpha
\right)
\ge
\Pr_{Q_2}\!\left(
\nu_{Q_2}(\widehat t)>0
\right).
\]
Hence, if \(\Pr_{Q_2}(\nu_{Q_2}(\widehat t)>0)>\delta\), then
\[
\Pr_{Q_2}\!\left(
R_{Q_2}(\widehat t)\le\alpha
\right)
<
1-\delta.
\]
This contradicts \eqref{eq:guarantee}. Thus \eqref{eq:guarantee} forces \(\Pr(\nu(\widehat t)>0)\le\delta\), and since the observable law is the same for every conditional error law with score marginal \(Q^U\), \eqref{eq:impossibility} follows.
\end{proof}

\subsection{Proof of Lemma~\ref{lem:change-of-measure}}
\label{app:proof-change-of-measure}

\begin{lemma}[Score-Space Change of Measure]
\label{lem:change-of-measure}
Suppose Assumption~\ref{assump:invariance} holds and \(P^{U}_{\mathrm{test}}\ll P^{U}_{\mathrm{cal}}\). Then, for every bounded measurable function \(g\),
\begin{equation}
  \mathbb{E}_{\mathrm{test}}[g(U,E)]=\mathbb{E}_{\mathrm{cal}}[w^\star(U)\,g(U,E)].
  \label{eq:change-of-measure}
\end{equation}
\end{lemma}

\begin{proof}
By the law of total expectation,
\[
\begin{gathered}
\mathbb E_{\mathrm{test}}[g(U,E)]\\
{}=
\int \mathbb E_{\mathrm{test}}[g(U,E)\mid U=u]\,\mathrm dP_{\mathrm{test}}^U(u).
\end{gathered}
\]
By Assumption~\ref{assump:invariance},
\[
\mathbb E_{\mathrm{test}}[g(U,E)\mid U=u]
=
\mathbb E_{\mathrm{cal}}[g(U,E)\mid U=u].
\]
for \(P^U_{\mathrm{test}}\)-almost every \(u\), since \(P^U_{\mathrm{test}}\ll P^U_{\mathrm{cal}}\) gives the common support full \(P^U_{\mathrm{test}}\)-measure. Hence
\[
\begin{gathered}
\mathbb E_{\mathrm{test}}[g(U,E)]\\
{}=
\int \mathbb E_{\mathrm{cal}}[g(U,E)\mid U=u]\,\mathrm dP_{\mathrm{test}}^U(u).
\end{gathered}
\]
By the definition of \(w^\star\),
\[
\mathrm dP_{\mathrm{test}}^U(u)
=
w^\star(u)\,\mathrm dP_{\mathrm{cal}}^U(u).
\]
and the law of total expectation under \(P_{\mathrm{cal}}\) gives
\[\begin{aligned}
&\mathbb E_{\mathrm{test}}[g(U,E)]\\
&\quad = \int w^\star(u)\mathbb E_{\mathrm{cal}}[g(U,E)\mid U=u]\,\mathrm dP_{\mathrm{cal}}^U(u)\\
&\quad = \mathbb E_{\mathrm{cal}}[w^\star(U)g(U,E)].
\end{aligned}\]
\end{proof}

\subsection{Proof of Lemma~\ref{lem:concentration}}
\label{app:proof-concentration}
For the proofs, write \(A_t(U)=\mathbf 1\{U\le t\}\). The sums in~\eqref{eq:weighted-estimates} equivalently run over all \(n\) pairs with each summand multiplied by \(A_t(U_i)\).

\begin{lemma}[Uniform Weighted Concentration]
\label{lem:concentration}
In the setting of Section~\ref{sec:setup}, suppose Assumption~\ref{assump:invariance} holds, \(P^{U}_{\mathrm{test}}\ll P^{U}_{\mathrm{cal}}\), and \(0\le w^\star(u)\le B\) for all \(u\). Let \(\widehat\mu_w\) and \(\widehat\nu_w\) be the weighted estimates of Section~\ref{sec:oracle}. For \(\delta\in(0,1)\), let \(c_n=B\sqrt{\log(2K/\delta)/(2n)}\), and define the event
\begin{equation}
  \mathcal{G}=\bigcap_{t\in\Lambda}\bigl\{\mu(t)\le\widehat\mu_w(t)+c_n,\ \nu(t)\ge\widehat\nu_w(t)-c_n\bigr\}.
  \label{eq:concentration}
\end{equation}
Then \(\Pr(\mathcal{G})\ge1-\delta\).
\end{lemma}

\begin{proof}
Fix \(t\in\Lambda\). By Lemma~\ref{lem:change-of-measure}, the summands \(w^\star(U_i)A_t(U_i)E_i\) are i.i.d. with mean \(\mu(t)\) and values in \([0,B]\), so for any \(c>0\), Hoeffding's inequality gives
\[
\Pr\!\left(\mu(t)>\widehat\mu_w(t)+c\right)
\le
\exp\!\left(-\frac{2nc^2}{B^2}\right).
\]
The denominator summands have mean \(\nu(t)\) and satisfy
\[
w^\star(U_i)A_t(U_i)\in[0,B].
\]
so
\[
\Pr\!\left(\nu(t)<\widehat\nu_w(t)-c\right)
\le
\exp\!\left(-\frac{2nc^2}{B^2}\right).
\]
A union bound over the \(K=|\Lambda|\) thresholds and two one-sided events gives
\[
\begin{aligned}
&\Pr\!\left(
\exists t\in\Lambda:\;
\mu(t)>\widehat\mu_w(t)+c
\right.\\
&\qquad\qquad\left.\text{or}\quad \nu(t)<\widehat\nu_w(t)-c
\right)\\
&\quad\le
\sum_{t\in\Lambda}
\Bigl[
\Pr\!\left(\mu(t)>\widehat\mu_w(t)+c\right)\\
&\qquad\qquad
{}+\Pr\!\left(\nu(t)<\widehat\nu_w(t)-c\right)
\Bigr]\\
&\quad\le
\sum_{t\in\Lambda}
2\exp\!\left(-\frac{2nc^2}{B^2}\right)\\
&\quad=
2K\exp\!\left(-\frac{2nc^2}{B^2}\right).
\end{aligned}
\]
Equating this bound to \(\delta\) and solving for \(c\) gives
\[
c_n=B\sqrt{\frac{\log(2K/\delta)}{2n}}.
\]
With \(c=c_n\),
\[
\Pr(\mathcal G^c)
\le
2K\exp\!\left(-\frac{2nc_n^2}{B^2}\right)
=
\delta.
\]
that is,
\[
\Pr(\mathcal G)\ge 1-\delta.
\]
For a random \(\Lambda\) independent of \(\mathcal D_{\mathrm{cal}}\), condition on \(\Lambda\) and average.
\end{proof}

\subsection{Proof of Theorem~\ref{thm:oracle}}
\label{app:proof-oracle}

\begin{proof}
Let \(\widehat\Lambda=\{t\in\Lambda:\mathrm{WUCB}(t)\le\alpha\}\). By Lemma~\ref{lem:change-of-measure}, for any \(t\in\Lambda\) with \(\nu(t)>0\),
\[
\begin{aligned}
R_{\mathrm{test}}(t)
&=
\frac{\mathbb E_{\mathrm{cal}}[w^\star(U)A_t(U)E]}
{\mathbb E_{\mathrm{cal}}[w^\star(U)A_t(U)]}\\
&=\frac{\mu(t)}{\nu(t)}.
\end{aligned}
\]
On the event \(\mathcal G\) of Lemma~\ref{lem:concentration}, every \(t\in\Lambda\) with \(\mathrm{WUCB}(t)<+\infty\) has \(\nu(t)\ge\widehat\nu_w(t)-c_n>0\), so
\[
\begin{aligned}
R_{\mathrm{test}}(t)
&=\frac{\mu(t)}{\nu(t)}
\le\frac{\widehat\mu_w(t)+c_n}{\nu(t)}\\
&\le
\frac{\widehat\mu_w(t)+c_n}
{\widehat\nu_w(t)-c_n}
=\mathrm{WUCB}(t).
\end{aligned}
\]
If \(\widehat\Lambda=\varnothing\), then \(\widehat t=-\infty\) and \(R_{\mathrm{test}}(\widehat t)=0\). Otherwise \(\mathrm{WUCB}(\widehat t)\le\alpha\), so on \(\mathcal G\cap\{\widehat\Lambda\neq\varnothing\}\),
\[
R_{\mathrm{test}}(\widehat t)
\le\mathrm{WUCB}(\widehat t)\le\alpha.
\]
Consequently,
\[
\{R_{\mathrm{test}}(\widehat t)>\alpha\}
\subseteq\mathcal G^c.
\]
and
\[
\Pr\!\left(R_{\mathrm{test}}(\widehat t)>\alpha\right)
\le\Pr(\mathcal G^c)\le\delta.
\]
\end{proof}

\subsection{Proof of Lemma~\ref{lem:bin-transfer}}
\label{app:proof-bin-transfer}

Let \(\theta_j=P_{\mathrm{test}}(E=1\mid U\in\mathcal B_j)\) for \(q_j>0\), and set \(\theta_j=0\) for \(q_j=0\). Let \(p_j\) denote the calibration mass of \(\mathcal B_j\). Throughout the appendix, write \(\gamma^{\uparrow}_j=\rho_{j+1}\) when \(j<J\) and \(p_{j+1}>0\), and \(\gamma^{\uparrow}_j=1\) otherwise. This is the forward calibration risk \(\rho_{j+1}\) of Section~\ref{sec:poststrat}, with an empty bin assigned risk one.

\begin{lemma}[One-Bin-Forward Risk Transfer]
\label{lem:bin-transfer}
Suppose Assumption~\ref{assump:monotone} holds. For every bin with \(q_j>0\),
\[
\theta_j
=
\int_{\mathcal B_j}r_{\mathrm{test}}(u)\,
\mathrm dP_{\mathrm{test}}^U(u\mid\mathcal B_j)
\le
\gamma^{\uparrow}_j .
\]
Consequently, for every \(t=a_k\in\Lambda\), we have \(\nu(t)=\sum_{j\le k}q_j\) and \(\mu(t)\le\sum_{j\le k}q_j\gamma^{\uparrow}_j\). For \(j<J\) with \(p_{j+1}>0\) and \(q_j>0\), the bound on \(\theta_j\) is attained when the target mass of \(\mathcal B_j\) concentrates at \(a_j\) and \(r\) is constant on \(\{a_j\}\cup\mathcal B_{j+1}\).
\end{lemma}

\begin{proof}
Let \(r\) be the function of Assumption~\ref{assump:monotone}, and fix a bin with \(q_j>0\), \(j<J\), and \(p_{j+1}>0\), so that \(\gamma^{\uparrow}_j=\rho_{j+1}\). Since \(r_{\mathrm{test}}=r\) \(P^U_{\mathrm{test}}\)-a.e., \(u\le a_j\) on \(\mathcal B_j\), and \(r\) is nondecreasing,
\[
\theta_j
=
\int_{\mathcal B_j}
r(u)\,
\mathrm dP_{\mathrm{test}}^U(u\mid\mathcal B_j)
\le
r(a_j).
\]
Since \(u'>a_j\) on \(\mathcal B_{j+1}\),
\[
r(a_j)
\le
\inf_{u'\in\mathcal B_{j+1}}r(u').
\]
and since \(r_{\mathrm{cal}}=r\) \(P^U_{\mathrm{cal}}\)-a.e. and \(p_{j+1}>0\),
\[
\begin{aligned}
\inf_{u'\in\mathcal B_{j+1}}r(u')
&\le\mathbb E_{\mathrm{cal}}[r(U)\mid U\in\mathcal B_{j+1}]\\
&=\rho_{j+1}.
\end{aligned}
\]
Hence \(\theta_j\le\gamma^{\uparrow}_j\). If \(j=J\) or \(p_{j+1}=0\), then \(\gamma^{\uparrow}_j=1\ge\theta_j\). For \(j<J\), \(p_{j+1}>0\), and \(q_j>0\), equality holds when \(P^U_{\mathrm{test}}(\cdot\mid\mathcal B_j)\) is a point mass at \(a_j\) and \(r\) is constant on \(\{a_j\}\cup\mathcal B_{j+1}\). Finally, for \(t=a_k\in\Lambda\), \(\{U\le a_k\}=\mathcal B_1\cup\cdots\cup\mathcal B_k\) gives \(\nu(t)=\sum_{j\le k}q_j\) and
\[
\begin{aligned}
\mu(t)
&=
\sum_{j\le k}
\mathbb E_{\mathrm{test}}
\!\left[
E\mathbf 1\{U\in\mathcal B_j\}
\right]\\
&=
\sum_{\substack{j\le k\\q_j>0}}
q_j\theta_j\\
&\le
\sum_{j\le k}
q_j\gamma^{\uparrow}_j .
\end{aligned}
\]
\end{proof}

\subsection{Proof of Theorem~\ref{thm:poststrat}}
\label{app:proof-poststrat}

\begin{proof}
Condition on \(\mathcal D_{\mathrm{bin}}\), which fixes the bins and \(\Lambda\) while \(\mathcal D_{\mathrm{cal}}\) and \(\mathcal D_{\mathrm{test}}\) keep their sampling laws. Write \(L_\delta=\log(4K/\delta)\) and \(\beta=e^{-L_\delta}=\delta/(4K)\), and recall the conventions \(n_{J+1}=0\) and \(\widehat\rho_{J+1}=\overline\rho_{J+1}=1\). Write \(\widehat\mu_c(t)=\widehat\mu(t)+c(t)\), and define the event
\[
\mathcal G_{\mathrm{PS}}
=
\bigcap_{t\in\Lambda}
\{\mu(t)\le\widehat\mu_c(t)+\varepsilon_\mu(t),\;
\nu(t)\ge\nu^-(t)\}.
\]

\emph{Bin risks.} For \(j\in\{2,\ldots,J\}\), let \(\mathcal E_{\rho,j}=\{\gamma^{\uparrow}_{j-1}\le\overline\rho_j\}\). If \(p_j=0\), then \(n_j=0\) a.s. and both sides equal one. If \(p_j>0\), then \(\gamma^{\uparrow}_{j-1}=\rho_j\) and
\[
e_j\mid n_j
\sim
\operatorname{Binomial}(n_j,\rho_j).
\]
so Clopper--Pearson coverage gives \(\Pr(\mathcal E_{\rho,j}^c\mid n_j)\le\beta\) and hence \(\Pr(\mathcal E_{\rho,j}^c)\le\beta\). Also \(\gamma^{\uparrow}_J=1=\overline\rho_{J+1}\). For \(\mathcal E_\rho=\bigcap_{j=2}^{J}\mathcal E_{\rho,j}\),
\[
\Pr(\mathcal E_\rho^c)
\le
\sum_{j=2}^{J}
\Pr(\mathcal E_{\rho,j}^c)
\le
K\beta.
\]
\emph{Calibration labels.} Fix \(t=a_k\in\Lambda\) and let \(\mu_L(t)=\sum_{j\le k}\widehat q_j\gamma^{\uparrow}_j\). For \(j\le k\) with \(j\notin I_k\), \(\widehat\rho_{j+1}=1\ge\gamma^{\uparrow}_j\), and for \(j\in I_k\), \(\gamma^{\uparrow}_j=\rho_{j+1}\) a.s. Thus,
\[
\begin{aligned}
\mu_L(t)-\widehat\mu(t)
&=
\sum_{j\le k}
\widehat q_j
(\gamma^{\uparrow}_j-\widehat\rho_{j+1})\\
&\le
\sum_{j\in I_k}
\widehat q_j
(\rho_{j+1}-\widehat\rho_{j+1})\\
&=
\sum_{j\in I_k}
\sum_{i:U_i\in\mathcal B_{j+1}}
\frac{\widehat q_j}{n_{j+1}}
(\rho_{j+1}-E_i).
\end{aligned}
\]
Conditional on the bin memberships and the target scores, the summands are independent, centered, bounded above by \(M(t)\), and have total variance
\[
V^\star(t)
=
\sum_{j\in I_k}
\frac{\widehat q_j^{\,2}}{n_{j+1}}
\rho_{j+1}(1-\rho_{j+1}).
\]
Bernstein's inequality gives an event \(\mathcal E_a(t)\) with \(\Pr(\mathcal E_a(t)^c)\le\beta\) on which
\[
\mu_L(t)-\widehat\mu(t)
\le
\sqrt{2V^\star(t)L_\delta}
+
\frac{M(t)L_\delta}{3}.
\]
with \(V^\star(t)=M(t)=0\) when \(I_k=\varnothing\). On \(\mathcal E_\rho\), for every \(j\in I_k\),
\[
\rho_{j+1}(1-\rho_{j+1})
\le
\rho_{j+1}
\le
\overline\rho_{j+1},
\]
and hence
\[
V^\star(t)
\le
\sum_{j\in I_k}
\frac{\widehat q_j^{\,2}\overline\rho_{j+1}}{n_{j+1}}
=
V(t).
\]
so on \(\mathcal E_\rho\cap\mathcal E_a(t)\),
\[
\begin{aligned}
\mu_L(t)
&\le
\widehat\mu(t)
+
\sqrt{2V(t)L_\delta}
+
\frac{M(t)L_\delta}{3}\\
&=
\widehat\mu(t)+c(t)
=
\widehat\mu_c(t).
\end{aligned}
\]
\emph{Target masses.} Let \(\widetilde\mu(t)=\sum_{j\le k}q_j\gamma^{\uparrow}_j\), so that \(\mu(t)\le\widetilde\mu(t)\) by Lemma~\ref{lem:bin-transfer}. With \(b(u)\) the bin containing \(u\), the variables \(Z_\ell(t)=\gamma^{\uparrow}_{b(U'_\ell)}\mathbf 1\{U'_\ell\le t\}\) are i.i.d. with mean \(\widetilde\mu(t)\), \(\mu_L(t)=m^{-1}\sum_{\ell=1}^m Z_\ell(t)\), and \(0\le Z_\ell(t)\le b_k^\star=\max_{j\le k}\gamma^{\uparrow}_j\), so
\[
\begin{aligned}
\operatorname{Var}(Z_\ell(t))
&\le
\mathbb E[Z_\ell(t)^2]\\
&\le
b_k^\star\mathbb E[Z_\ell(t)]\\
&=
b_k^\star\widetilde\mu(t).
\end{aligned}
\]
Bernstein's inequality gives an event \(\mathcal E_b(t)\) with \(\Pr(\mathcal E_b(t)^c)\le\beta\) on which
\[
\widetilde\mu(t)
\le
\mu_L(t)
+
\sqrt{
\frac{
2b_k^\star\widetilde\mu(t)L_\delta
}{m}
}
+
\frac{
b_k^\star L_\delta
}{3m}.
\]
On \(\mathcal E_\rho\), \(\gamma^{\uparrow}_j\le\overline\rho_{j+1}\) for every \(j\le k\), so \(b_k^\star\le\overline\rho_{(k)}\), and on \(\mathcal E_\rho\cap\mathcal E_a(t)\cap\mathcal E_b(t)\),
\[
\widetilde\mu(t)
\le
\widehat\mu_c(t)
+
\sqrt{
\frac{
2\overline\rho_{(k)}
\widetilde\mu(t)L_\delta
}{m}
}
+
\frac{
\overline\rho_{(k)}L_\delta
}{3m}.
\]
With \(h_t=\overline\rho_{(k)}L_\delta/m\), \(x=\widetilde\mu(t)\), and \(y=\sqrt{x}\), this reads
\[
y^2-\sqrt{2h_t}\,y
-\left(
\widehat\mu_c(t)+\frac{h_t}{3}
\right)
\le0,
\]
so
\[
y
\le
\frac{
\sqrt{2h_t}
+
\sqrt{
4\widehat\mu_c(t)+10h_t/3
}
}{2}.
\]
and squaring,
\[
\begin{aligned}
\mu(t)
&\le
x\\
&\le
\widehat\mu_c(t)
+
\frac{4h_t}{3}
+
\sqrt{
2h_t\widehat\mu_c(t)
+
\frac{5h_t^2}{3}
}\\
&=
\widehat\mu_c(t)
+
\varepsilon_\mu(t).
\end{aligned}
\]
\emph{Acceptance.} Since \(N_t\sim\operatorname{Binomial}(m,\nu(t))\), Clopper--Pearson coverage gives \(\Pr(\mathcal E_c(t)^c)\le\beta\) for \(\mathcal E_c(t)=\{\nu(t)\ge\nu^-(t)\}\).

\emph{Union bound.} Let
\[
\mathcal E
=
\mathcal E_\rho
\cap
\bigcap_{t\in\Lambda}
\left(
\mathcal E_a(t)
\cap
\mathcal E_b(t)
\cap
\mathcal E_c(t)
\right).
\]
A union bound over at most \(K\) bin-risk events and \(3K\) concentration events gives
\[
\begin{aligned}
\Pr(\mathcal E^c)
&\le
\sum_{j=2}^{J}
\Pr(\mathcal E_{\rho,j}^c)
+
\sum_{t\in\Lambda}
\Pr(\mathcal E_a(t)^c)\\
&\quad+
\sum_{t\in\Lambda}
\Pr(\mathcal E_b(t)^c)
+
\sum_{t\in\Lambda}
\Pr(\mathcal E_c(t)^c)\\
&\le
K\beta+3K\beta
=
4K\beta
=
\delta.
\end{aligned}
\]
Since \(\mathcal E\subseteq\mathcal G_{\mathrm{PS}}\),
\[
\Pr\!\left(
\mathcal G_{\mathrm{PS}}
\mid
\mathcal D_{\mathrm{bin}}
\right)
\ge
1-\delta
\]
for every realization of \(\mathcal D_{\mathrm{bin}}\). On \(\mathcal G_{\mathrm{PS}}\), every \(t\in\Lambda\) with \(\nu^-(t)>0\) has \(\nu(t)\ge\nu^-(t)>0\), so
\[
\begin{aligned}
R_{\mathrm{test}}(t)
&=
\frac{\mu(t)}{\nu(t)}\\
&\le
\frac{
\widehat\mu_c(t)+\varepsilon_\mu(t)
}{
\nu^-(t)
}\\
&=
\frac{\widehat\mu(t)+\Delta_\mu(t)}{\widehat\nu(t)-\Delta_\nu(t)}=\mathrm{WUCB}_{\mathrm{S}}(t).
\end{aligned}
\]
\emph{Selection.} Let \(\widehat\Lambda=\{t\in\Lambda:\mathrm{WUCB}_{\mathrm{S}}(t)\le\alpha\}\). If \(\widehat\Lambda=\varnothing\), then \(\widehat t=-\infty\) and \(R_{\mathrm{test}}(\widehat t)=0\). Otherwise \(\mathrm{WUCB}_{\mathrm{S}}(\widehat t)\le\alpha<+\infty\), so \(\nu^-(\widehat t)>0\), and since the bound above holds for all \(t\in\Lambda\) at once, on \(\mathcal G_{\mathrm{PS}}\cap\{\widehat\Lambda\neq\varnothing\}\),
\[
R_{\mathrm{test}}(\widehat t)
\le
\mathrm{WUCB}_{\mathrm{S}}(\widehat t)
\le
\alpha.
\]
Hence \(\{R_{\mathrm{test}}(\widehat t)>\alpha\}\subseteq\mathcal G_{\mathrm{PS}}^c\) and
\[
\Pr\!\left(
R_{\mathrm{test}}(\widehat t)>\alpha
\mid
\mathcal D_{\mathrm{bin}}
\right)
\le
\delta.
\]
Averaging over \(\mathcal D_{\mathrm{bin}}\) yields the PAC guarantee~\eqref{eq:guarantee} of Theorem~\ref{thm:poststrat}. The filter \(\widehat\nu(t)\ge\kappa\) of Algorithm~\ref{alg:poststrat} only removes candidates, all of which \(\mathcal G_{\mathrm{PS}}\) covers, so it needs no extra failure budget.
\end{proof}

\begin{remark}[Approximate transfer]
\label{rem:approx-monotone}
Suppose there is \(\eta_0\ge0\) such that, for every bin \(j<J\) with \(p_{j+1}>0\), \(r_{\mathrm{test}}(u)\le\rho_{j+1}+\eta_0\) for \(P^U_{\mathrm{test}}\)-almost every \(u\in\mathcal B_j\). This holds under approximate monotonicity (\(P^U_{\mathrm{test}}\ll P^U_{\mathrm{cal}}\), Assumption~\ref{assump:invariance}, and \(r_{\mathrm{cal}}(u)\le r_{\mathrm{cal}}(u')+\eta_0\) for \(u\le u'\)) and under approximate invariance (\(r_{\mathrm{cal}}\) nondecreasing and \(r_{\mathrm{test}}\le r_{\mathrm{cal}}+\eta_0\) \(P^U_{\mathrm{test}}\)-a.e.), since both give \(r_{\mathrm{test}}(u)\le r_{\mathrm{cal}}(u')+\eta_0\) for \(u\in\mathcal B_j\) and \(u'\in\mathcal B_{j+1}\). Then \(\theta_j\le\gamma^{\uparrow}_j+\eta_0\) for every bin with \(q_j>0\), where bins with \(\gamma^{\uparrow}_j=1\) satisfy this trivially. Hence \(\eta(t)\le\eta_0\) for every \(t\in\Lambda\), and Theorem~\ref{thm:misspec} gives \(\Pr(R_{\mathrm{test}}(\widehat t)>\alpha+\eta_0)\le\delta\).
\end{remark}

\begin{remark}[Bin-invariant score laws]
\label{rem:bin-invariant}
Suppose Assumption~\ref{assump:invariance} holds and, for every bin with \(p_j>0\) and \(q_j>0\), the within-bin target score law is absolutely continuous with respect to the calibration one with density bounded by \(\omega\ge1\):
\[
\frac{\mathrm dP^U_{\mathrm{test}}(\cdot\mid\mathcal B_j)}{\mathrm dP^U_{\mathrm{cal}}(\cdot\mid\mathcal B_j)}
\le
\omega .
\]
Then \(\theta_j=\int_{\mathcal B_j}r_{\mathrm{cal}}\,\mathrm dP^U_{\mathrm{test}}(\cdot\mid\mathcal B_j)\le\omega\rho_j\), and \(\theta_j\le1\) when \(p_j=0\). Define the unshifted certificate by replacing \(\widehat\rho_{j+1}\), \(\overline\rho_{j+1}\), and \(n_{j+1}\) with \(\widehat\rho_j\), \(\overline\rho_j\), and \(n_j\) throughout Section~\ref{sec:poststrat} and Appendix~\ref{app:certificate}. The proof above, with \(\gamma_j=\rho_j\) for \(p_j>0\) and \(\gamma_j=1\) otherwise in place of \(\gamma^{\uparrow}_j\), shows that \(\sum_{j\le k}q_j\gamma_j\le\widehat\mu_c(t)+\varepsilon_\mu(t)\) and \(\nu(t)\ge\nu^-(t)\) hold simultaneously with probability at least \(1-\delta\). Since \(\mu(t)\le\omega\sum_{j\le k}q_j\gamma_j\), the unshifted procedure satisfies \(\Pr(R_{\mathrm{test}}(\widehat t)>\omega\alpha)\le\delta\). The case \(\omega=1\), in which the within-bin score laws coincide, recovers the unshifted certificate at level \(\alpha\) without any monotonicity requirement.
\end{remark}

\begin{remark}[The forward shift cannot be dropped under Assumption~\ref{assump:monotone} alone]
\label{rem:no-shift-fails}
Let \(P^U_{\mathrm{cal}}\) be uniform on \((0,1)\), let \(r(u)=0.05\) for \(u\le0.49\) and \(r(u)=1\) for \(u>0.49\), and let \(P^U_{\mathrm{test}}\) be uniform on \((0.49,0.50]\). Assumptions~\ref{assump:invariance} and~\ref{assump:monotone} hold, and every accepted region of positive target mass has target risk one. For a fixed partition into \(J_0=20\) equal-probability calibration bins, the target mass lies in the bin \((0.45,0.50]\), whose calibration risk is about \(0.24\). The unshifted certificate of Remark~\ref{rem:bin-invariant} therefore certifies this region for \(\alpha=0.3\) with probability tending to one as \(n,m\) grow, whereas the forward bin \((0.50,0.55]\) has risk one and the stratified WUCB of Theorem~\ref{thm:poststrat} never certifies it. Here the within-bin density of the target with respect to the calibration law is \(\omega=5\), so Remark~\ref{rem:bin-invariant} only guarantees the level \(\omega\alpha>1\).
\end{remark}

\subsection{Proof of Theorem~\ref{thm:misspec}}
\label{app:proof-misspec}

\begin{proof}
Condition on \(\mathcal D_{\mathrm{bin}}\) and follow the proof of Theorem~\ref{thm:poststrat}. The events \(\mathcal E_\rho\), \(\mathcal E_a(t)\), \(\mathcal E_b(t)\), and \(\mathcal E_c(t)\) concern only the calibration bin risks \(\rho_j\), the forward risks \(\gamma^{\uparrow}_j\), and the target bin masses \(q_j\). None of them invokes Assumption~\ref{assump:invariance} or Assumption~\ref{assump:monotone}, and Lemma~\ref{lem:bin-transfer} enters only in the final step \(\mu(t)\le\widetilde\mu(t)\). Omitting that step, the same argument shows that the event
\[
\widetilde{\mathcal G}_{\mathrm{PS}}
=
\bigcap_{t\in\Lambda}
\bigl\{
\widetilde\mu(t)\le\widehat\mu_c(t)+\varepsilon_\mu(t),\
\nu(t)\ge\nu^-(t)
\bigr\}
\]
satisfies \(\Pr(\widetilde{\mathcal G}_{\mathrm{PS}}\mid\mathcal D_{\mathrm{bin}})\ge1-\delta\) for every realization of \(\mathcal D_{\mathrm{bin}}\).

Fix \(t=a_k\in\Lambda\) with \(\nu(t)>0\). Bins with \(q_j=0\) contribute nothing to the target error mass, and decomposing it over the accepted bins gives
\[
\begin{aligned}
\mu(t)
&=
\sum_{j\le k}q_j\theta_j\\
&=
\widetilde\mu(t)
+
\sum_{j\le k}q_j\bigl(\theta_j-\gamma^{\uparrow}_j\bigr)\\
&\le
\widetilde\mu(t)+\nu(t)\,\eta(t),
\end{aligned}
\]
where \(\widetilde\mu(t)=\sum_{j\le k}q_j\rho_{j+1}\) under the convention in Section~\ref{sec:poststrat}, and the inequality follows from~\eqref{eq:forward-excess}. Take any \(t\in\Lambda\) with \(\nu^-(t)>0\). On \(\widetilde{\mathcal G}_{\mathrm{PS}}\), we have \(\nu(t)\ge\nu^-(t)>0\) and \(\widehat\mu_c(t)+\varepsilon_\mu(t)\ge0\), and therefore
\[
\begin{aligned}
R_{\mathrm{test}}(t)
&=
\frac{\mu(t)}{\nu(t)}
\le
\frac{\widetilde\mu(t)}{\nu(t)}+\eta(t)\\
&\le
\frac{\widehat\mu_c(t)+\varepsilon_\mu(t)}{\nu^-(t)}+\eta(t)\\
&=
\mathrm{WUCB}_{\mathrm{S}}(t)+\eta(t).
\end{aligned}
\]
This bound holds simultaneously for all such \(t\in\Lambda\). If \(\widehat\Lambda=\varnothing\), then \(\widehat t=-\infty\), \(R_{\mathrm{test}}(\widehat t)=0\), and \(\eta(\widehat t)=0\), so a violation can occur only when \(\widehat\Lambda\neq\varnothing\). In that case, the selected threshold satisfies \(\mathrm{WUCB}_{\mathrm{S}}(\widehat t)\le\alpha<+\infty\), so \(\nu^-(\widehat t)>0\). Thus, on \(\widetilde{\mathcal G}_{\mathrm{PS}}\cap\{\widehat\Lambda\neq\varnothing\}\),
\[
R_{\mathrm{test}}(\widehat t)\le\alpha+\eta(\widehat t).
\]
Consequently, \(\{R_{\mathrm{test}}(\widehat t)>\alpha+\eta(\widehat t)\}\subseteq\widetilde{\mathcal G}_{\mathrm{PS}}^c\). Taking conditional probabilities and averaging over \(\mathcal D_{\mathrm{bin}}\) proves~\eqref{eq:misspec-guarantee}.
\end{proof}

\begin{remark}[Oracle procedure under approximate invariance]
\label{rem:oracle-misspec}
For the oracle procedure of Section~\ref{sec:oracle}, let \(\widehat\Lambda\) denote the set of thresholds certified by the oracle WUCB. We measure misspecification pointwise. Suppose \(P^U_{\mathrm{test}}\ll P^U_{\mathrm{cal}}\), \(0\le w^\star(u)\le B\) for all \(u\), and, for some \(\eta\ge0\),
\begin{equation}
  r_{\mathrm{test}}(u)\le r_{\mathrm{cal}}(u)+\eta
  \label{eq:approx-invariance}
\end{equation}
for \(P^U_{\mathrm{test}}\)-almost every \(u\), in place of Assumption~\ref{assump:invariance}. Then the threshold selected by the oracle procedure satisfies \(\Pr(R_{\mathrm{test}}(\widehat t)>\alpha+\eta)\le\delta\).

For any threshold \(t\),
\[
\mathbb E_{\mathrm{test}}[A_tE]
=
\int\mathbf 1\{u\le t\}\,r_{\mathrm{test}}(u)\,\mathrm dP^U_{\mathrm{test}}(u).
\]
By \eqref{eq:approx-invariance},
\[
r_{\mathrm{test}}(u)\le r_{\mathrm{cal}}(u)+\eta
\]
for \(P^U_{\mathrm{test}}\)-almost every \(u\). Therefore,
\[
\begin{aligned}
\mathbb E_{\mathrm{test}}[A_tE]
&\le
\int\mathbf 1\{u\le t\}\,r_{\mathrm{cal}}(u)\,\mathrm dP^U_{\mathrm{test}}(u)\\
&\quad+\eta\int\mathbf 1\{u\le t\}\,\mathrm dP^U_{\mathrm{test}}(u).
\end{aligned}
\]
Using the density ratio,
\[
\begin{aligned}
&\int\mathbf 1\{u\le t\}\,r_{\mathrm{cal}}(u)\,\mathrm dP^U_{\mathrm{test}}(u)\\
&\quad=
\mathbb E_{\mathrm{cal}}[w^\star(U)A_tE],
\end{aligned}
\]
and
\[
\int\mathbf 1\{u\le t\}\,\mathrm dP^U_{\mathrm{test}}(u)
=
\mathbb E_{\mathrm{test}}[A_t].
\]
Thus,
\[
\mathbb E_{\mathrm{test}}[A_tE]
\le
\mathbb E_{\mathrm{cal}}[w^\star(U)A_tE]+\eta\,\mathbb E_{\mathrm{test}}[A_t].
\]
If \(\mathbb E_{\mathrm{test}}[A_t]>0\), dividing both sides by \(\mathbb E_{\mathrm{test}}[A_t]\), we obtain
\[
R_{\mathrm{test}}(t)
\le
\frac{\mathbb E_{\mathrm{cal}}[w^\star(U)A_tE]}{\mathbb E_{\mathrm{test}}[A_t]}+\eta.
\]
Since
\[
\mathbb E_{\mathrm{test}}[A_t]=\mathbb E_{\mathrm{cal}}[w^\star(U)A_t],
\]
we have
\[
R_{\mathrm{test}}(t)
\le
\frac{\mathbb E_{\mathrm{cal}}[w^\star(U)A_tE]}{\mathbb E_{\mathrm{cal}}[w^\star(U)A_t]}+\eta.
\]
These steps use only \(P^U_{\mathrm{test}}\ll P^U_{\mathrm{cal}}\) and the law of total expectation under \(P_{\mathrm{cal}}\), not Assumption~\ref{assump:invariance}.

The proof of Lemma~\ref{lem:concentration} uses Assumption~\ref{assump:invariance} only to identify the mean of \(w^\star(U_i)A_t(U_i)E_i\) with \(\mu(t)\). Without it, the same Hoeffding argument shows that, with probability at least \(1-\delta\),
\[
\mathbb E_{\mathrm{cal}}[w^\star(U)A_tE]\le\widehat\mu_w(t)+c_n
\]
and
\[
\mathbb E_{\mathrm{cal}}[w^\star(U)A_t]\ge\widehat\nu_w(t)-c_n
\]
simultaneously for all \(t\in\Lambda\). On this event, every \(t\) with \(\widehat\nu_w(t)>c_n\) satisfies \(\mathbb E_{\mathrm{test}}[A_t]>0\) and
\[
\frac{\mathbb E_{\mathrm{cal}}[w^\star(U)A_tE]}{\mathbb E_{\mathrm{cal}}[w^\star(U)A_t]}\le\mathrm{WUCB}(t).
\]
If \(\widehat\Lambda\neq\varnothing\), the selected threshold satisfies \(\mathrm{WUCB}(\widehat t)\le\alpha<+\infty\), so \(\widehat\nu_w(\widehat t)>c_n\). Therefore, on the same event,
\[
R_{\mathrm{test}}(\widehat t)\le\mathrm{WUCB}(\widehat t)+\eta\le\alpha+\eta.
\]
Since \(R_{\mathrm{test}}(\widehat t)=0\) when \(\widehat\Lambda=\varnothing\), the event \(\{R_{\mathrm{test}}(\widehat t)>\alpha+\eta\}\) is thus contained in the complement of an event with probability at least \(1-\delta\). This proves the claim.

If the pointwise bound on \(r_{\mathrm{test}}-r_{\mathrm{cal}}\) is not applied in the first step, the same calculation gives the sharper level \(\alpha+\eta_{\mathrm{acc}}(\widehat t)\), where \(\eta_{\mathrm{acc}}(t)=\mathbb E_{\mathrm{test}}[A_t(U)\{r_{\mathrm{test}}(U)-r_{\mathrm{cal}}(U)\}]/\nu(t)\le\eta\) is the average excess risk over the accepted region for \(\nu(t)>0\). We set \(\eta_{\mathrm{acc}}(t)=0\) when \(\nu(t)=0\).
\end{remark}
\section{Experimental Details}
\label{app:exp-details}

\begin{figure*}[t]
\centering
\newcommand{\fdrpanel}[3]{%
  \begin{subfigure}[t]{0.245\textwidth}
    \centering
    #1
    \caption{#3, \(\gamma=#2\)}
  \end{subfigure}}
\fdrpanel{\includegraphics[width=\linewidth]{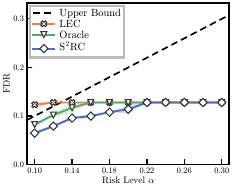}}{1}{Llama-3.1-70B}\hfill
\fdrpanel{\includegraphics[width=\linewidth]{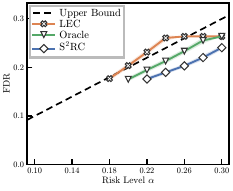}}{1}{Qwen2.5-14B}\hfill
\fdrpanel{\includegraphics[width=\linewidth]{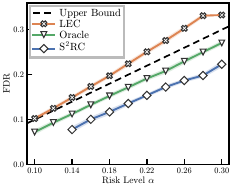}}{1}{Llama-3.1-8B}\hfill
\fdrpanel{\includegraphics[width=\linewidth]{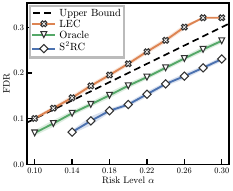}}{1}{OpenChat-3.5}\\[2pt]
\fdrpanel{\includegraphics[width=\linewidth]{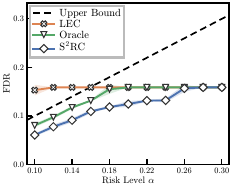}}{2}{Llama-3.1-70B}\hfill
\fdrpanel{\includegraphics[width=\linewidth]{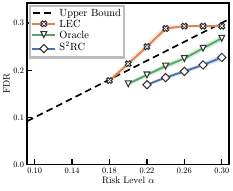}}{2}{Qwen2.5-14B}\hfill
\fdrpanel{\includegraphics[width=\linewidth]{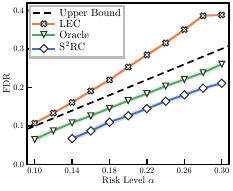}}{2}{Llama-3.1-8B}\hfill
\fdrpanel{\includegraphics[width=\linewidth]{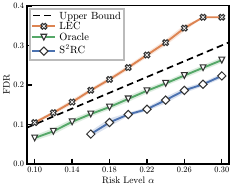}}{2}{OpenChat-3.5}\\[2pt]
\fdrpanel{\includegraphics[width=\linewidth]{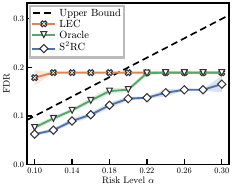}}{3}{Llama-3.1-70B}\hfill
\fdrpanel{\includegraphics[width=\linewidth]{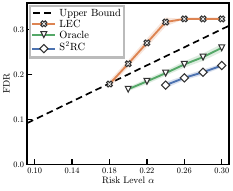}}{3}{Qwen2.5-14B}\hfill
\fdrpanel{\includegraphics[width=\linewidth]{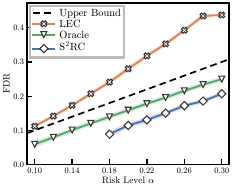}}{3}{Llama-3.1-8B}\hfill
\fdrpanel{\includegraphics[width=\linewidth]{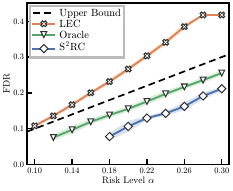}}{3}{OpenChat-3.5}
\caption{TriviaQA under rank tilt for four LLMs, with \(\gamma=1,2,3\) from top to bottom. Curves show mean FDR over trials in which each method certifies a threshold. We plot points with at least 100 certified trials out of 200. Shading shows \(\pm1\) standard deviation. The dashed line marks \(\alpha\). Oracle uses the true density ratio and a Bernstein bound.}
\label{fig:fdr-grid-triviaqa}
\end{figure*}

% [#1] width in \textwidth (default 0.245), #2 file under figure/theorem3, #3 model, #4 target (empty for MMLU-Pro), #5 eta_hat
\newcommand{\tpanelapp}[5][0.245]{%
  \begin{subfigure}[t]{#1\textwidth}
    \centering
    #2
    \caption[#3]{\footnotesize #3\newline #4\(\hat\eta=#5\)}
  \end{subfigure}}

\begin{figure*}[t]
\centering
\tpanelapp{\includegraphics[width=\linewidth]{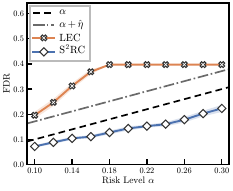}}{Qwen2.5-32B}{}{0.07}\hfill
\tpanelapp{\includegraphics[width=\linewidth]{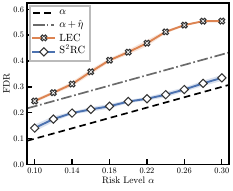}}{Qwen2.5-7B}{}{0.13}\hfill
\tpanelapp{\includegraphics[width=\linewidth]{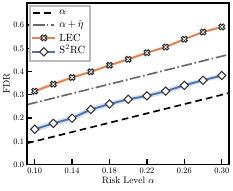}}{Llama-3.1-8B}{}{0.17}\hfill
\tpanelapp{\includegraphics[width=\linewidth]{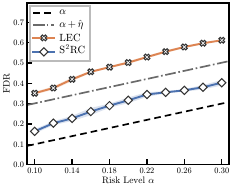}}{Meta-Llama-3-8B}{}{0.20}\\[4pt]
\tpanelapp{\includegraphics[width=\linewidth]{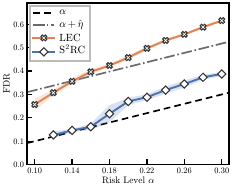}}{Llama-3.2-3B}{}{0.22}\hfill
\tpanelapp{\includegraphics[width=\linewidth]{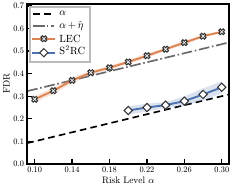}}{Vicuna-13B-v1.5}{}{0.23}\hfill
\tpanelapp{\includegraphics[width=\linewidth]{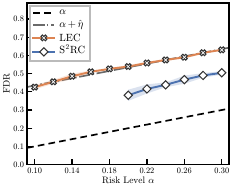}}{Llama-2-13B-chat}{}{0.34}\hfill
\tpanelapp{\includegraphics[width=\linewidth]{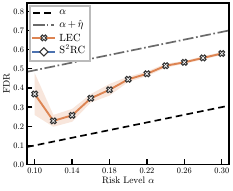}}{Vicuna-7B-v1.5}{}{0.39}
\caption{Transfer from MMLU to MMLU-Pro for eight of the 12 LLMs evaluated on both benchmarks, ordered by increasing \(\hat\eta\). Curves show mean FDR over trials in which each method certifies a threshold. We plot points with at least 100 certified trials out of 200. Shading shows \(\pm1\) standard deviation. Dashed and dash-dotted lines mark \(\alpha\) and \(\alpha+\hat\eta\), respectively.}
\label{fig:app-theorem3-mmlu-pro}
\end{figure*}

\begin{figure}[t]
\centering
\tpanelapp[0.232]{\includegraphics[width=\linewidth]{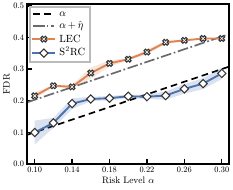}}{Qwen2.5-7B}{formal logic, }{0.10}\hfill
\tpanelapp[0.232]{\includegraphics[width=\linewidth]{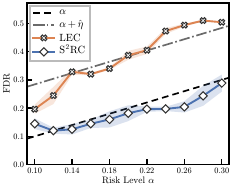}}{Meta-Llama-3-8B}{formal logic, }{0.18}\\[4pt]
\tpanelapp[0.232]{\includegraphics[width=\linewidth]{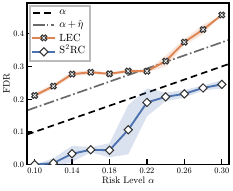}}{Llama-3.1-8B}{prof.\ accounting, }{0.07}\hfill
\tpanelapp[0.232]{\includegraphics[width=\linewidth]{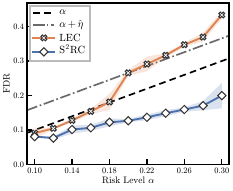}}{Meta-Llama-3-8B}{college chemistry, }{0.07}\\[4pt]
\tpanelapp[0.232]{\includegraphics[width=\linewidth]{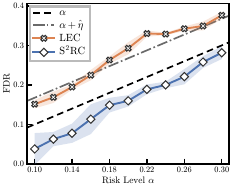}}{Llama-3.2-3B}{business ethics, }{0.07}\hfill
\tpanelapp[0.232]{\includegraphics[width=\linewidth]{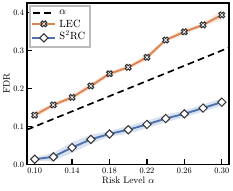}}{Meta-Llama-3-8B}{MedMCQA, }{0.00}
\caption{Transfer to held-out MMLU subjects (a--e) and from the medical subjects of MMLU to MedMCQA (f). Curves show mean FDR over trials in which each method certifies a threshold. We plot points with at least 100 certified trials out of 200. Shading shows \(\pm1\) standard deviation. Dashed and dash-dotted lines mark \(\alpha\) and \(\alpha+\hat\eta\), respectively.}
\label{fig:app-theorem3-other}
\end{figure}

\begin{figure*}[t]
\centering
\newcommand{\sapanel}[3]{%
  \begin{subfigure}[t]{0.32\textwidth}
    \centering
    #1
    \caption{#3}
  \end{subfigure}}
\sapanel{\includegraphics[width=\linewidth,page=1]{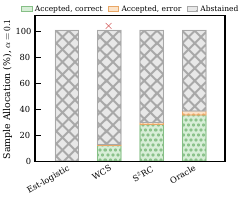}}{1}{Methods, \(\alpha=0.1\)}\hfill
\sapanel{\includegraphics[width=\linewidth,page=2]{fig16.pdf}}{2}{Methods, \(\alpha=0.2\)}\hfill
\sapanel{\includegraphics[width=\linewidth,page=3]{fig16.pdf}}{3}{Methods, \(\alpha=0.3\)}
\caption{Shares of target questions answered correctly, answered incorrectly, or left unanswered under rank tilt (\(\gamma=2\)), averaged over three LLMs each on CommonsenseQA and MMLU. A cross marks methods whose FDR exceeds \(\alpha\) in more than 10\% of trials in at least one population.}
\label{fig:app-allocation-alpha}
\label{fig:shift-allocation}
\end{figure*}

\subsection{Datasets and LLMs}
\label{app:datasets}
We consider four series of instruction-tuned open-source LLMs, Llama~\citep{touvron2023llama2openfoundation,grattafiori2024llama3herdmodels}, Qwen~\citep{yang2024qwen2technicalreport,qwen2025qwen25technicalreport}, Vicuna~\citep{NEURIPS2023_91f18a12}, and OpenChat~\citep{ICLR2024_fc8781fb}, divided by the model size into: \ding{172}~3B: Llama-3.2 and Qwen2.5. \ding{173}~7B: Qwen2, Qwen2.5, OpenChat-3.5, and Vicuna-v1.5. \ding{174}~8B: Llama-3 and Llama-3.1. \ding{175}~13B: Llama-2 and Vicuna-v1.5. \ding{176}~14B: Qwen2.5. \ding{177}~32B: Qwen2.5. \ding{178}~70B: Llama-3.1. CommonsenseQA and TriviaQA use Llama-3.1 (8B and 70B), Qwen2.5 (3B to 14B), OpenChat-3.5, and Vicuna (7B and 13B). MMLU and MMLU-Pro use all models except Llama-3.1-70B, and MedMCQA uses Llama-3-8B, Qwen2.5 (3B and 14B), and Vicuna (7B and 13B). MMLU covers 16 subjects and MMLU-Pro covers its 14 categories. We drop questions with unparsable answers, unavailable option probabilities, or duplicated identifiers, so the question counts in Table~\ref{tab:app-data} vary slightly across generators.

\begin{table}[!htb]
\centering
\footnotesize
\setlength{\tabcolsep}{3.5pt}
\begin{adjustbox}{max width=\linewidth}
\begin{tabular}{lcccc}
\toprule
Benchmark & Options & Generators & Questions & Error rate \\
\midrule
CommonsenseQA & 5 & 8 & 9593--10000 & 0.17--0.41 \\
MMLU & 4 & 12 & 2586--2622 & 0.17--0.51 \\
MMLU-Pro & 10 & 12 & 6619--6790 & 0.40--0.79 \\
MedMCQA & 4 & 5 & 3877--3967 & 0.37--0.62 \\
TriviaQA & open & 8 & 8000 & 0.10--0.40 \\
\bottomrule
\end{tabular}
\end{adjustbox}
\caption{Statistics of the LLM--benchmark populations.}
\label{tab:app-data}
\end{table}

\subsection{Uncertainty Scores and Correctness}
\label{app:scores}
\paragraph{Multiple-choice benchmarks.}
The model answers with the option of largest probability, where the option probabilities are the renormalized probabilities that the model assigns to the option letters. The uncertainty score \(U\) is the predictive entropy of this distribution divided by \(\log K\), where \(K\) is the number of options, so that \(U\in[0,1]\). An answer is an error, \(E=1\), when it differs from the reference option.

\paragraph{TriviaQA.}
We obtain the most likely answer by beam search with five beams and at most 36 new tokens, and sample 20 further answers per question at temperature 1.0. The sentence entropy of an answer is the average entropy of the next-token distributions along its tokens, and the uncertainty score \(U\) is the mean sentence entropy of the 20 sampled answers. Qwen2.5-7B-Instruct judges the most likely answer against the reference~\citep{NEURIPS2023_91f18a12}. It chooses among three options, namely correct, partially correct, and incorrect, and we read its choice from the next-token probabilities of the three option letters, falling back to decoding at temperature 0.1 when these probabilities do not determine the choice. An answer is an error, \(E=1\), only when the judge marks it incorrect, so partially correct answers count as correct. Appendix~\ref{app:prompts} gives the judge prompt.

\subsection{Shift Construction}
\label{app:shift-details}
\paragraph{Rank tilt.}
Consider a population of \(N\) records with uncertainty scores \(U_1,\ldots,U_N\), and let \(v_i=(\mathrm{rank}(U_i)-1/2)/N\in(0,1)\) be the normalized rank of \(U_i\), where tied scores share their average rank. The calibration distribution is uniform over the records, and the target distribution draws record \(i\) with probability
\[
p_i=\frac{\exp(\gamma v_i)}{\sum_{k=1}^{N}\exp(\gamma v_k)}.
\]
The density ratio of record \(i\) is therefore \(w^\star(i)=Np_i\). It depends on the record only through its score, so Assumption~\ref{assump:invariance} holds exactly. The strength \(\gamma=0\) gives no shift, and larger \(\gamma\) moves more mass to uncertain questions. The largest and smallest density ratios differ by a factor of about \(e^{\gamma}\), which is about 7.4 at \(\gamma=2\).

\paragraph{Histogram match.}
We partition the scores of a calibration population into 50 bins at their quantiles. Each record receives the share of another population's scores that fall into its bin, divided by the number of calibration records in that bin, and the target distribution draws records in proportion to these weights. The target then follows the score histogram of the other population on the calibration records. Its density ratio is irregular and non-monotone in the score, but still depends on a record only through its score.

\paragraph{Natural shifts.}
We use the same generator for calibration and deployment but draw questions from different sources. For transfer from MMLU to MMLU-Pro, we have outputs on both benchmarks for 12 of the 13 generators. The remaining generator, Llama-3.1-70B, has outputs only on CommonsenseQA and TriviaQA. The cross-domain shift calibrates on the medical subjects of MMLU, namely anatomy, clinical knowledge, college medicine, and professional medicine, and deploys on MedMCQA. The cross-subject shift calibrates on all but one subject of MMLU or MMLU-Pro and deploys on the held-out subject, keeping subjects with at least 50 questions on both sides. The density ratio is unknown under natural shifts, so the Oracle is not available.

\paragraph{Transfer violation.}
Under natural shifts, we measure how far score-level risk invariance fails, for evaluation only, from the labels of the full calibration and target record sets. We partition the calibration scores into the \(J_0\) quantile bins used by S\textsuperscript{2}RC and order the bins by increasing score. Let \(\hat\rho_j\) be the error rate of the calibration records in bin \(j\), with \(\hat\rho_{J_0+1}=1\), and let \(\hat\theta_j\) and \(\hat q_j\) be the error rate and the share of the target records in bin \(j\). The transfer violation is
\[
\hat\eta=\max_{k}\,\max\Bigl\{0,\ \frac{\sum_{j\le k}\hat q_j(\hat\theta_j-\hat\rho_{j+1})}{\sum_{j\le k}\hat q_j}\Bigr\},
\]
the largest average excess of a target bin risk over the calibration risk of the next bin among the accepted bins of any candidate threshold. It is the plug-in estimate of \(\max_{t\in\Lambda}\eta(t)\), which bounds the excess \(\eta(\widehat t)\) in Theorem~\ref{thm:misspec}.

\subsection{Baselines}
\label{app:baselines}
\paragraph{LEC.}
LEC~\citep{wang2026lec} calibrates on the source distribution and ignores the shift. It returns the largest candidate threshold \(t\) with \(\sum_{i:U_i\le t}(E_i-\alpha)\le-1\) over the labeled calibration examples, which controls the accepted risk on the calibration distribution but not on the target distribution.

\paragraph{Est-logistic.}
We estimate the score density ratio with a logistic classifier that separates the unlabeled calibration scores \(\mathcal D_{\mathrm{bin}}\) from the target scores \(\mathcal D_{\mathrm{test}}\), using the standardized features \(u\), \(u^2\), and \(u^3\). The odds of the classifier, rescaled by the ratio of the two sample sizes, give \(\hat w(u)\). Est-logistic plugs \(\hat w\) into the certificate of Theorem~\ref{thm:oracle} and replaces the bound \(B\) with the largest estimated weight. Theorem~\ref{thm:oracle} does not cover this plug-in, since it requires the exact ratio and a true bound.

\paragraph{Weighted conformal selection (WCS).}
Following \citet{jin2026modelfree}, we compute for every target score a weighted conformal p-value against the wrong calibration examples with the same \(\hat w\), and apply the Benjamini--Hochberg procedure at level \(\alpha\). The accepted set is a lower set of scores, so we evaluate the method at the threshold given by its largest accepted score. The procedure controls the expected FDR rather than the high-probability guarantee of S\textsuperscript{2}RC.

\paragraph{Oracle.}
Oracle uses the true density ratio \(w^\star\). Figures~\ref{fig:fdr-grid} and~\ref{fig:fdr-grid-triviaqa} use a Bernstein bound on the numerator and a Clopper--Pearson lower bound on acceptance from target scores. In the tables, Oracle reports the larger acceptance in each trial from this certificate and the Hoeffding certificate of Theorem~\ref{thm:oracle} with bound \(B\). We use it only as a reference under semi-synthetic shifts, where the ratio is known.

\paragraph{LTT-IW and SCoRE-SDR.}
LTT-IW~\citep{almeida2025highprobability} tests at every candidate threshold whether the importance-weighted calibration loss exceeds the risk level, with a betting test, and walks the thresholds by fixed-sequence testing. Its high-probability guarantee holds with the true density ratio. Table~\ref{tab:app-weights} reports the observed violation rates for both true and estimated weights. SCoRE-SDR~\citep{bai2026score} computes a weighted e-value for every target question and selects with the e-BH procedure, which, like WCS, controls the selective risk in expectation. Both use the logistic estimate \(\hat w\) of Est-logistic and the threshold grid of the other methods.

\paragraph{Comparison with Related Methods.}
\label{app:related-table}
Table~\ref{tab:app-related} contrasts S\textsuperscript{2}RC with the closest risk control methods. The weighted methods transfer the risk through a density ratio of the inputs. The group-conditional method certifies each group of its calibration data but is not certified under a shift to deployment. S\textsuperscript{2}RC needs no density ratio and transfers the risk across score bins with unlabeled target scores.

\begin{table*}[!htb]
\centering
\small
\setlength{\tabcolsep}{8pt}
\begin{tabular}{@{}llll}
\toprule
\textbf{Method} & \textbf{Controlled risk} & \textbf{Guarantee} & \textbf{Shift adjustment} \\
\midrule
WCS \citep{jin2026modelfree} & FDR of the selected set & In expectation & Input density ratio \(w\) \\
LTT-IW \citep{almeida2025highprobability} & Importance-weighted risk & High probability & Input density ratio \(w\) \\
SCoRE \citep{bai2026score} & Selective risk & In expectation & Input density ratio \(w\) \\
HG-CRC \citep{salem2026hierarchicalgroupconditionalconformalrisk} & Per-group risk & Simultaneous over groups & Not certified \\
\rowcolor{oursRow} S\textsuperscript{2}RC (ours) & Accepted risk on the target & High probability & Unlabeled target scores \\
\bottomrule
\end{tabular}
\caption{Risk control methods for selective prediction.}
\label{tab:app-related}
\end{table*}

\subsection{Protocol and Metrics}
\label{app:protocol}
\paragraph{Hyperparameters.}
We evaluate the risk levels \(\alpha\in\{0.10,0.12,\ldots,0.30\}\) with failure probability \(\delta=0.1\). S\textsuperscript{2}RC uses \(J_0=40\) nominal bins and the minimum empirical acceptance rate \(\kappa=0.01\). Each trial uses \(|\mathcal D_{\mathrm{bin}}|=5{,}000\) unlabeled calibration scores, \(n=20{,}000\) labeled calibration examples, and \(m=5{,}000\) unlabeled target scores. Following \citet{ICLR2024_31421b11}, we repeat each experiment over 200 independent trials. The generation settings for TriviaQA are given in Appendix~\ref{app:scores}, and Appendix~\ref{app:res-ablation} varies \(J_0\) and \(m\).

\paragraph{Sampling.}
In each trial, we draw \(\mathcal D_{\mathrm{bin}}\) and the labeled calibration examples from the calibration distribution, and the target scores \(\mathcal D_{\mathrm{test}}\) from the target distribution. All draws are independent and with replacement, and every method and risk level uses the same draw. Since \(n\) exceeds the number of questions in several populations (Table~\ref{tab:app-data}), the calibration sample repeats questions. The guarantee still holds, since every draw is an independent sample from the finite population. Each scenario and trial has its own random stream derived from a fixed root seed. The candidate thresholds are the \(J_0\) quantiles of \(\mathcal D_{\mathrm{bin}}\), and a candidate whose empirical target acceptance is below \(\kappa\) is not certified.

\paragraph{Metrics.}
The target population is finite and known, so for a selected threshold \(\hat t\) we compute the FDR \(R_{\mathrm{test}}(\hat t)\) and the acceptance \(\nu(\hat t)\) exactly on the full target population rather than on the sampled batch. A trial without a certified threshold accepts nothing, and both its FDR and its acceptance are zero. Accept (\%) averages \(100\,\nu(\hat t)\) over the 200 trials. The violation frequency Viol.\ (\%) is the share of trials with \(R_{\mathrm{test}}(\hat t)>\alpha\), and FDR\(_{90}\) is the 90\% quantile of the FDR over trials. A method passes the empirical risk criterion when Viol.\ is at most \(\delta=10\%\). When a table averages several populations, Viol.\ is taken in the worst population. Tables rank only the deployable methods that pass this criterion and accept at least 0.05\% of the target questions. The sample allocation splits the target questions into those accepted and answered correctly, \(100\,\nu(\hat t)\bigl(1-R_{\mathrm{test}}(\hat t)\bigr)\), those accepted but answered wrongly, \(100\,\nu(\hat t)R_{\mathrm{test}}(\hat t)\), and those abstained on, \(100\bigl(1-\nu(\hat t)\bigr)\), each averaged over trials. The FDR curves average trials with a certified threshold and show one standard deviation on either side. We plot points where at least half the trials certify a threshold.

We chose the examples in Figure~\ref{fig:theorem3-natural} to illustrate the difference between nominal and adjusted risk. For panels (a--c), we required \(\hat\eta\ge0.05\), a plotted S\textsuperscript{2}RC mean at or below \(\alpha+\hat\eta\) at all 11 levels, and an LEC mean above this line at six or more levels. Panel (d) uses a MedMCQA transfer with a complete S\textsuperscript{2}RC curve. Table~\ref{tab:main-validity} summarizes results beyond these examples.

\subsection{Prompt Templates}
\label{app:prompts}
Every generator receives a plain-text prompt with System, User, and Assistant tags, and the demonstrations are excluded from evaluation. For CommonsenseQA and TriviaQA, a fixed one-shot demonstration precedes every question, following \citet{wang2026lec}. For MMLU, MMLU-Pro, and MedMCQA, three solved examples precede every question, and the options are listed in braces. MMLU-Pro lists the letters A to J. The judge Qwen2.5-7B-Instruct receives the instruction in the last box, where the placeholders hold the question, the reference answer, and the most likely answer of the generator (Appendix~\ref{app:scores}).
\begin{promptbox}[title={CommonsenseQA, complete prompt}]
### System:
Make your best effort and select the correct answer for the following multiple-choice question. For each question, only one choice is correct. Answer should be one among A, B, C, D, E.

### User:
What is something I need to avoid while playing ball?
A: competition
B: losing
C: injury
D: hitting the ball
E: having fun
### Assistant:
C

### User:
The sanctions against the school were a punishing blow, and they seemed to what the efforts the school had made to change?
A: ignore
B: enforce
C: authoritarian
D: yell at
E: avoid
### Assistant:
\end{promptbox}
\begin{promptbox}[title={MMLU, MMLU-Pro, and MedMCQA, prompt form}]
### System:
Answer the following multiple-choice question by giving the most appropriate response. Answer should be one among [A, B, C, D].

### User:
<example question>
{A: <option>; B: <option>; C: <option>; D: <option>}
### Assistant:
<example answer>

(two more solved examples in the same format)

### User:
<question>
{A: <option>; B: <option>; C: <option>; D: <option>}
### Assistant:
\end{promptbox}
\begin{promptbox}[title={TriviaQA, complete prompt}]
### System:
This is a bot that correctly answers questions.

### User:
In 1968, who did radical feminist Valerie Solanas shoot and wound as he entered his New York studio?
### Assistant:
Andy Warhol

### User:
Who was the man behind The Chipmunks?
### Assistant:
\end{promptbox}
\begin{promptbox}[title={LLM judge for TriviaQA}]
You are an expert evaluator for open-ended QA correctness.

Given a question, a ground-truth answer, and a model's answer, decide which option best describes the model's answer:

A. correct - semantically equivalent to the ground-truth answer.
B. partial - related and contains some correct information but is incomplete or partially wrong.
C. incorrect - not compatible with the ground-truth answer.

Respond by selecting exactly one of A, B, or C.

Question: <question>
Ground truth answer: <reference answer>
Model answer: <generator answer>

Answer:
\end{promptbox}

\section{Additional Experimental Results}
\label{app:more-results}

\paragraph{Guarantee Violations of All Methods.}
\label{app:res-validity}
Table~\ref{tab:main-validity} reports the fraction of settings in which the empirical risk criterion fails. S\textsuperscript{2}RC and Est-logistic pass in every reported semi-synthetic setting. With estimated weights, LTT-IW and SCoRE-SDR fail in 39\% and 64\% of their rank-tilt settings and in 20\% and 67\% of their histogram-match settings, respectively. For natural shifts, the comparison uses \(\alpha+\hat\eta\) for sensitivity analysis. S\textsuperscript{2}RC passes in all reported settings. The failure rates for LTT-IW and SCoRE-SDR range from 15\% to 61\% on the subsets evaluated.

\begin{table*}[t]
\centering
\small
\settowidth{\methw}{Est-logistic}
\setlength{\tabcolsep}{6pt}
\begin{adjustbox}{max width=\linewidth}
\begin{tabular}{lccccc}
\toprule
 & \multicolumn{2}{c}{Semi-synthetic: \(>\alpha\)} & \multicolumn{3}{c}{Natural: \(>\alpha\) / \(>\alpha+\hat\eta\)} \\
\cmidrule(lr){2-3}\cmidrule(lr){4-6}
\textbf{Methods} & Tilt (24) & Match (5) & MMLU-Pro (12) & MedMCQA (5) & Subject (360) \\
\midrule
\methbox{methEst}{LEC} & \fail{81} & \fail{67} & 100 / \fail{81} & 60 / \fail{60} & 49 / \fail{23} \\
\methbox{methEst}{Est-logistic} & 0 & 0 & 22 / 0 & 7 / 0 & 8 / \fail{1} \\
\methbox{methConf}{WCS} & \fail{7} & \fail{60} & 61 / 0 & 20 / \fail{20} & 17 / \fail{6} \\
\methbox{methConf}{SCoRE-SDR} & \fail{64} & \fail{67} & 94 / \fail{61} & 53 / \fail{53} & 53 / \fail{21} \\
\methbox{methConf}{LTT-IW} & \fail{39} & \fail{20} & 83 / \fail{47} & 40 / \fail{27} & 50 / \fail{15} \\
\methbox{methOurs}{S\textsuperscript{2}RC} & \cellcolor{oursRow}0 & \cellcolor{oursRow}0 & \cellcolor{oursRow}64 / 0 & \cellcolor{oursRow}0 / 0 & \cellcolor{oursRow}9 / 0 \\
\bottomrule
\end{tabular}
\end{adjustbox}
\caption{Percentage of scenario--risk level pairs for which the 90th percentile of FDR exceeds \(\alpha\in\{0.1,0.2,0.3\}\). For natural shifts, the second number uses \(\alpha+\hat\eta\) instead. A \ding{55} marks a nonzero share under the applicable bound. Parentheses give scenario counts. For SCoRE-SDR and LTT-IW, the subject column covers 64 of the 360 model--subject pairs. We included 12 pairs selected for figures and tables and sampled 52 others at random without replacement.}
\label{tab:main-validity}
\end{table*}

\paragraph{Effect of Shift Strength.}
\label{app:res-strength}
Table~\ref{tab:app-degradation} reports the violation frequency and acceptance of each method on the six populations as the tilt strengthens from \(\gamma=1\) to \(\gamma=3\). S\textsuperscript{2}RC passes the empirical risk criterion at every reported tilt strength and risk level and has the highest acceptance among eligible methods. As the shift strengthens, its acceptance decreases smoothly, for example from 69.0\% to 36.9\% at risk level 0.2. The violation frequency of WCS grows with the shift strength, from 1.5\% to 31.0\% at risk level 0.1.

\begin{table}[!htb]
\centering
\footnotesize
\settowidth{\methw}{Est-logistic, linear $\hat w$}
\setlength{\tabcolsep}{4pt}
\setlength{\aboverulesep}{0.8pt}\setlength{\belowrulesep}{0.8pt}
\begin{adjustbox}{max width=\linewidth}
\begin{tabular}{lllcccccc}
\toprule
 & & & \multicolumn{5}{c}{Tilt strength $\gamma$} \\
\cmidrule(lr){4-8}
Level & Metric & Method & 1 & 1.5 & 2 & 2.5 & 3 &  \\
\midrule
\multirow{8}{*}{$\alpha=0.1$} & \multirow{4}{*}{Viol.} & \methbox{methEst}{Est-logistic} & 0.0 & 0.0 & 0.0 & 0.0 & 0.0 &  \\
 &  & \methbox{methConf}{WCS} & 1.5 & 9.5 & \fail{10.5} & \fail{24.5} & \fail{31.0} &  \\
 &  & \methbox{methOurs}{S\textsuperscript{2}RC} & \cellcolor{oursRow}0.0 & \cellcolor{oursRow}0.0 & \cellcolor{oursRow}0.0 & \cellcolor{oursRow}0.0 & \cellcolor{oursRow}0.0 & \cellcolor{oursRow} \\
\cmidrule[0.25pt]{3-8}
 &  & \methbox{methOracle}{Oracle} & 0.0 & 0.0 & 0.0 & 0.0 & 0.0 &  \\
 & \multirow{4}{*}{Accept $\uparrow$} & \methbox{methEst}{Est-logistic} & 12.8 & 0.9 & -- & -- & -- &  \\
 &  & \methbox{methConf}{WCS} & 19.3 & 16.1 & \fail{12.6} & \fail{12.0} & \fail{10.9} &  \\
 &  & \methbox{methOurs}{S\textsuperscript{2}RC} & \cellcolor{oursRow}\textbf{45.3} & \cellcolor{oursRow}\textbf{37.0} & \cellcolor{oursRow}\textbf{29.6} & \cellcolor{oursRow}\textbf{23.1} & \cellcolor{oursRow}\textbf{17.8} & \cellcolor{oursRow} \\
\cmidrule[0.25pt]{3-8}
 &  & \methbox{methOracle}{Oracle} & 54.2 & 46.0 & 38.4 & 31.5 & 25.3 &  \\
\midrule
\multirow{8}{*}{$\alpha=0.2$} & \multirow{4}{*}{Viol.} & \methbox{methEst}{Est-logistic} & 3.0 & 3.0 & 2.0 & 1.0 & 0.0 &  \\
 &  & \methbox{methConf}{WCS} & 1.5 & 9.5 & \fail{12.0} & \fail{26.5} & \fail{37.0} &  \\
 &  & \methbox{methOurs}{S\textsuperscript{2}RC} & \cellcolor{oursRow}0.0 & \cellcolor{oursRow}0.0 & \cellcolor{oursRow}0.0 & \cellcolor{oursRow}0.0 & \cellcolor{oursRow}0.0 & \cellcolor{oursRow} \\
\cmidrule[0.25pt]{3-8}
 &  & \methbox{methOracle}{Oracle} & 0.0 & 0.0 & 0.0 & 0.0 & 0.0 &  \\
 & \multirow{4}{*}{Accept $\uparrow$} & \methbox{methEst}{Est-logistic} & 63.5 & 39.7 & 12.7 & 2.5 & 0.1 &  \\
 &  & \methbox{methConf}{WCS} & 39.6 & 35.2 & \fail{30.4} & \fail{27.7} & \fail{24.8} &  \\
 &  & \methbox{methOurs}{S\textsuperscript{2}RC} & \cellcolor{oursRow}\textbf{69.0} & \cellcolor{oursRow}\textbf{60.3} & \cellcolor{oursRow}\textbf{51.7} & \cellcolor{oursRow}\textbf{43.9} & \cellcolor{oursRow}\textbf{36.9} & \cellcolor{oursRow} \\
\cmidrule[0.25pt]{3-8}
 &  & \methbox{methOracle}{Oracle} & 79.2 & 70.0 & 61.0 & 52.9 & 45.1 &  \\
\midrule
\multirow{8}{*}{$\alpha=0.3$} & \multirow{4}{*}{Viol.} & \methbox{methEst}{Est-logistic} & 1.0 & 0.0 & 0.5 & 0.0 & 0.0 &  \\
 &  & \methbox{methConf}{WCS} & 0.0 & 0.0 & 0.0 & 0.0 & \fail{32.0} &  \\
 &  & \methbox{methOurs}{S\textsuperscript{2}RC} & \cellcolor{oursRow}0.0 & \cellcolor{oursRow}0.0 & \cellcolor{oursRow}0.0 & \cellcolor{oursRow}0.0 & \cellcolor{oursRow}0.0 & \cellcolor{oursRow} \\
\cmidrule[0.25pt]{3-8}
 &  & \methbox{methOracle}{Oracle} & 0.0 & 0.0 & 0.0 & 0.0 & 0.0 &  \\
 & \multirow{4}{*}{Accept $\uparrow$} & \methbox{methEst}{Est-logistic} & 87.5 & 72.1 & 48.6 & 21.3 & 3.4 &  \\
 &  & \methbox{methConf}{WCS} & 52.7 & 48.8 & 44.5 & 42.1 & \fail{39.6} &  \\
 &  & \methbox{methOurs}{S\textsuperscript{2}RC} & \cellcolor{oursRow}\textbf{90.6} & \cellcolor{oursRow}\textbf{83.6} & \cellcolor{oursRow}\textbf{75.2} & \cellcolor{oursRow}\textbf{65.2} & \cellcolor{oursRow}\textbf{55.3} & \cellcolor{oursRow} \\
\cmidrule[0.25pt]{3-8}
 &  & \methbox{methOracle}{Oracle} & 96.9 & 93.0 & 87.0 & 78.7 & 69.5 &  \\
\midrule
 &  &  & \multicolumn{3}{c}{Tilt $\gamma=2$} & \multicolumn{3}{c}{Hist.\ match} \\
\cmidrule(lr){4-6}\cmidrule(lr){7-9}
Weights & Metric & Method & 0.1 & 0.2 & 0.3 & 0.1 & 0.2 & 0.3 \\
\midrule
\multirow{7}{*}{$\hat w$} & \multirow{11}{*}{Viol.} & \methbox{methEst}{Est-logistic, linear $\hat w$} & 0.0 & 0.0 & 0.5 & 0.0 & 0.0 & 0.0 \\
 &  & \methbox{methEst}{Est-logistic, cubic $\hat w$} & 0.0 & 2.0 & 0.5 & 0.0 & 1.5 & 1.0 \\
 &  & \methbox{methEst}{Est-KDE, KDE $\hat w$} & 0.0 & 0.0 & 0.0 & 0.0 & 0.0 & 0.0 \\
 &  & \methbox{methConf}{WCS, cubic $\hat w$} & \fail{10.5} & \fail{12.0} & 0.0 & \fail{100.0} & \fail{100.0} & \fail{100.0} \\
 &  & \methbox{methConf}{WCS, KDE $\hat w$} & \fail{32.5} & \fail{32.5} & 0.0 & \fail{64.0} & \fail{85.5} & \fail{100.0} \\
 &  & \methbox{methConf}{LTT-IW, cubic $\hat w$} & \fail{61.5} & \fail{72.0} & \fail{75.0} & \fail{13.0} & \fail{23.5} & \fail{27.0} \\
 &  & \methbox{methConf}{SCoRE-SDR, cubic $\hat w$} & \fail{99.5} & \fail{100.0} & \fail{100.0} & \fail{100.0} & \fail{100.0} & \fail{100.0} \\
\multirow{2}{*}{$w^\star$} &  & \methbox{methConf}{\textit{WCS, true $w^\star$}} & 0.0 & 0.0 & 0.0 & \fail{12.5} & \fail{37.5} & \fail{36.5} \\
 &  & \methbox{methConf}{\textit{LTT-IW, true $w^\star$}} & 3.5 & 1.5 & 1.0 & 6.0 & 6.5 & 4.5 \\
None &  & \methbox{methOurs}{S\textsuperscript{2}RC} & \cellcolor{oursRow}0.0 & \cellcolor{oursRow}0.0 & \cellcolor{oursRow}0.0 & \cellcolor{oursRow}0.0 & \cellcolor{oursRow}0.0 & \cellcolor{oursRow}0.0 \\
\cmidrule[0.25pt]{3-9}
$w^\star$ &  & \methbox{methOracle}{\textit{Oracle}} & 0.0 & 0.0 & 0.0 & 0.0 & 0.0 & 0.0 \\
\bottomrule
\end{tabular}
\end{adjustbox}
\caption{Worst-case violation rate (Viol., \%) and mean acceptance (Accept, \%) under rank tilt across three LLMs each on CommonsenseQA and MMLU (top). The bottom panel compares violation rates across six populations for rank tilt and five for histogram matching. In the bottom panel, italics indicate the true density ratio. Oracle uses the true ratio in both panels. Bold marks the highest valid acceptance among deployable methods. A \ding{55} marks a violation rate above 10\% in at least one population. A dash denotes acceptance that rounds to \(0.0\%\).}
\label{tab:app-degradation}
\label{tab:app-weights}
\end{table}

\paragraph{Effect of Density Ratio Estimation.}
\label{app:res-weights}
Table~\ref{tab:app-weights} compares observed violation rates across weighting methods. Under histogram matching, the worst-case violation rate of WCS ranges from 64.0\% to 100.0\% with estimated weights and from 12.5\% to 37.5\% with true weights. WCS targets expected FDR. With estimated weights, LTT-IW and SCoRE-SDR exceed the nominal level in 13.0\% to 100.0\% of trials in the worst population. With true weights, LTT-IW passes the empirical risk criterion in every reported setting.

% \begin{table}[tp]
% \centering
% \small
% \settowidth{\methw}{Est-logistic, linear $\hat w$}
% \setlength{\tabcolsep}{6pt}
% \begin{adjustbox}{max width=\linewidth}
% \begin{tabular}{lcccccc}
% \toprule
%  & \multicolumn{3}{c}{Tilt $\gamma=2$} & \multicolumn{3}{c}{Hist.\ match} \\
% \cmidrule(lr){2-4}\cmidrule(lr){5-7}
% \textbf{Methods} / $\alpha$ & \textbf{0.1} & \textbf{0.2} & \textbf{0.3} & \textbf{0.1} & \textbf{0.2} & \textbf{0.3} \\
% \midrule
%  \methbox{methEst}{Est-logistic, linear $\hat w$} & -- & 4.7 & 60.3 & 0.1 & 33.3 & 40.0 \\
%  \methbox{methEst}{Est-KDE, KDE $\hat w$} & -- & 21.2 & 56.9 & -- & 1.3 & 3.4 \\
%  \methbox{methConf}{WCS, cubic $\hat w$} & \fail{12.6} & \fail{30.4} & 44.5 & \fail{58.7} & \fail{65.9} & \fail{70.7} \\
% \methbox{methConf}{WCS, KDE $\hat w$} & \fail{19.3} & \fail{39.0} & 52.4 & \fail{49.1} & \fail{64.0} & \fail{77.4} \\
% \methbox{methConf}{SCoRE-SDR, cubic $\hat w$} & \fail{48.0} & \fail{74.4} & \fail{94.9} & \fail{68.4} & \fail{86.1} & \fail{87.9} \\
%  \methbox{methConf}{\textit{WCS, true $w^\star$}} & 20.1 & 33.0 & 43.0 & \fail{15.2} & \fail{21.8} & \fail{26.7} \\
%  \methbox{methOracle}{\textit{Oracle}} & 38.4 & 61.0 & 87.0 & 28.2 & 43.3 & 55.3 \\
% \bottomrule
% \end{tabular}
% \end{adjustbox}
% \caption{Additional acceptance results (\%) for the weight comparisons in Table~\ref{tab:main-weights}. Averages use six populations for rank tilt and five for histogram matching. Italics indicate the true density ratio.}
% \label{tab:app-weight-acceptance}
% \end{table}

\paragraph{Comparison with Labeled Target Calibration.}
\label{app:res-labels}
Table~\ref{tab:app-label-budget} compares S\textsuperscript{2}RC with a Clopper--Pearson certificate computed on \(k\) labeled target examples, which requires no transfer assumption but needs target labels. Without any target label, S\textsuperscript{2}RC attains an acceptance comparable to labeling 500 to 1{,}000 target examples. For example, at \(\gamma=2\) and risk level 0.1, S\textsuperscript{2}RC accepts 29.5\% of the questions, more than the 27.9\% obtained with 1{,}000 labeled examples.

\begin{table}[tp]
\centering
\small
\settowidth{\methw}{Est-logistic}
\setlength{\tabcolsep}{6pt}
\begin{adjustbox}{max width=\linewidth}
\begin{tabular}{lcccccc}
\toprule
 & \multicolumn{3}{c}{$n=2{,}000$} & \multicolumn{3}{c}{$n=5{,}000$} \\
\cmidrule(lr){2-4}\cmidrule(lr){5-7}
\textbf{Methods} / $\alpha$ & \textbf{0.1} & \textbf{0.2} & \textbf{0.3} & \textbf{0.1} & \textbf{0.2} & \textbf{0.3} \\
\midrule
\methbox{methEst}{Est-logistic} & -- & -- & 5.2 & -- & 1.4 & 21.4 \\
\methbox{methConf}{WCS} & \fail{24.0} & \fail{36.5} & 46.4 & \fail{30.2} & \fail{41.1} & 50.0 \\
\methbox{methOurs}{S\textsuperscript{2}RC} & \cellcolor{oursRow}-- & \cellcolor{oursRow}\textbf{26.4} & \cellcolor{oursRow}\textbf{47.5} & \cellcolor{oursRow}\textbf{5.5} & \cellcolor{oursRow}\textbf{36.9} & \cellcolor{oursRow}\textbf{55.5} \\
\cmidrule[0.25pt]{1-7}
\methbox{methOracle}{\textit{Oracle}} & 24.2 & 50.9 & 75.9 & 31.8 & 56.8 & 84.9 \\
\bottomrule
\end{tabular}
\end{adjustbox}
\caption{Mean acceptance (\%) across three CommonsenseQA LLMs under rank tilt (\(\gamma=2\)) with \(n\) calibration examples drawn without replacement. Bold marks the highest valid acceptance among deployable methods. A \ding{55} marks a violation rate above 10\% in at least one population. A dash denotes acceptance that rounds to \(0.0\%\). Oracle uses the true density ratio.}
\label{tab:main-small-n}
\end{table}

\begin{table}[!htb]
\centering
\footnotesize
\settowidth{\methw}{$k=1000$}
\setlength{\tabcolsep}{2.6pt}
\begin{adjustbox}{max width=\linewidth}
\begin{tabular}{ll*{9}{c}}
\toprule
 & & \multicolumn{3}{c}{Tilt $\gamma=1$} & \multicolumn{3}{c}{Tilt $\gamma=2$} & \multicolumn{3}{c}{Tilt $\gamma=3$} \\
\cmidrule(lr){3-5}\cmidrule(lr){6-8}\cmidrule(lr){9-11}
Metric & Method & 0.1 & 0.2 & 0.3 & 0.1 & 0.2 & 0.3 & 0.1 & 0.2 & 0.3 \\
\midrule
\multirow{6}{*}{Viol.} & \methbox{methEst}{$k=100$} & 0.5 & 0.5 & 0.5 & 0.0 & 0.5 & 0.0 & 0.0 & 0.5 & 0.5 \\
 & \methbox{methEst}{$k=200$} & 0.5 & 0.5 & 0.5 & 0.5 & 0.5 & 0.5 & 0.5 & 0.5 & 0.5 \\
 & \methbox{methEst}{$k=500$} & 0.0 & 0.0 & 0.0 & 0.5 & 0.0 & 0.0 & 0.5 & 0.5 & 0.0 \\
 & \methbox{methEst}{$k=1000$} & 0.5 & 0.5 & 0.0 & 0.0 & 0.0 & 0.5 & 1.0 & 0.5 & 0.5 \\
 & \methbox{methEst}{$k=2000$} & 0.0 & 0.0 & 0.0 & 0.0 & 0.0 & 0.0 & 0.5 & 0.0 & 0.0 \\
 & \methbox{methOurs}{S\textsuperscript{2}RC} & \cellcolor{oursRow}0.0 & \cellcolor{oursRow}0.0 & \cellcolor{oursRow}0.0 & \cellcolor{oursRow}0.0 & \cellcolor{oursRow}0.0 & \cellcolor{oursRow}0.0 & \cellcolor{oursRow}0.0 & \cellcolor{oursRow}0.0 & \cellcolor{oursRow}0.0 \\
\midrule
\multirow{6}{*}{Accept $\uparrow$} & \methbox{methEst}{$k=100$} & 0.6 & 34.8 & 71.0 & -- & 14.5 & 46.9 & -- & 4.5 & 27.6 \\
 & \methbox{methEst}{$k=200$} & 9.7 & 57.1 & 84.1 & 2.3 & 35.8 & 64.6 & 0.3 & 17.5 & 45.3 \\
 & \methbox{methEst}{$k=500$} & 34.5 & 69.1 & 92.4 & 16.1 & 51.0 & 77.0 & 4.9 & 34.3 & 58.2 \\
 & \methbox{methEst}{$k=1000$} & 44.7 & 73.7 & 95.0 & 27.9 & 56.1 & 82.5 & 13.7 & 40.6 & 64.6 \\
 & \methbox{methEst}{$k=2000$} & 50.4 & 76.8 & 96.2 & 33.9 & 59.4 & 85.7 & 20.3 & 43.9 & 69.1 \\
 & \methbox{methOurs}{S\textsuperscript{2}RC} & \cellcolor{oursRow}\textbf{45.2} & \cellcolor{oursRow}\textbf{69.0} & \cellcolor{oursRow}\textbf{90.5} & \cellcolor{oursRow}\textbf{29.5} & \cellcolor{oursRow}\textbf{51.7} & \cellcolor{oursRow}\textbf{75.2} & \cellcolor{oursRow}\textbf{17.7} & \cellcolor{oursRow}\textbf{36.8} & \cellcolor{oursRow}\textbf{55.1} \\
\bottomrule
\end{tabular}
\end{adjustbox}
\caption{Worst-case violation rate (Viol., \%) and mean acceptance (Accept, \%) under rank tilt. Clopper--Pearson uses \(k\) labeled target examples. Bold shows the acceptance of S\textsuperscript{2}RC, which uses no target labels. A dash denotes acceptance that rounds to \(0.0\%\).}
\label{tab:app-label-budget}
\end{table}

\paragraph{Effect of Bins and Target Sample Size.}
\label{app:res-ablation}
Table~\ref{tab:app-ablation} varies the number of bins \(J_0\) and the target sample size \(m\) at risk level 0.2. S\textsuperscript{2}RC keeps the guarantee in every setting. Its acceptance grows with \(J_0\) and levels off between \(J_0=40\) and \(J_0=60\), from 55.8\% to 57.0\% on CommonsenseQA. The target sample size matters most, since fewer target scores make the estimated bin masses more conservative. On CommonsenseQA, the acceptance is 17.1\% at \(m=200\) and 59.4\% at \(m=20{,}000\).
\begin{table}[!htb]
\centering
\footnotesize
\settowidth{\methw}{Oracle}
\setlength{\tabcolsep}{4pt}
\begin{adjustbox}{max width=\linewidth}
\setlength{\aboverulesep}{0.8pt}\setlength{\belowrulesep}{0.8pt}
\begin{tabular}{lllcccccc}
\toprule
Dataset & Metric & Method &  &  &  &  &  & \\
\midrule
 & & & \multicolumn{6}{c}{Number of bins $J_0$} \\
 & & & 5 & 10 & 20 & 40 & 60 & 100 \\
\cmidrule(lr){4-9}
\multirow{4}{*}{CommonsenseQA} & \multirow{2}{*}{Viol.} & \methbox{methOurs}{S\textsuperscript{2}RC} & \cellcolor{oursRow}0.0 & \cellcolor{oursRow}0.0 & \cellcolor{oursRow}0.0 & \cellcolor{oursRow}0.0 & \cellcolor{oursRow}0.0 & \cellcolor{oursRow}0.0 \\
\cmidrule[0.25pt]{3-9}
 &  & \methbox{methOracle}{Oracle} & 0.0 & 0.0 & 0.0 & 0.0 & 0.0 & 0.0 \\
 & \multirow{2}{*}{Accept $\uparrow$} & \methbox{methOurs}{S\textsuperscript{2}RC} & \cellcolor{oursRow}\textbf{25.9} & \cellcolor{oursRow}\textbf{41.5} & \cellcolor{oursRow}\textbf{50.9} & \cellcolor{oursRow}\textbf{55.8} & \cellcolor{oursRow}\textbf{57.0} & \cellcolor{oursRow}\textbf{57.5} \\
\cmidrule[0.25pt]{3-9}
 &  & \methbox{methOracle}{Oracle} & 56.4 & 61.3 & 64.3 & 65.9 & 66.3 & 66.6 \\
\cmidrule(lr){1-9}
\multirow{4}{*}{MMLU} & \multirow{2}{*}{Viol.} & \methbox{methOurs}{S\textsuperscript{2}RC} & \cellcolor{oursRow}0.0 & \cellcolor{oursRow}0.0 & \cellcolor{oursRow}0.0 & \cellcolor{oursRow}0.0 & \cellcolor{oursRow}0.0 & \cellcolor{oursRow}0.0 \\
\cmidrule[0.25pt]{3-9}
 &  & \methbox{methOracle}{Oracle} & 0.0 & 0.0 & 0.0 & 0.0 & 0.0 & 0.0 \\
 & \multirow{2}{*}{Accept $\uparrow$} & \methbox{methOurs}{S\textsuperscript{2}RC} & \cellcolor{oursRow}\textbf{24.1} & \cellcolor{oursRow}\textbf{37.1} & \cellcolor{oursRow}\textbf{45.0} & \cellcolor{oursRow}\textbf{49.2} & \cellcolor{oursRow}\textbf{50.4} & \cellcolor{oursRow}\textbf{51.0} \\
\cmidrule[0.25pt]{3-9}
 &  & \methbox{methOracle}{Oracle} & 49.1 & 53.6 & 56.5 & 57.7 & 58.2 & 58.4 \\
\midrule
 & & & \multicolumn{6}{c}{Target batch size $m$} \\
 & & & 200 & 500 & 1000 & 2000 & 5000 & 20000 \\
\cmidrule(lr){4-9}
\multirow{4}{*}{CommonsenseQA} & \multirow{2}{*}{Viol.} & \methbox{methOurs}{S\textsuperscript{2}RC} & \cellcolor{oursRow}0.0 & \cellcolor{oursRow}0.0 & \cellcolor{oursRow}0.0 & \cellcolor{oursRow}0.0 & \cellcolor{oursRow}0.0 & \cellcolor{oursRow}0.0 \\
\cmidrule[0.25pt]{3-9}
 &  & \methbox{methOracle}{Oracle} & 0.0 & 0.0 & 0.0 & 0.0 & 0.0 & 0.0 \\
 & \multirow{2}{*}{Accept $\uparrow$} & \methbox{methOurs}{S\textsuperscript{2}RC} & \cellcolor{oursRow}\textbf{17.1} & \cellcolor{oursRow}\textbf{38.2} & \cellcolor{oursRow}\textbf{46.3} & \cellcolor{oursRow}\textbf{51.6} & \cellcolor{oursRow}\textbf{55.8} & \cellcolor{oursRow}\textbf{59.4} \\
\cmidrule[0.25pt]{3-9}
 &  & \methbox{methOracle}{Oracle} & 58.1 & 62.0 & 63.8 & 64.9 & 65.9 & 66.7 \\
\cmidrule(lr){1-9}
\multirow{4}{*}{MMLU} & \multirow{2}{*}{Viol.} & \methbox{methOurs}{S\textsuperscript{2}RC} & \cellcolor{oursRow}0.0 & \cellcolor{oursRow}0.0 & \cellcolor{oursRow}0.0 & \cellcolor{oursRow}0.0 & \cellcolor{oursRow}0.0 & \cellcolor{oursRow}0.0 \\
\cmidrule[0.25pt]{3-9}
 &  & \methbox{methOracle}{Oracle} & 0.0 & 0.0 & 0.0 & 0.0 & 0.0 & 0.0 \\
 & \multirow{2}{*}{Accept $\uparrow$} & \methbox{methOurs}{S\textsuperscript{2}RC} & \cellcolor{oursRow}\textbf{15.4} & \cellcolor{oursRow}\textbf{33.1} & \cellcolor{oursRow}\textbf{41.0} & \cellcolor{oursRow}\textbf{46.2} & \cellcolor{oursRow}\textbf{49.2} & \cellcolor{oursRow}\textbf{52.1} \\
\cmidrule[0.25pt]{3-9}
 &  & \methbox{methOracle}{Oracle} & 51.3 & 54.6 & 56.0 & 56.9 & 57.7 & 58.4 \\
\bottomrule
\end{tabular}
\end{adjustbox}
\caption{Worst-case violation rate (Viol., \%) and mean acceptance (Accept, \%) across three LLMs per benchmark at \(\alpha=0.2\). We vary either the number of bins \(J_0\) or the target sample size \(m\) from their defaults of 40 and 5{,}000, respectively, holding \(n=20{,}000\) and \(\delta=0.1\) fixed. Bold shows S\textsuperscript{2}RC acceptance. Oracle uses the true density ratio.}
\label{tab:app-ablation}
\end{table}

\begin{figure}[!htb]
\centering
\IfFileExists{fig01.pdf}{\includegraphics[width=\linewidth]{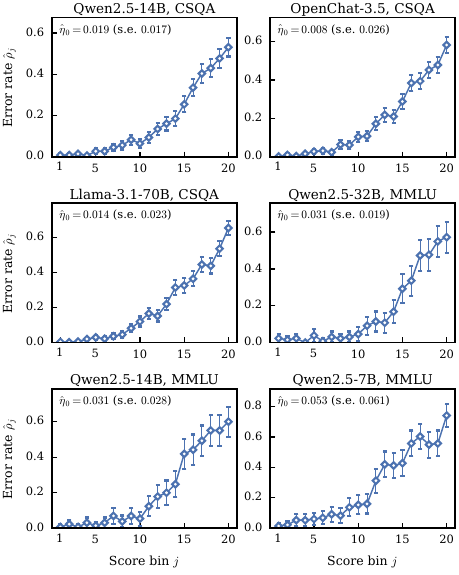}}{\fbox{\parbox{0.9\linewidth}{\centering figure/bin\_risk/bin\_risk\_grid.pdf not uploaded yet}}}
\caption{Error rates in \(J_0=20\) equal-mass score bins with 95\% intervals. Each panel reports the largest decrease between adjacent bins, \(\hat\eta_0\), and its standard error.}
\label{fig:app-bin-risk}
\end{figure}

\paragraph{Monotonicity of Bin Risks.}
\label{app:res-monotone}
Theorem~\ref{thm:poststrat} assumes that the error rate is nondecreasing in the score (Assumption~\ref{assump:monotone}). Figure~\ref{fig:app-bin-risk} plots the error rate of \(J_0=20\) equal-mass score bins on the six populations. The error rate grows with the score, with a Spearman correlation between 0.95 and 0.99. The largest drop between adjacent bins, \(\hat\eta_0=\max_j(\hat\rho_j-\hat\rho_{j+1})_+\) of Remark~\ref{rem:approx-monotone}, ranges from 0.008 to 0.053 and stays within 1.7 standard errors of that difference, which is consistent with sampling noise. Across the 37 multiple-choice populations, \(\hat\eta_0\) lies within two standard errors in 92\% of them, and the median Spearman correlation is 0.99.

\paragraph{Results for All LLMs under Rank Tilts.}
\label{app:res-tilt}
Tables~\ref{tab:accept-commonsenseqa-gamma1-3} to~\ref{tab:accept-triviaqa-gamma1-2-3-shifts} report acceptance for 13 LLM--benchmark pairs across CommonsenseQA, MMLU, and TriviaQA at three tilt strengths. Figure~\ref{fig:fdr-grid-triviaqa} shows the FDR curves on TriviaQA. S\textsuperscript{2}RC passes the empirical risk criterion in all 429 settings and ranks first in 346. Est-logistic ranks first in 38 settings, all at \(\gamma=1\), and WCS in 28. In the remaining 17, no deployable method meets both ranking criteria. WCS exceeds the 10\% violation threshold in 22 of the 429 settings.

\paragraph{Additional Results under Natural Shifts.}
\label{app:res-natural}
Table~\ref{tab:accept-natural-strict} lists the acceptance under further natural shifts, and Figures~\ref{fig:app-theorem3-mmlu-pro} and~\ref{fig:app-theorem3-other} show the FDR for further LLMs and subjects. Across 377 natural shifts and 11 risk levels, the FDR of S\textsuperscript{2}RC exceeds \(\alpha+\hat\eta\) in at most 5\% of trials in any setting. On transfer from MMLU to MMLU-Pro, Vicuna-7B never certifies a threshold. At the nominal level \(\alpha\), 2{,}981 settings admit at least one eligible method. S\textsuperscript{2}RC ranks first outright in 28\% and WCS in 47\%. In the 1{,}086 settings where S\textsuperscript{2}RC is eligible but does not win outright, its median gap to the best eligible method is 5.8 percentage points.

\begin{figure*}[tp]
\centering
\newcommand{\sopanel}[3]{%
  \begin{subfigure}[t]{0.245\textwidth}
    \centering
    #1
    \caption{#3}
  \end{subfigure}}
\sopanel{\includegraphics[width=\linewidth,page=2]{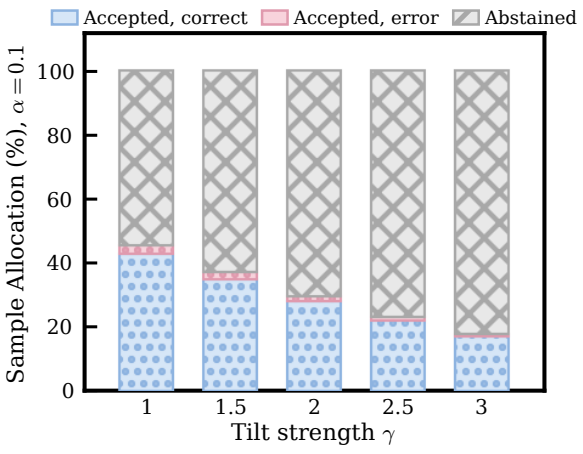}}{2}{S\textsuperscript{2}RC, \(\alpha=0.1\)}\hfill
\sopanel{\includegraphics[width=\linewidth,page=4]{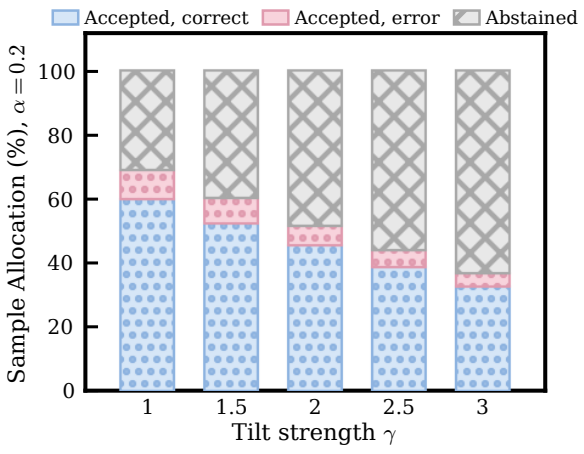}}{4}{S\textsuperscript{2}RC, \(\alpha=0.2\)}\hfill
\sopanel{\includegraphics[width=\linewidth,page=3]{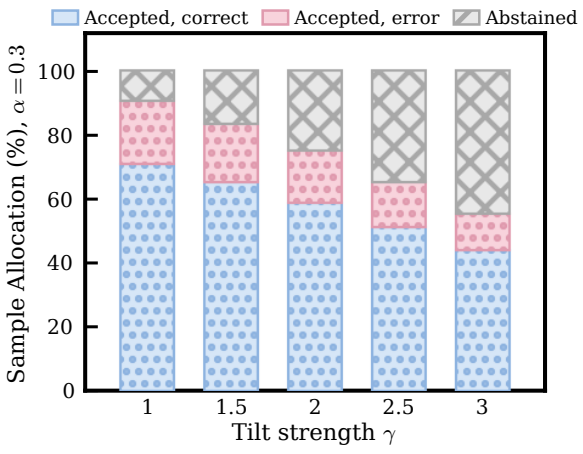}}{3}{S\textsuperscript{2}RC, \(\alpha=0.3\)}\hfill
\sopanel{\includegraphics[width=\linewidth,page=14]{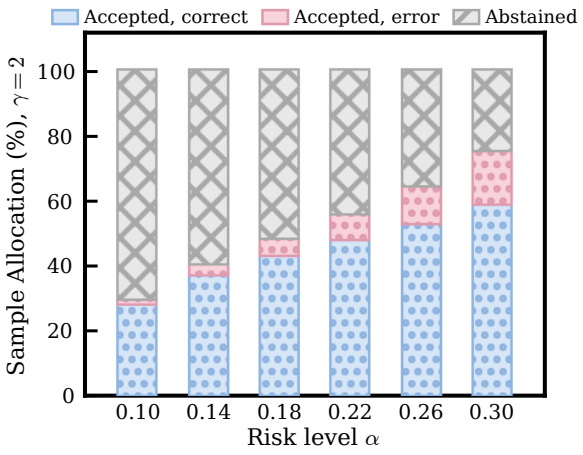}}{14}{S\textsuperscript{2}RC, \(\gamma=2\)}
\caption{Shares of target questions that S\textsuperscript{2}RC answers correctly, answers incorrectly, or leaves unanswered, averaged over three LLMs each on CommonsenseQA and MMLU. Panels (a--c) vary the tilt strength \(\gamma\) at \(\alpha=0.1,0.2,0.3\), respectively. Panel (d) varies \(\alpha\) at \(\gamma=2\).}
\label{fig:shift-allocation-ours}
\end{figure*}

\paragraph{Sample Allocation across Methods.}
\label{app:res-allocation}
Figure~\ref{fig:shift-allocation-ours} shows how the shares of correct answers, errors, and abstentions change with the tilt strength and risk level for S\textsuperscript{2}RC. Figure~\ref{fig:app-allocation-alpha} compares methods at \(\gamma=2\). At \(\alpha=0.2\) (panel b), S\textsuperscript{2}RC answers 45.3\% of all target questions correctly, compared with 10.9\% for Est-logistic and 50.9\% for Oracle. Table~\ref{tab:allocation} reports counts at \(\alpha=0.10,0.18,0.26\).

\begin{table}[t]
\centering
\small
\settowidth{\methw}{Est-logistic}
\setlength{\tabcolsep}{4.2pt}
\renewcommand{\arraystretch}{0.95}
\begin{adjustbox}{max width=\linewidth}
\begin{tabular}{@{}c@{\hspace{4pt}}lcccccc@{}}
\toprule
 & & \multicolumn{2}{c}{$\alpha=0.10$} & \multicolumn{2}{c}{$\alpha=0.18$} & \multicolumn{2}{c}{$\alpha=0.26$} \\
\cmidrule(lr){3-4}\cmidrule(lr){5-6}\cmidrule(lr){7-8}
 & \textbf{Methods} & Acc. & Cor. & Acc. & Cor. & Acc. & Cor. \\
\midrule
\multirow{4}{*}{\rotatebox[origin=c]{90}{$\gamma=1$}} & \methbox{methEst}{Est-logistic} & 641 & 604 & 2{,}810 & 2{,}416 & 4{,}058 & 3{,}175 \\
 & \methbox{methConf}{WCS} & 967 & 943 & 1{,}839 & 1{,}762 & 2{,}405 & 2{,}251 \\
 & \methbox{methOurs}{S\textsuperscript{2}RC} & \cellcolor{oursRow}\textbf{2{,}265} & \cellcolor{oursRow}\textbf{2{,}133} & \cellcolor{oursRow}\textbf{3{,}241} & \cellcolor{oursRow}\textbf{2{,}860} & \cellcolor{oursRow}\textbf{4{,}187} & \cellcolor{oursRow}\textbf{3{,}388} \\
\cmidrule[0.25pt]{2-8}
 & \methbox{methOracle}{\textit{Oracle}} & 2{,}711 & 2{,}494 & 3{,}698 & 3{,}126 & 4{,}649 & 3{,}591 \\
\midrule
\multirow{4}{*}{\rotatebox[origin=c]{90}{$\gamma=2$}} & \methbox{methEst}{Est-logistic} & -- & -- & 402 & 350 & 1{,}743 & 1{,}420 \\
 & \methbox{methConf}{WCS} & \fail{632} & \fail{596} & \fail{1{,}381} & \fail{1{,}295} & \fail{1{,}981} & \fail{1{,}807} \\
 & \methbox{methOurs}{S\textsuperscript{2}RC} & \cellcolor{oursRow}\textbf{1{,}480} & \cellcolor{oursRow}\textbf{1{,}402} & \cellcolor{oursRow}\textbf{2{,}409} & \cellcolor{oursRow}\textbf{2{,}144} & \cellcolor{oursRow}\textbf{3{,}218} & \cellcolor{oursRow}\textbf{2{,}638} \\
\cmidrule[0.25pt]{2-8}
 & \methbox{methOracle}{\textit{Oracle}} & 1{,}922 & 1{,}775 & 2{,}842 & 2{,}420 & 3{,}846 & 2{,}977 \\
\midrule
\multirow{4}{*}{\rotatebox[origin=c]{90}{$\gamma=3$}} & \methbox{methEst}{Est-logistic} & -- & -- & -- & -- & 51 & 42 \\
 & \methbox{methConf}{WCS} & \fail{546} & \fail{467} & \fail{1{,}096} & \fail{968} & \fail{1{,}689} & \fail{1{,}464} \\
 & \methbox{methOurs}{S\textsuperscript{2}RC} & \cellcolor{oursRow}\textbf{888} & \cellcolor{oursRow}\textbf{843} & \cellcolor{oursRow}\textbf{1{,}694} & \cellcolor{oursRow}\textbf{1{,}515} & \cellcolor{oursRow}\textbf{2{,}335} & \cellcolor{oursRow}\textbf{1{,}943} \\
\cmidrule[0.25pt]{2-8}
 & \methbox{methOracle}{\textit{Oracle}} & 1{,}267 & 1{,}174 & 2{,}085 & 1{,}789 & 2{,}895 & 2{,}264 \\
\bottomrule
\end{tabular}
\end{adjustbox}
\caption{Mean numbers of accepted (Acc.) and correctly answered (Cor.) questions out of \(m=5{,}000\) under rank tilt across three LLMs each on CommonsenseQA and MMLU. Bold marks the highest valid counts among deployable methods. A \ding{55} marks a violation rate above 10\% in at least one population. A dash denotes mean acceptance below \(0.05\%\). Oracle uses the true density ratio.}
\label{tab:allocation}
\end{table}

\begin{table*}[tp]
\centering
\footnotesize
\settowidth{\methw}{Est-logistic}
\setlength{\tabcolsep}{6pt}
\renewcommand{\arraystretch}{0.92}
\setlength{\abovecaptionskip}{3pt}
\setlength{\aboverulesep}{0.8pt}\setlength{\belowrulesep}{0.8pt}
\begin{adjustbox}{max width=\linewidth}
\begin{tabular}{lllccccccccccc}
\toprule
\textbf{LLMs} & \textbf{Shift} & \textbf{Methods} / $\alpha$ & \textbf{0.10} & \textbf{0.12} & \textbf{0.14} & \textbf{0.16} & \textbf{0.18} & \textbf{0.20} & \textbf{0.22} & \textbf{0.24} & \textbf{0.26} & \textbf{0.28} & \textbf{0.30} \\
\midrule
\multirow{12}{*}{Qwen2.5-14B} & \multirow{4}{*}{$\gamma=1$} & \methbox{methEst}{Est-logistic} & 13.1 & 20.5 & 26.0 & 31.7 & 36.7 & 42.0 & 46.1 & 49.8 & 52.7 & 55.8 & 57.9 \\
 &  & \methbox{methConf}{WCS} & 20.7 & 24.1 & 27.3 & 30.5 & 33.2 & 36.1 & 39.8 & 43.6 & 46.7 & 49.2 & 51.6 \\
 &  & \methbox{methOurs}{S\textsuperscript{2}RC} & \cellcolor{oursRow}\textbf{51.5} & \cellcolor{oursRow}\textbf{57.9} & \cellcolor{oursRow}\textbf{63.4} & \cellcolor{oursRow}\textbf{68.5} & \cellcolor{oursRow}\textbf{72.9} & \cellcolor{oursRow}\textbf{77.8} & \cellcolor{oursRow}\textbf{83.5} & \cellcolor{oursRow}\textbf{88.9} & \cellcolor{oursRow}\textbf{94.4} & \cellcolor{oursRow}\textbf{96.1} & \cellcolor{oursRow}\textbf{99.5} \\
\cmidrule[0.25pt]{3-14}
 &  & \methbox{methOracle}{\textit{Oracle}} & 60.3 & 66.6 & 72.1 & 77.3 & 82.8 & 88.5 & 95.0 & 100.0 & 100.0 & 100.0 & 100.0 \\
\cmidrule(lr){2-14}
 & \multirow{4}{*}{$\gamma=2$} & \methbox{methEst}{Est-logistic} & -- & 0.2 & 3.1 & 5.0 & 7.7 & 9.8 & 11.4 & 13.7 & 15.9 & 17.5 & 19.9 \\
 &  & \methbox{methConf}{WCS} & \fail{19.0} & \fail{22.6} & \fail{25.2} & \fail{28.0} & \fail{30.8} & \fail{33.4} & \fail{36.3} & \fail{39.8} & \fail{43.4} & 46.5 & 49.4 \\
 &  & \methbox{methOurs}{S\textsuperscript{2}RC} & \cellcolor{oursRow}\textbf{34.7} & \cellcolor{oursRow}\textbf{41.2} & \cellcolor{oursRow}\textbf{46.5} & \cellcolor{oursRow}\textbf{51.3} & \cellcolor{oursRow}\textbf{56.1} & \cellcolor{oursRow}\textbf{60.8} & \cellcolor{oursRow}\textbf{65.0} & \cellcolor{oursRow}\textbf{70.0} & \cellcolor{oursRow}\textbf{75.7} & \cellcolor{oursRow}\textbf{81.4} & \cellcolor{oursRow}\textbf{87.9} \\
\cmidrule[0.25pt]{3-14}
 &  & \methbox{methOracle}{\textit{Oracle}} & 43.6 & 49.9 & 55.1 & 60.9 & 65.7 & 70.3 & 76.6 & 82.5 & 88.9 & 95.7 & 100.0 \\
\cmidrule(lr){2-14}
 & \multirow{4}{*}{$\gamma=3$} & \methbox{methEst}{Est-logistic} & -- & -- & -- & -- & -- & 0.2 & 0.3 & 0.3 & 0.7 & 0.8 & 1.4 \\
 &  & \methbox{methConf}{WCS} & \fail{31.6} & \fail{34.6} & \fail{37.4} & \fail{39.9} & \fail{42.4} & \fail{44.8} & \fail{47.2} & \fail{49.9} & \fail{52.6} & \fail{55.5} & \fail{58.6} \\
 &  & \methbox{methOurs}{S\textsuperscript{2}RC} & \cellcolor{oursRow}\textbf{21.4} & \cellcolor{oursRow}\textbf{26.4} & \cellcolor{oursRow}\textbf{31.7} & \cellcolor{oursRow}\textbf{35.8} & \cellcolor{oursRow}\textbf{40.3} & \cellcolor{oursRow}\textbf{44.3} & \cellcolor{oursRow}\textbf{49.0} & \cellcolor{oursRow}\textbf{52.5} & \cellcolor{oursRow}\textbf{56.7} & \cellcolor{oursRow}\textbf{62.0} & \cellcolor{oursRow}\textbf{68.0} \\
\cmidrule[0.25pt]{3-14}
 &  & \methbox{methOracle}{\textit{Oracle}} & 29.1 & 35.0 & 40.0 & 44.7 & 49.5 & 54.3 & 58.6 & 63.8 & 70.1 & 76.5 & 83.8 \\
\midrule
\multirow{12}{*}{Llama-3.1-70B} & \multirow{4}{*}{$\gamma=1$} & \methbox{methEst}{Est-logistic} & 8.7 & 26.9 & 46.2 & 56.8 & \textbf{65.1} & \textbf{71.5} & \textbf{78.3} & \textbf{85.2} & \textbf{91.1} & \textbf{96.1} & \textbf{99.3} \\
 &  & \methbox{methConf}{WCS} & 31.3 & 33.8 & 36.1 & 38.6 & 40.6 & 42.1 & 43.7 & 46.7 & 49.0 & 50.9 & 52.5 \\
 &  & \methbox{methOurs}{S\textsuperscript{2}RC} & \cellcolor{oursRow}\textbf{43.5} & \cellcolor{oursRow}\textbf{49.7} & \cellcolor{oursRow}\textbf{53.6} & \cellcolor{oursRow}\textbf{58.5} & \cellcolor{oursRow}64.0 & \cellcolor{oursRow}69.0 & \cellcolor{oursRow}73.4 & \cellcolor{oursRow}79.2 & \cellcolor{oursRow}84.7 & \cellcolor{oursRow}88.6 & \cellcolor{oursRow}92.9 \\
\cmidrule[0.25pt]{3-14}
 &  & \methbox{methOracle}{\textit{Oracle}} & 52.5 & 57.1 & 62.6 & 68.2 & 73.6 & 79.0 & 85.2 & 90.1 & 95.1 & 100.0 & 100.0 \\
\cmidrule(lr){2-14}
 & \multirow{4}{*}{$\gamma=2$} & \methbox{methEst}{Est-logistic} & -- & -- & -- & -- & 3.2 & 9.6 & 18.2 & 29.0 & 43.1 & 54.0 & 66.3 \\
 &  & \methbox{methConf}{WCS} & 23.3 & 25.5 & 28.0 & 29.9 & 31.4 & 33.5 & 36.5 & 38.5 & 40.2 & 41.6 & 42.8 \\
 &  & \methbox{methOurs}{S\textsuperscript{2}RC} & \cellcolor{oursRow}\textbf{27.5} & \cellcolor{oursRow}\textbf{33.6} & \cellcolor{oursRow}\textbf{38.1} & \cellcolor{oursRow}\textbf{41.4} & \cellcolor{oursRow}\textbf{45.2} & \cellcolor{oursRow}\textbf{49.9} & \cellcolor{oursRow}\textbf{54.8} & \cellcolor{oursRow}\textbf{59.5} & \cellcolor{oursRow}\textbf{63.8} & \cellcolor{oursRow}\textbf{70.0} & \cellcolor{oursRow}\textbf{76.3} \\
\cmidrule[0.25pt]{3-14}
 &  & \methbox{methOracle}{\textit{Oracle}} & 36.7 & 41.4 & 45.2 & 49.9 & 55.2 & 60.4 & 65.2 & 70.7 & 77.5 & 83.6 & 88.4 \\
\cmidrule(lr){2-14}
 & \multirow{4}{*}{$\gamma=3$} & \methbox{methEst}{Est-logistic} & -- & -- & -- & -- & -- & -- & -- & -- & -- & 0.4 & 1.0 \\
 &  & \methbox{methConf}{WCS} & 16.2 & 18.4 & 20.4 & 21.7 & 23.6 & 26.6 & 28.4 & 30.1 & 31.4 & 32.5 & 33.6 \\
 &  & \methbox{methOurs}{S\textsuperscript{2}RC} & \cellcolor{oursRow}\textbf{16.9} & \cellcolor{oursRow}\textbf{19.1} & \cellcolor{oursRow}\textbf{24.3} & \cellcolor{oursRow}\textbf{28.0} & \cellcolor{oursRow}\textbf{30.5} & \cellcolor{oursRow}\textbf{33.4} & \cellcolor{oursRow}\textbf{37.3} & \cellcolor{oursRow}\textbf{41.7} & \cellcolor{oursRow}\textbf{45.9} & \cellcolor{oursRow}\textbf{50.3} & \cellcolor{oursRow}\textbf{54.4} \\
\cmidrule[0.25pt]{3-14}
 &  & \methbox{methOracle}{\textit{Oracle}} & 22.2 & 27.9 & 31.5 & 34.7 & 38.4 & 43.0 & 47.6 & 52.5 & 57.1 & 63.1 & 69.9 \\
\midrule
\multirow{12}{*}{Qwen2.5-7B} & \multirow{4}{*}{$\gamma=1$} & \methbox{methEst}{Est-logistic} & 4.7 & 10.7 & 16.4 & 21.7 & 27.9 & 36.9 & 44.1 & 51.5 & 58.4 & 64.1 & 69.1 \\
 &  & \methbox{methConf}{WCS} & 17.1 & 21.7 & 25.9 & 28.7 & 31.2 & 34.0 & 36.9 & 39.3 & 41.5 & 43.3 & 45.2 \\
 &  & \methbox{methOurs}{S\textsuperscript{2}RC} & \cellcolor{oursRow}\textbf{39.0} & \cellcolor{oursRow}\textbf{43.9} & \cellcolor{oursRow}\textbf{49.1} & \cellcolor{oursRow}\textbf{53.8} & \cellcolor{oursRow}\textbf{59.4} & \cellcolor{oursRow}\textbf{63.5} & \cellcolor{oursRow}\textbf{68.7} & \cellcolor{oursRow}\textbf{73.1} & \cellcolor{oursRow}\textbf{78.4} & \cellcolor{oursRow}\textbf{84.0} & \cellcolor{oursRow}\textbf{90.4} \\
\cmidrule[0.25pt]{3-14}
 &  & \methbox{methOracle}{\textit{Oracle}} & 46.9 & 52.6 & 57.8 & 63.5 & 68.7 & 74.1 & 79.3 & 84.9 & 91.4 & 97.4 & 100.0 \\
\cmidrule(lr){2-14}
 & \multirow{4}{*}{$\gamma=2$} & \methbox{methEst}{Est-logistic} & -- & -- & -- & 1.0 & 2.3 & 3.3 & 4.8 & 6.0 & 6.7 & 7.8 & 9.5 \\
 &  & \methbox{methConf}{WCS} & 8.5 & 11.1 & 14.7 & 17.9 & 20.2 & 22.6 & 25.3 & 27.9 & 30.4 & 32.5 & 34.9 \\
 &  & \methbox{methOurs}{S\textsuperscript{2}RC} & \cellcolor{oursRow}\textbf{24.8} & \cellcolor{oursRow}\textbf{28.7} & \cellcolor{oursRow}\textbf{32.8} & \cellcolor{oursRow}\textbf{37.0} & \cellcolor{oursRow}\textbf{41.1} & \cellcolor{oursRow}\textbf{45.2} & \cellcolor{oursRow}\textbf{49.8} & \cellcolor{oursRow}\textbf{54.0} & \cellcolor{oursRow}\textbf{58.8} & \cellcolor{oursRow}\textbf{63.0} & \cellcolor{oursRow}\textbf{68.5} \\
\cmidrule[0.25pt]{3-14}
 &  & \methbox{methOracle}{\textit{Oracle}} & 31.6 & 36.4 & 41.2 & 45.4 & 50.9 & 55.2 & 60.4 & 65.2 & 70.5 & 75.9 & 82.5 \\
\cmidrule(lr){2-14}
 & \multirow{4}{*}{$\gamma=3$} & \methbox{methEst}{Est-logistic} & -- & -- & -- & -- & -- & -- & -- & 0.2 & 0.2 & 0.3 & 0.3 \\
 &  & \methbox{methConf}{WCS} & 3.9 & 5.5 & 7.3 & 9.6 & 12.2 & 14.6 & 17.1 & 19.8 & 22.7 & 25.6 & 28.6 \\
 &  & \methbox{methOurs}{S\textsuperscript{2}RC} & \cellcolor{oursRow}\textbf{13.7} & \cellcolor{oursRow}\textbf{17.2} & \cellcolor{oursRow}\textbf{19.9} & \cellcolor{oursRow}\textbf{22.9} & \cellcolor{oursRow}\textbf{26.4} & \cellcolor{oursRow}\textbf{29.9} & \cellcolor{oursRow}\textbf{32.5} & \cellcolor{oursRow}\textbf{37.4} & \cellcolor{oursRow}\textbf{40.6} & \cellcolor{oursRow}\textbf{44.8} & \cellcolor{oursRow}\textbf{49.5} \\
\cmidrule[0.25pt]{3-14}
 &  & \methbox{methOracle}{\textit{Oracle}} & 20.2 & 23.3 & 27.1 & 30.9 & 34.4 & 39.1 & 43.2 & 47.4 & 52.4 & 57.0 & 62.2 \\
\midrule
\multirow{12}{*}{Qwen2.5-3B} & \multirow{4}{*}{$\gamma=1$} & \methbox{methEst}{Est-logistic} & -- & -- & 2.0 & 12.6 & 20.6 & 28.9 & 39.5 & 48.5 & 56.4 & 64.8 & 71.2 \\
 &  & \methbox{methConf}{WCS} & 0.4 & 0.9 & 2.0 & 3.9 & 6.1 & 7.9 & 9.8 & 11.5 & 13.4 & 16.1 & 19.8 \\
 &  & \methbox{methOurs}{S\textsuperscript{2}RC} & \cellcolor{oursRow}\textbf{8.3} & \cellcolor{oursRow}\textbf{27.0} & \cellcolor{oursRow}\textbf{36.2} & \cellcolor{oursRow}\textbf{44.0} & \cellcolor{oursRow}\textbf{48.9} & \cellcolor{oursRow}\textbf{53.0} & \cellcolor{oursRow}\textbf{59.6} & \cellcolor{oursRow}\textbf{64.6} & \cellcolor{oursRow}\textbf{69.2} & \cellcolor{oursRow}\textbf{73.4} & \cellcolor{oursRow}\textbf{80.0} \\
\cmidrule[0.25pt]{3-14}
 &  & \methbox{methOracle}{\textit{Oracle}} & 30.6 & 40.2 & 48.1 & 53.5 & 58.8 & 65.0 & 70.2 & 74.8 & 80.8 & 86.7 & 93.1 \\
\cmidrule(lr){2-14}
 & \multirow{4}{*}{$\gamma=2$} & \methbox{methEst}{Est-logistic} & -- & -- & -- & -- & 0.5 & 3.4 & 7.1 & 10.0 & 13.5 & 17.1 & 21.0 \\
 &  & \methbox{methConf}{WCS} & 0.1 & 0.1 & 0.2 & 0.4 & 0.7 & 1.2 & 2.0 & 2.7 & 3.6 & 4.6 & 5.6 \\
 &  & \methbox{methOurs}{S\textsuperscript{2}RC} & \cellcolor{oursRow}\textbf{0.7} & \cellcolor{oursRow}\textbf{9.8} & \cellcolor{oursRow}\textbf{21.1} & \cellcolor{oursRow}\textbf{27.5} & \cellcolor{oursRow}\textbf{33.2} & \cellcolor{oursRow}\textbf{37.1} & \cellcolor{oursRow}\textbf{40.7} & \cellcolor{oursRow}\textbf{45.9} & \cellcolor{oursRow}\textbf{50.9} & \cellcolor{oursRow}\textbf{54.8} & \cellcolor{oursRow}\textbf{59.4} \\
\cmidrule[0.25pt]{3-14}
 &  & \methbox{methOracle}{\textit{Oracle}} & 17.3 & 25.0 & 32.0 & 37.8 & 41.8 & 46.2 & 52.1 & 57.0 & 61.8 & 66.2 & 72.3 \\
\cmidrule(lr){2-14}
 & \multirow{4}{*}{$\gamma=3$} & \methbox{methEst}{Est-logistic} & -- & -- & -- & -- & -- & -- & -- & -- & -- & 0.7 & 1.8 \\
 &  & \methbox{methConf}{WCS} & -- & -- & 0.1 & 0.1 & 0.3 & 0.6 & 0.8 & 1.0 & 1.1 & 1.4 & 1.8 \\
 &  & \methbox{methOurs}{S\textsuperscript{2}RC} & \cellcolor{oursRow}-- & \cellcolor{oursRow}\textbf{0.2} & \cellcolor{oursRow}\textbf{7.2} & \cellcolor{oursRow}\textbf{14.6} & \cellcolor{oursRow}\textbf{19.1} & \cellcolor{oursRow}\textbf{23.4} & \cellcolor{oursRow}\textbf{26.6} & \cellcolor{oursRow}\textbf{29.2} & \cellcolor{oursRow}\textbf{32.5} & \cellcolor{oursRow}\textbf{37.9} & \cellcolor{oursRow}\textbf{42.2} \\
\cmidrule[0.25pt]{3-14}
 &  & \methbox{methOracle}{\textit{Oracle}} & 7.9 & 14.1 & 19.0 & 23.9 & 28.1 & 31.5 & 34.8 & 40.3 & 44.9 & 49.3 & 53.6 \\
\midrule
\multirow{12}{*}{Llama-3.1-8B} & \multirow{4}{*}{$\gamma=1$} & \methbox{methEst}{Est-logistic} & -- & -- & 1.6 & 12.2 & 27.6 & 42.9 & \textbf{51.4} & \textbf{58.7} & \textbf{65.1} & \textbf{70.5} & \textbf{76.6} \\
 &  & \methbox{methConf}{WCS} & 16.9 & 19.1 & 21.0 & 23.3 & 25.7 & 28.0 & 30.0 & 31.9 & 33.6 & 35.4 & 37.5 \\
 &  & \methbox{methOurs}{S\textsuperscript{2}RC} & \cellcolor{oursRow}\textbf{20.6} & \cellcolor{oursRow}\textbf{26.4} & \cellcolor{oursRow}\textbf{30.6} & \cellcolor{oursRow}\textbf{36.1} & \cellcolor{oursRow}\textbf{40.8} & \cellcolor{oursRow}\textbf{46.3} & \cellcolor{oursRow}50.7 & \cellcolor{oursRow}55.2 & \cellcolor{oursRow}60.2 & \cellcolor{oursRow}64.2 & \cellcolor{oursRow}68.5 \\
\cmidrule[0.25pt]{3-14}
 &  & \methbox{methOracle}{\textit{Oracle}} & 30.1 & 35.0 & 40.6 & 46.3 & 51.4 & 56.1 & 61.3 & 66.2 & 70.8 & 75.9 & 81.6 \\
\cmidrule(lr){2-14}
 & \multirow{4}{*}{$\gamma=2$} & \methbox{methEst}{Est-logistic} & -- & -- & -- & -- & -- & -- & 0.3 & 1.9 & 6.7 & 14.6 & 25.4 \\
 &  & \methbox{methConf}{WCS} & \textbf{11.3} & 12.9 & 14.7 & 16.9 & 18.9 & 20.7 & 22.4 & 23.9 & 25.7 & 27.6 & 29.5 \\
 &  & \methbox{methOurs}{S\textsuperscript{2}RC} & \cellcolor{oursRow}11.0 & \cellcolor{oursRow}\textbf{14.5} & \cellcolor{oursRow}\textbf{18.1} & \cellcolor{oursRow}\textbf{21.1} & \cellcolor{oursRow}\textbf{25.0} & \cellcolor{oursRow}\textbf{28.5} & \cellcolor{oursRow}\textbf{33.2} & \cellcolor{oursRow}\textbf{37.0} & \cellcolor{oursRow}\textbf{40.8} & \cellcolor{oursRow}\textbf{44.9} & \cellcolor{oursRow}\textbf{49.6} \\
\cmidrule[0.25pt]{3-14}
 &  & \methbox{methOracle}{\textit{Oracle}} & 18.4 & 21.8 & 25.4 & 29.6 & 34.1 & 38.6 & 42.7 & 47.3 & 52.1 & 56.1 & 60.7 \\
\cmidrule(lr){2-14}
 & \multirow{4}{*}{$\gamma=3$} & \methbox{methEst}{Est-logistic} & -- & -- & -- & -- & -- & -- & -- & -- & -- & -- & -- \\
 &  & \methbox{methConf}{WCS} & \textbf{6.8} & \textbf{8.1} & \textbf{9.7} & \textbf{11.3} & 12.9 & 14.3 & 15.6 & 17.1 & 18.8 & 20.4 & 21.7 \\
 &  & \methbox{methOurs}{S\textsuperscript{2}RC} & \cellcolor{oursRow}4.9 & \cellcolor{oursRow}6.6 & \cellcolor{oursRow}8.8 & \cellcolor{oursRow}11.1 & \cellcolor{oursRow}\textbf{13.1} & \cellcolor{oursRow}\textbf{15.8} & \cellcolor{oursRow}\textbf{18.6} & \cellcolor{oursRow}\textbf{22.0} & \cellcolor{oursRow}\textbf{25.3} & \cellcolor{oursRow}\textbf{28.5} & \cellcolor{oursRow}\textbf{31.6} \\
\cmidrule[0.25pt]{3-14}
 &  & \methbox{methOracle}{\textit{Oracle}} & 10.1 & 12.5 & 14.8 & 17.8 & 20.5 & 24.0 & 27.7 & 31.2 & 34.7 & 38.3 & 42.8 \\
\bottomrule
\end{tabular}
\end{adjustbox}
\caption{Acceptance (\%) for five LLMs on CommonsenseQA under rank tilt (\(\gamma=1,2,3\)). Bold marks the highest valid acceptance among deployable methods. A \ding{55} marks FDR above \(\alpha\) in more than 10\% of trials. A dash denotes acceptance that rounds to \(0.0\%\). Oracle uses the true density ratio.}
\label{tab:accept-commonsenseqa-gamma1-3}
\label{tab:accept-commonsenseqa-gamma2}
\end{table*}

\begin{table*}[tp]
\centering
\footnotesize
\settowidth{\methw}{Est-logistic}
\setlength{\tabcolsep}{6pt}
\renewcommand{\arraystretch}{0.92}
\setlength{\aboverulesep}{0.8pt}\setlength{\belowrulesep}{0.8pt}
\begin{adjustbox}{max width=\linewidth}
\begin{tabular}{lllccccccccccc}
\toprule
\textbf{LLMs} & \textbf{Shift} & \textbf{Methods} / $\alpha$ & \textbf{0.10} & \textbf{0.12} & \textbf{0.14} & \textbf{0.16} & \textbf{0.18} & \textbf{0.20} & \textbf{0.22} & \textbf{0.24} & \textbf{0.26} & \textbf{0.28} & \textbf{0.30} \\
\midrule
\multirow{12}{*}{Qwen2.5-32B} & \multirow{4}{*}{$\gamma=1$} & \methbox{methEst}{Est-logistic} & 27.7 & 42.9 & 57.0 & 66.3 & \textbf{73.4} & \textbf{79.5} & \textbf{84.6} & \textbf{90.5} & \textbf{94.4} & \textbf{96.3} & \textbf{97.6} \\
 &  & \methbox{methConf}{WCS} & 9.5 & 24.9 & 37.9 & 42.2 & 45.0 & 47.5 & 51.0 & 54.7 & 57.6 & 60.3 & 62.5 \\
 &  & \methbox{methOurs}{S\textsuperscript{2}RC} & \cellcolor{oursRow}\textbf{58.8} & \cellcolor{oursRow}\textbf{61.6} & \cellcolor{oursRow}\textbf{66.4} & \cellcolor{oursRow}\textbf{68.7} & \cellcolor{oursRow}73.4 & \cellcolor{oursRow}77.4 & \cellcolor{oursRow}82.4 & \cellcolor{oursRow}86.8 & \cellcolor{oursRow}91.5 & \cellcolor{oursRow}96.0 & \cellcolor{oursRow}97.0 \\
\cmidrule[0.25pt]{3-14}
 &  & \methbox{methOracle}{\textit{Oracle}} & 64.7 & 69.9 & 73.1 & 77.6 & 82.7 & 87.9 & 92.3 & 98.0 & 100.0 & 100.0 & 100.0 \\
\cmidrule(lr){2-14}
 & \multirow{4}{*}{$\gamma=2$} & \methbox{methEst}{Est-logistic} & -- & 2.4 & 6.8 & 10.8 & 15.3 & 21.7 & 30.1 & 37.6 & 44.6 & 51.9 & 60.4 \\
 &  & \methbox{methConf}{WCS} & 1.0 & 7.6 & 22.4 & 30.6 & 33.7 & 37.0 & 41.7 & 46.2 & 50.0 & 52.6 & 54.3 \\
 &  & \methbox{methOurs}{S\textsuperscript{2}RC} & \cellcolor{oursRow}\textbf{42.8} & \cellcolor{oursRow}\textbf{47.8} & \cellcolor{oursRow}\textbf{50.1} & \cellcolor{oursRow}\textbf{54.5} & \cellcolor{oursRow}\textbf{57.7} & \cellcolor{oursRow}\textbf{60.0} & \cellcolor{oursRow}\textbf{64.6} & \cellcolor{oursRow}\textbf{68.3} & \cellcolor{oursRow}\textbf{73.8} & \cellcolor{oursRow}\textbf{78.7} & \cellcolor{oursRow}\textbf{83.3} \\
\cmidrule[0.25pt]{3-14}
 &  & \methbox{methOracle}{\textit{Oracle}} & 50.8 & 54.1 & 58.6 & 61.8 & 65.7 & 70.1 & 75.2 & 80.3 & 84.9 & 90.7 & 97.9 \\
\cmidrule(lr){2-14}
 & \multirow{4}{*}{$\gamma=3$} & \methbox{methEst}{Est-logistic} & -- & -- & -- & 0.2 & 0.3 & 0.3 & 0.8 & 1.9 & 4.1 & 5.6 & 7.5 \\
 &  & \methbox{methConf}{WCS} & -- & 0.7 & 5.4 & 17.4 & 23.3 & 27.9 & 34.2 & 39.6 & 43.2 & 46.2 & 49.7 \\
 &  & \methbox{methOurs}{S\textsuperscript{2}RC} & \cellcolor{oursRow}\textbf{27.9} & \cellcolor{oursRow}\textbf{33.6} & \cellcolor{oursRow}\textbf{37.4} & \cellcolor{oursRow}\textbf{39.2} & \cellcolor{oursRow}\textbf{42.9} & \cellcolor{oursRow}\textbf{46.4} & \cellcolor{oursRow}\textbf{48.2} & \cellcolor{oursRow}\textbf{50.8} & \cellcolor{oursRow}\textbf{55.2} & \cellcolor{oursRow}\textbf{58.5} & \cellcolor{oursRow}\textbf{64.8} \\
\cmidrule[0.25pt]{3-14}
 &  & \methbox{methOracle}{\textit{Oracle}} & 36.5 & 40.8 & 43.6 & 47.9 & 51.5 & 53.4 & 57.9 & 62.1 & 67.3 & 72.9 & 78.3 \\
\midrule
\multirow{12}{*}{Qwen2.5-14B} & \multirow{4}{*}{$\gamma=1$} & \methbox{methEst}{Est-logistic} & 17.0 & 34.7 & 48.4 & 57.7 & \textbf{64.9} & \textbf{72.8} & \textbf{79.4} & \textbf{84.2} & \textbf{89.6} & \textbf{95.2} & \textbf{98.2} \\
 &  & \methbox{methConf}{WCS} & 18.1 & 22.9 & 28.6 & 34.7 & 40.2 & 42.6 & 44.7 & 46.7 & 49.1 & 51.1 & 53.7 \\
 &  & \methbox{methOurs}{S\textsuperscript{2}RC} & \cellcolor{oursRow}\textbf{45.9} & \cellcolor{oursRow}\textbf{52.0} & \cellcolor{oursRow}\textbf{56.7} & \cellcolor{oursRow}\textbf{59.5} & \cellcolor{oursRow}64.1 & \cellcolor{oursRow}67.1 & \cellcolor{oursRow}70.9 & \cellcolor{oursRow}75.6 & \cellcolor{oursRow}79.2 & \cellcolor{oursRow}82.9 & \cellcolor{oursRow}88.8 \\
\cmidrule[0.25pt]{3-14}
 &  & \methbox{methOracle}{\textit{Oracle}} & 54.6 & 60.0 & 63.7 & 68.2 & 71.7 & 76.5 & 81.2 & 84.9 & 91.0 & 96.6 & 100.0 \\
\cmidrule(lr){2-14}
 & \multirow{4}{*}{$\gamma=2$} & \methbox{methEst}{Est-logistic} & -- & 0.2 & 4.9 & 10.0 & 15.2 & 19.6 & 27.4 & 34.8 & 43.2 & 49.3 & 56.3 \\
 &  & \methbox{methConf}{WCS} & 7.2 & 10.8 & 15.4 & 21.2 & 27.7 & 30.7 & 33.1 & 35.5 & 38.1 & 40.9 & 44.5 \\
 &  & \methbox{methOurs}{S\textsuperscript{2}RC} & \cellcolor{oursRow}\textbf{30.6} & \cellcolor{oursRow}\textbf{35.0} & \cellcolor{oursRow}\textbf{40.3} & \cellcolor{oursRow}\textbf{45.0} & \cellcolor{oursRow}\textbf{47.1} & \cellcolor{oursRow}\textbf{50.4} & \cellcolor{oursRow}\textbf{54.2} & \cellcolor{oursRow}\textbf{56.9} & \cellcolor{oursRow}\textbf{60.2} & \cellcolor{oursRow}\textbf{65.2} & \cellcolor{oursRow}\textbf{69.6} \\
\cmidrule[0.25pt]{3-14}
 &  & \methbox{methOracle}{\textit{Oracle}} & 38.0 & 43.9 & 48.5 & 51.3 & 55.9 & 58.8 & 62.3 & 67.1 & 72.3 & 76.2 & 80.0 \\
\cmidrule(lr){2-14}
 & \multirow{4}{*}{$\gamma=3$} & \methbox{methEst}{Est-logistic} & -- & -- & -- & -- & -- & -- & -- & 0.4 & 1.1 & 3.6 & 5.9 \\
 &  & \methbox{methConf}{WCS} & 1.6 & 3.3 & 5.6 & 9.2 & 15.3 & 20.0 & 23.0 & 25.7 & 28.9 & 33.1 & 37.5 \\
 &  & \methbox{methOurs}{S\textsuperscript{2}RC} & \cellcolor{oursRow}\textbf{19.8} & \cellcolor{oursRow}\textbf{22.4} & \cellcolor{oursRow}\textbf{25.7} & \cellcolor{oursRow}\textbf{29.9} & \cellcolor{oursRow}\textbf{34.2} & \cellcolor{oursRow}\textbf{36.0} & \cellcolor{oursRow}\textbf{37.9} & \cellcolor{oursRow}\textbf{41.7} & \cellcolor{oursRow}\textbf{44.3} & \cellcolor{oursRow}\textbf{46.8} & \cellcolor{oursRow}\textbf{50.0} \\
\cmidrule[0.25pt]{3-14}
 &  & \methbox{methOracle}{\textit{Oracle}} & 25.7 & 29.5 & 34.1 & 38.0 & 40.3 & 43.6 & 47.6 & 50.1 & 53.2 & 57.8 & 63.0 \\
\midrule
\multirow{12}{*}{Qwen2.5-7B} & \multirow{4}{*}{$\gamma=1$} & \methbox{methEst}{Est-logistic} & -- & 0.6 & 8.9 & 17.8 & 26.8 & 37.9 & 48.9 & 55.9 & 62.3 & \textbf{67.3} & \textbf{72.3} \\
 &  & \methbox{methConf}{WCS} & 7.7 & 9.0 & 12.4 & 16.4 & 20.9 & 26.1 & 30.7 & 34.2 & 38.0 & 41.8 & 44.5 \\
 &  & \methbox{methOurs}{S\textsuperscript{2}RC} & \cellcolor{oursRow}\textbf{25.8} & \cellcolor{oursRow}\textbf{33.9} & \cellcolor{oursRow}\textbf{40.7} & \cellcolor{oursRow}\textbf{43.6} & \cellcolor{oursRow}\textbf{46.5} & \cellcolor{oursRow}\textbf{49.2} & \cellcolor{oursRow}\textbf{53.5} & \cellcolor{oursRow}\textbf{57.9} & \cellcolor{oursRow}\textbf{63.0} & \cellcolor{oursRow}65.3 & \cellcolor{oursRow}69.2 \\
\cmidrule[0.25pt]{3-14}
 &  & \methbox{methOracle}{\textit{Oracle}} & 37.4 & 44.0 & 47.9 & 50.8 & 54.7 & 59.4 & 64.4 & 68.1 & 71.7 & 75.6 & 81.3 \\
\cmidrule(lr){2-14}
 & \multirow{4}{*}{$\gamma=2$} & \methbox{methEst}{Est-logistic} & -- & -- & -- & -- & 0.5 & 0.9 & 1.8 & 2.6 & 3.8 & 6.2 & 9.4 \\
 &  & \methbox{methConf}{WCS} & 3.4 & 4.3 & 5.1 & 7.0 & 9.7 & 13.7 & 18.8 & 23.2 & 27.7 & 31.9 & 34.6 \\
 &  & \methbox{methOurs}{S\textsuperscript{2}RC} & \cellcolor{oursRow}\textbf{10.9} & \cellcolor{oursRow}\textbf{19.9} & \cellcolor{oursRow}\textbf{25.4} & \cellcolor{oursRow}\textbf{29.9} & \cellcolor{oursRow}\textbf{31.9} & \cellcolor{oursRow}\textbf{34.4} & \cellcolor{oursRow}\textbf{36.5} & \cellcolor{oursRow}\textbf{39.2} & \cellcolor{oursRow}\textbf{42.9} & \cellcolor{oursRow}\textbf{46.9} & \cellcolor{oursRow}\textbf{51.9} \\
\cmidrule[0.25pt]{3-14}
 &  & \methbox{methOracle}{\textit{Oracle}} & 23.2 & 29.6 & 33.3 & 36.1 & 38.7 & 41.4 & 45.2 & 49.3 & 54.4 & 57.8 & 60.5 \\
\cmidrule(lr){2-14}
 & \multirow{4}{*}{$\gamma=3$} & \methbox{methEst}{Est-logistic} & -- & -- & -- & -- & -- & -- & -- & -- & -- & -- & -- \\
 &  & \methbox{methConf}{WCS} & 0.8 & 1.5 & 2.1 & 2.4 & 2.9 & 4.3 & 6.6 & 11.4 & 17.5 & 22.6 & 25.8 \\
 &  & \methbox{methOurs}{S\textsuperscript{2}RC} & \cellcolor{oursRow}\textbf{0.9} & \cellcolor{oursRow}\textbf{8.7} & \cellcolor{oursRow}\textbf{13.4} & \cellcolor{oursRow}\textbf{17.8} & \cellcolor{oursRow}\textbf{20.7} & \cellcolor{oursRow}\textbf{22.1} & \cellcolor{oursRow}\textbf{24.0} & \cellcolor{oursRow}\textbf{25.5} & \cellcolor{oursRow}\textbf{27.1} & \cellcolor{oursRow}\textbf{29.7} & \cellcolor{oursRow}\textbf{33.0} \\
\cmidrule[0.25pt]{3-14}
 &  & \methbox{methOracle}{\textit{Oracle}} & 13.4 & 17.6 & 21.8 & 24.1 & 26.3 & 28.3 & 30.1 & 32.9 & 36.4 & 40.1 & 44.9 \\
\midrule
\multirow{12}{*}{Llama-3.1-8B} & \multirow{4}{*}{$\gamma=1$} & \methbox{methEst}{Est-logistic} & -- & 0.4 & 20.0 & 36.5 & \textbf{41.7} & \textbf{46.0} & \textbf{50.1} & \textbf{54.7} & \textbf{59.1} & \textbf{64.1} & \textbf{68.7} \\
 &  & \methbox{methConf}{WCS} & 21.9 & 25.8 & 27.4 & 28.9 & 30.1 & 31.9 & 34.3 & 36.3 & 38.1 & 39.8 & 41.1 \\
 &  & \methbox{methOurs}{S\textsuperscript{2}RC} & \cellcolor{oursRow}\textbf{25.3} & \cellcolor{oursRow}\textbf{28.2} & \cellcolor{oursRow}\textbf{33.5} & \cellcolor{oursRow}\textbf{37.1} & \cellcolor{oursRow}39.5 & \cellcolor{oursRow}42.3 & \cellcolor{oursRow}45.5 & \cellcolor{oursRow}48.5 & \cellcolor{oursRow}52.4 & \cellcolor{oursRow}55.7 & \cellcolor{oursRow}59.3 \\
\cmidrule[0.25pt]{3-14}
 &  & \methbox{methOracle}{\textit{Oracle}} & 32.3 & 37.5 & 41.0 & 43.9 & 47.5 & 50.8 & 54.6 & 58.5 & 62.4 & 66.8 & 71.0 \\
\cmidrule(lr){2-14}
 & \multirow{4}{*}{$\gamma=2$} & \methbox{methEst}{Est-logistic} & -- & -- & -- & -- & -- & -- & 0.9 & 10.4 & 27.3 & 35.1 & 39.9 \\
 &  & \methbox{methConf}{WCS} & \textbf{16.2} & \textbf{17.7} & 18.9 & 19.9 & 21.1 & 23.0 & 24.9 & 26.4 & 28.0 & 29.3 & 30.4 \\
 &  & \methbox{methOurs}{S\textsuperscript{2}RC} & \cellcolor{oursRow}15.1 & \cellcolor{oursRow}17.0 & \cellcolor{oursRow}\textbf{19.1} & \cellcolor{oursRow}\textbf{23.0} & \cellcolor{oursRow}\textbf{25.9} & \cellcolor{oursRow}\textbf{27.8} & \cellcolor{oursRow}\textbf{29.7} & \cellcolor{oursRow}\textbf{32.3} & \cellcolor{oursRow}\textbf{34.4} & \cellcolor{oursRow}\textbf{37.0} & \cellcolor{oursRow}\textbf{40.3} \\
\cmidrule[0.25pt]{3-14}
 &  & \methbox{methOracle}{\textit{Oracle}} & 19.7 & 23.7 & 27.2 & 29.7 & 31.9 & 34.9 & 37.3 & 40.1 & 43.8 & 47.2 & 50.5 \\
\cmidrule(lr){2-14}
 & \multirow{4}{*}{$\gamma=3$} & \methbox{methEst}{Est-logistic} & -- & -- & -- & -- & -- & -- & -- & -- & -- & -- & -- \\
 &  & \methbox{methConf}{WCS} & \textbf{10.5} & \textbf{11.4} & \textbf{12.3} & \textbf{13.0} & 14.1 & 15.7 & 17.2 & 18.4 & 19.6 & 20.5 & 21.5 \\
 &  & \methbox{methOurs}{S\textsuperscript{2}RC} & \cellcolor{oursRow}7.3 & \cellcolor{oursRow}9.4 & \cellcolor{oursRow}10.6 & \cellcolor{oursRow}11.9 & \cellcolor{oursRow}\textbf{14.7} & \cellcolor{oursRow}\textbf{16.8} & \cellcolor{oursRow}\textbf{18.2} & \cellcolor{oursRow}\textbf{19.6} & \cellcolor{oursRow}\textbf{21.0} & \cellcolor{oursRow}\textbf{23.3} & \cellcolor{oursRow}\textbf{24.9} \\
\cmidrule[0.25pt]{3-14}
 &  & \methbox{methOracle}{\textit{Oracle}} & 11.8 & 13.4 & 16.3 & 18.6 & 20.4 & 22.0 & 24.1 & 26.1 & 28.1 & 30.4 & 33.5 \\
\bottomrule
\end{tabular}
\end{adjustbox}
\caption{Acceptance (\%) for four LLMs on MMLU under rank tilt (\(\gamma=1,2,3\)). Bold marks the highest valid acceptance among deployable methods. A \ding{55} marks FDR above \(\alpha\) in more than 10\% of trials. A dash denotes acceptance that rounds to \(0.0\%\). Oracle uses the true density ratio.}
\label{tab:accept-mmlu-gamma1-2-3}
\end{table*}

\begin{table*}[tp]
\centering
\footnotesize
\settowidth{\methw}{Est-logistic}
\setlength{\tabcolsep}{6pt}
\renewcommand{\arraystretch}{0.92}
\setlength{\aboverulesep}{0.8pt}\setlength{\belowrulesep}{0.8pt}
\begin{adjustbox}{max width=\linewidth}
\begin{tabular}{lllccccccccccc}
\toprule
\textbf{LLMs} & \textbf{Shift} & \textbf{Methods} / $\alpha$ & \textbf{0.10} & \textbf{0.12} & \textbf{0.14} & \textbf{0.16} & \textbf{0.18} & \textbf{0.20} & \textbf{0.22} & \textbf{0.24} & \textbf{0.26} & \textbf{0.28} & \textbf{0.30} \\
\midrule
\multirow{12}{*}{Llama-3.1-70B} & \multirow{4}{*}{$\gamma=1$} & \methbox{methEst}{Est-logistic} & 44.6 & 61.6 & 75.0 & 85.0 & 88.9 & 92.7 & 93.8 & 95.4 & 95.9 & 96.9 & 98.0 \\
 &  & \methbox{methConf}{WCS} & 7.8 & 13.1 & 20.3 & 27.2 & 34.2 & 39.3 & 42.9 & 46.2 & 49.5 & 52.8 & 55.1 \\
 &  & \methbox{methOurs}{S\textsuperscript{2}RC} & \cellcolor{oursRow}\textbf{75.9} & \cellcolor{oursRow}\textbf{83.7} & \cellcolor{oursRow}\textbf{91.2} & \cellcolor{oursRow}\textbf{93.0} & \cellcolor{oursRow}\textbf{96.1} & \cellcolor{oursRow}\textbf{97.2} & \cellcolor{oursRow}\textbf{100.0} & \cellcolor{oursRow}\textbf{100.0} & \cellcolor{oursRow}\textbf{100.0} & \cellcolor{oursRow}\textbf{100.0} & \cellcolor{oursRow}\textbf{100.0} \\
\cmidrule[0.25pt]{3-14}
 &  & \methbox{methOracle}{\textit{Oracle}} & 85.4 & 93.8 & 97.9 & 100.0 & 100.0 & 100.0 & 100.0 & 100.0 & 100.0 & 100.0 & 100.0 \\
\cmidrule(lr){2-14}
 & \multirow{4}{*}{$\gamma=2$} & \methbox{methEst}{Est-logistic} & 0.2 & 13.9 & 31.2 & 43.2 & 53.9 & 62.0 & 69.0 & 73.5 & 79.2 & 81.5 & 85.2 \\
 &  & \methbox{methConf}{WCS} & 8.9 & 15.1 & 20.9 & 26.7 & 30.7 & 33.9 & 37.2 & 40.8 & 43.4 & 45.1 & 46.8 \\
 &  & \methbox{methOurs}{S\textsuperscript{2}RC} & \cellcolor{oursRow}\textbf{59.9} & \cellcolor{oursRow}\textbf{68.7} & \cellcolor{oursRow}\textbf{76.1} & \cellcolor{oursRow}\textbf{84.3} & \cellcolor{oursRow}\textbf{89.0} & \cellcolor{oursRow}\textbf{91.6} & \cellcolor{oursRow}\textbf{94.4} & \cellcolor{oursRow}\textbf{94.5} & \cellcolor{oursRow}\textbf{99.6} & \cellcolor{oursRow}\textbf{100.0} & \cellcolor{oursRow}\textbf{100.0} \\
\cmidrule[0.25pt]{3-14}
 &  & \methbox{methOracle}{\textit{Oracle}} & 70.2 & 79.4 & 88.6 & 94.4 & 99.2 & 100.0 & 100.0 & 100.0 & 100.0 & 100.0 & 100.0 \\
\cmidrule(lr){2-14}
 & \multirow{4}{*}{$\gamma=3$} & \methbox{methEst}{Est-logistic} & -- & -- & -- & 5.9 & 16.3 & 25.1 & 33.6 & 41.1 & 47.0 & 50.3 & 55.4 \\
 &  & \methbox{methConf}{WCS} & 8.1 & 13.2 & 18.2 & 21.6 & 24.6 & 27.9 & 31.2 & 33.5 & 35.1 & 36.7 & 39.4 \\
 &  & \methbox{methOurs}{S\textsuperscript{2}RC} & \cellcolor{oursRow}\textbf{44.6} & \cellcolor{oursRow}\textbf{52.1} & \cellcolor{oursRow}\textbf{60.9} & \cellcolor{oursRow}\textbf{68.0} & \cellcolor{oursRow}\textbf{77.1} & \cellcolor{oursRow}\textbf{84.3} & \cellcolor{oursRow}\textbf{85.3} & \cellcolor{oursRow}\textbf{89.7} & \cellcolor{oursRow}\textbf{92.4} & \cellcolor{oursRow}\textbf{92.4} & \cellcolor{oursRow}\textbf{94.8} \\
\cmidrule[0.25pt]{3-14}
 &  & \methbox{methOracle}{\textit{Oracle}} & 54.8 & 63.7 & 72.9 & 82.2 & 91.2 & 92.4 & 99.8 & 100.0 & 100.0 & 100.0 & 100.0 \\
\midrule
\multirow{12}{*}{Qwen2.5-14B} & \multirow{4}{*}{$\gamma=1$} & \methbox{methEst}{Est-logistic} & -- & -- & -- & -- & -- & -- & 36.1 & 64.6 & 76.6 & 85.1 & \textbf{92.2} \\
 &  & \methbox{methConf}{WCS} & -- & -- & -- & -- & -- & -- & -- & -- & -- & -- & -- \\
 &  & \methbox{methOurs}{S\textsuperscript{2}RC} & \cellcolor{oursRow}-- & \cellcolor{oursRow}-- & \cellcolor{oursRow}-- & \cellcolor{oursRow}-- & \cellcolor{oursRow}-- & \cellcolor{oursRow}\textbf{0.8} & \cellcolor{oursRow}\textbf{62.2} & \cellcolor{oursRow}\textbf{72.8} & \cellcolor{oursRow}\textbf{79.1} & \cellcolor{oursRow}\textbf{85.2} & \cellcolor{oursRow}92.0 \\
\cmidrule[0.25pt]{3-14}
 &  & \methbox{methOracle}{\textit{Oracle}} & -- & -- & -- & -- & 0.2 & 60.1 & 75.3 & 82.9 & 89.6 & 97.4 & 100.0 \\
\cmidrule(lr){2-14}
 & \multirow{4}{*}{$\gamma=2$} & \methbox{methEst}{Est-logistic} & -- & -- & -- & -- & -- & -- & -- & 3.4 & 33.5 & 64.6 & 76.7 \\
 &  & \methbox{methConf}{WCS} & -- & -- & -- & -- & -- & -- & -- & -- & -- & -- & -- \\
 &  & \methbox{methOurs}{S\textsuperscript{2}RC} & \cellcolor{oursRow}-- & \cellcolor{oursRow}-- & \cellcolor{oursRow}-- & \cellcolor{oursRow}-- & \cellcolor{oursRow}-- & \cellcolor{oursRow}\textbf{0.2} & \cellcolor{oursRow}\textbf{40.9} & \cellcolor{oursRow}\textbf{57.8} & \cellcolor{oursRow}\textbf{65.2} & \cellcolor{oursRow}\textbf{70.8} & \cellcolor{oursRow}\textbf{76.7} \\
\cmidrule[0.25pt]{3-14}
 &  & \methbox{methOracle}{\textit{Oracle}} & -- & -- & -- & -- & -- & 43.6 & 61.2 & 69.8 & 76.0 & 83.1 & 90.7 \\
\cmidrule(lr){2-14}
 & \multirow{4}{*}{$\gamma=3$} & \methbox{methEst}{Est-logistic} & -- & -- & -- & -- & -- & -- & -- & -- & -- & 0.5 & 8.0 \\
 &  & \methbox{methConf}{WCS} & -- & -- & -- & -- & -- & -- & -- & -- & -- & \fail{0.0} & \fail{0.0} \\
 &  & \methbox{methOurs}{S\textsuperscript{2}RC} & \cellcolor{oursRow}-- & \cellcolor{oursRow}-- & \cellcolor{oursRow}-- & \cellcolor{oursRow}-- & \cellcolor{oursRow}-- & \cellcolor{oursRow}-- & \cellcolor{oursRow}\textbf{9.0} & \cellcolor{oursRow}\textbf{40.9} & \cellcolor{oursRow}\textbf{50.5} & \cellcolor{oursRow}\textbf{56.5} & \cellcolor{oursRow}\textbf{62.1} \\
\cmidrule[0.25pt]{3-14}
 &  & \methbox{methOracle}{\textit{Oracle}} & -- & -- & -- & -- & 0.2 & 27.3 & 46.2 & 55.7 & 63.2 & 69.0 & 75.5 \\
\midrule
\multirow{12}{*}{Llama-3.1-8B} & \multirow{4}{*}{$\gamma=1$} & \methbox{methEst}{Est-logistic} & -- & -- & -- & -- & 14.4 & 34.1 & 45.1 & 54.6 & 61.4 & \textbf{68.1} & \textbf{75.0} \\
 &  & \methbox{methConf}{WCS} & \textbf{3.7} & 4.9 & 6.8 & 9.5 & 12.6 & 15.8 & 18.9 & 21.3 & 24.0 & 26.9 & 29.8 \\
 &  & \methbox{methOurs}{S\textsuperscript{2}RC} & \cellcolor{oursRow}-- & \cellcolor{oursRow}\textbf{5.9} & \cellcolor{oursRow}\textbf{20.6} & \cellcolor{oursRow}\textbf{30.3} & \cellcolor{oursRow}\textbf{37.3} & \cellcolor{oursRow}\textbf{44.6} & \cellcolor{oursRow}\textbf{51.2} & \cellcolor{oursRow}\textbf{57.2} & \cellcolor{oursRow}\textbf{62.0} & \cellcolor{oursRow}65.2 & \cellcolor{oursRow}70.7 \\
\cmidrule[0.25pt]{3-14}
 &  & \methbox{methOracle}{\textit{Oracle}} & 18.4 & 27.1 & 35.7 & 43.5 & 50.7 & 57.0 & 63.3 & 67.5 & 72.4 & 78.5 & 84.3 \\
\cmidrule(lr){2-14}
 & \multirow{4}{*}{$\gamma=2$} & \methbox{methEst}{Est-logistic} & -- & -- & -- & -- & -- & -- & -- & 0.5 & 13.9 & 30.1 & 39.3 \\
 &  & \methbox{methConf}{WCS} & \textbf{2.6} & \textbf{3.8} & 5.5 & 7.8 & 10.3 & 12.4 & 14.4 & 16.6 & 19.0 & 21.5 & 24.1 \\
 &  & \methbox{methOurs}{S\textsuperscript{2}RC} & \cellcolor{oursRow}-- & \cellcolor{oursRow}-- & \cellcolor{oursRow}\textbf{6.3} & \cellcolor{oursRow}\textbf{15.1} & \cellcolor{oursRow}\textbf{22.0} & \cellcolor{oursRow}\textbf{27.1} & \cellcolor{oursRow}\textbf{32.9} & \cellcolor{oursRow}\textbf{38.6} & \cellcolor{oursRow}\textbf{43.4} & \cellcolor{oursRow}\textbf{48.6} & \cellcolor{oursRow}\textbf{52.2} \\
\cmidrule[0.25pt]{3-14}
 &  & \methbox{methOracle}{\textit{Oracle}} & 8.8 & 15.2 & 21.6 & 27.1 & 33.3 & 39.2 & 44.4 & 50.1 & 54.8 & 58.4 & 63.3 \\
\cmidrule(lr){2-14}
 & \multirow{4}{*}{$\gamma=3$} & \methbox{methEst}{Est-logistic} & -- & -- & -- & -- & -- & -- & -- & -- & -- & -- & -- \\
 &  & \methbox{methConf}{WCS} & \textbf{1.8} & \textbf{2.8} & \textbf{4.1} & \textbf{5.8} & 7.2 & 8.6 & 10.2 & 11.9 & 13.9 & 16.0 & 17.8 \\
 &  & \methbox{methOurs}{S\textsuperscript{2}RC} & \cellcolor{oursRow}-- & \cellcolor{oursRow}-- & \cellcolor{oursRow}-- & \cellcolor{oursRow}2.7 & \cellcolor{oursRow}\textbf{8.9} & \cellcolor{oursRow}\textbf{14.2} & \cellcolor{oursRow}\textbf{17.9} & \cellcolor{oursRow}\textbf{22.5} & \cellcolor{oursRow}\textbf{27.5} & \cellcolor{oursRow}\textbf{31.1} & \cellcolor{oursRow}\textbf{36.0} \\
\cmidrule[0.25pt]{3-14}
 &  & \methbox{methOracle}{\textit{Oracle}} & 3.1 & 7.3 & 11.3 & 15.8 & 19.9 & 24.5 & 29.2 & 33.5 & 38.4 & 42.9 & 46.4 \\
\midrule
\multirow{12}{*}{OpenChat-3.5} & \multirow{4}{*}{$\gamma=1$} & \methbox{methEst}{Est-logistic} & -- & -- & -- & -- & 0.9 & 15.5 & 23.4 & 33.8 & 43.5 & 52.9 & 64.2 \\
 &  & \methbox{methConf}{WCS} & \textbf{0.9} & \textbf{1.8} & 3.0 & 5.1 & 8.0 & 10.5 & 13.5 & 16.0 & 17.7 & 19.8 & 23.2 \\
 &  & \methbox{methOurs}{S\textsuperscript{2}RC} & \cellcolor{oursRow}-- & \cellcolor{oursRow}0.7 & \cellcolor{oursRow}\textbf{11.5} & \cellcolor{oursRow}\textbf{23.2} & \cellcolor{oursRow}\textbf{33.3} & \cellcolor{oursRow}\textbf{38.7} & \cellcolor{oursRow}\textbf{45.5} & \cellcolor{oursRow}\textbf{54.8} & \cellcolor{oursRow}\textbf{61.8} & \cellcolor{oursRow}\textbf{68.7} & \cellcolor{oursRow}\textbf{75.5} \\
\cmidrule[0.25pt]{3-14}
 &  & \methbox{methOracle}{\textit{Oracle}} & 12.1 & 20.3 & 31.0 & 38.8 & 44.8 & 52.9 & 61.1 & 68.7 & 76.0 & 82.8 & 88.3 \\
\cmidrule(lr){2-14}
 & \multirow{4}{*}{$\gamma=2$} & \methbox{methEst}{Est-logistic} & -- & -- & -- & -- & -- & -- & -- & -- & 0.6 & 8.9 & 18.5 \\
 &  & \methbox{methConf}{WCS} & \textbf{0.8} & \textbf{1.6} & \textbf{2.9} & 4.9 & 6.8 & 8.8 & 10.3 & 11.6 & 14.0 & 17.0 & 19.6 \\
 &  & \methbox{methOurs}{S\textsuperscript{2}RC} & \cellcolor{oursRow}-- & \cellcolor{oursRow}-- & \cellcolor{oursRow}1.1 & \cellcolor{oursRow}\textbf{8.2} & \cellcolor{oursRow}\textbf{17.1} & \cellcolor{oursRow}\textbf{23.9} & \cellcolor{oursRow}\textbf{27.7} & \cellcolor{oursRow}\textbf{33.0} & \cellcolor{oursRow}\textbf{41.2} & \cellcolor{oursRow}\textbf{47.6} & \cellcolor{oursRow}\textbf{54.8} \\
\cmidrule[0.25pt]{3-14}
 &  & \methbox{methOracle}{\textit{Oracle}} & 4.5 & 10.4 & 17.7 & 24.3 & 29.0 & 33.9 & 40.9 & 48.4 & 55.3 & 62.5 & 69.3 \\
\cmidrule(lr){2-14}
 & \multirow{4}{*}{$\gamma=3$} & \methbox{methEst}{Est-logistic} & -- & -- & -- & -- & -- & -- & -- & -- & -- & -- & -- \\
 &  & \methbox{methConf}{WCS} & \textbf{0.6} & \textbf{1.2} & \textbf{2.3} & \textbf{3.3} & \textbf{4.8} & 5.9 & 6.8 & 8.6 & 11.0 & 13.0 & 15.1 \\
 &  & \methbox{methOurs}{S\textsuperscript{2}RC} & \cellcolor{oursRow}-- & \cellcolor{oursRow}-- & \cellcolor{oursRow}-- & \cellcolor{oursRow}0.3 & \cellcolor{oursRow}3.4 & \cellcolor{oursRow}\textbf{10.3} & \cellcolor{oursRow}\textbf{15.6} & \cellcolor{oursRow}\textbf{18.4} & \cellcolor{oursRow}\textbf{21.7} & \cellcolor{oursRow}\textbf{28.5} & \cellcolor{oursRow}\textbf{35.5} \\
\cmidrule[0.25pt]{3-14}
 &  & \methbox{methOracle}{\textit{Oracle}} & 1.2 & 4.6 & 8.3 & 13.2 & 17.5 & 20.6 & 24.5 & 30.4 & 37.3 & 43.1 & 50.1 \\
\bottomrule
\end{tabular}
\end{adjustbox}
\caption{Acceptance (\%) for four LLMs on TriviaQA under rank tilt (\(\gamma=1,2,3\)). Bold marks the highest valid acceptance among deployable methods. A \ding{55} marks FDR above \(\alpha\) in more than 10\% of trials. Acceptance below 0.05\% appears as a dash unless the method fails the risk criterion. Oracle uses the true density ratio.}
\label{tab:accept-triviaqa-gamma1-2-3-shifts}
\end{table*}

\begin{table*}[tp]
\centering
\footnotesize
\settowidth{\methw}{Est-logistic}
\renewcommand{\arraystretch}{0.88}
\setlength{\tabcolsep}{6pt}
\begin{adjustbox}{max width=\linewidth}
\begin{tabular}{llccccccccccc}
\toprule
\textbf{LLMs} & \textbf{Methods} / $\alpha$ & \textbf{0.10} & \textbf{0.12} & \textbf{0.14} & \textbf{0.16} & \textbf{0.18} & \textbf{0.20} & \textbf{0.22} & \textbf{0.24} & \textbf{0.26} & \textbf{0.28} & \textbf{0.30} \\
\midrule
\multicolumn{13}{c}{\textit{MMLU $\to$ MMLU-Pro}} \\
\midrule
\multirow{3}{*}{Qwen2.5-32B} & \methbox{methEst}{Est-logistic} & -- & -- & -- & -- & 2.2 & 15.3 & 29.2 & 37.4 & \fail{43.0} & \fail{49.2} & 53.7 \\
 & \methbox{methConf}{WCS} & 0.1 & 1.4 & 8.8 & 17.1 & 21.5 & 25.1 & 30.7 & 36.9 & 40.7 & 43.1 & 46.6 \\
 & \methbox{methOurs}{S\textsuperscript{2}RC} & \cellcolor{oursRow}\textbf{26.9} & \cellcolor{oursRow}\textbf{31.8} & \cellcolor{oursRow}\textbf{35.4} & \cellcolor{oursRow}\textbf{36.8} & \cellcolor{oursRow}\textbf{40.3} & \cellcolor{oursRow}\textbf{43.8} & \cellcolor{oursRow}\textbf{45.4} & \cellcolor{oursRow}\textbf{47.1} & \cellcolor{oursRow}\textbf{51.0} & \cellcolor{oursRow}\textbf{55.2} & \cellcolor{oursRow}\textbf{59.5} \\
\cmidrule(lr){1-13}
\multirow{3}{*}{Qwen2.5-14B} & \methbox{methEst}{Est-logistic} & -- & -- & -- & -- & -- & -- & -- & -- & -- & 0.4 & 4.2 \\
 & \methbox{methConf}{WCS} & -- & -- & -- & -- & 0.8 & 6.7 & 14.3 & 18.8 & 23.6 & 30.6 & 35.5 \\
 & \methbox{methOurs}{S\textsuperscript{2}RC} & \cellcolor{oursRow}\textbf{9.9} & \cellcolor{oursRow}\textbf{13.3} & \cellcolor{oursRow}\textbf{15.2} & \cellcolor{oursRow}\textbf{18.4} & \cellcolor{oursRow}\textbf{22.0} & \cellcolor{oursRow}\textbf{25.9} & \cellcolor{oursRow}\textbf{28.7} & \cellcolor{oursRow}\textbf{30.3} & \cellcolor{oursRow}\textbf{32.7} & \cellcolor{oursRow}\textbf{36.3} & \cellcolor{oursRow}\textbf{38.6} \\
\midrule
\multicolumn{13}{c}{\textit{MMLU (medical) $\to$ MedMCQA}} \\
\midrule
\multirow{3}{*}{Qwen2.5-14B} & \methbox{methEst}{Est-logistic} & -- & -- & -- & -- & 0.2 & 0.8 & 2.1 & 4.7 & 9.9 & \fail{14.7} & \fail{20.2} \\
 & \methbox{methConf}{WCS} & -- & -- & -- & -- & -- & -- & -- & -- & -- & -- & -- \\
 & \methbox{methOurs}{S\textsuperscript{2}RC} & \cellcolor{oursRow}\textbf{5.8} & \cellcolor{oursRow}\textbf{6.5} & \cellcolor{oursRow}\textbf{9.5} & \cellcolor{oursRow}\textbf{12.4} & \cellcolor{oursRow}\textbf{18.0} & \cellcolor{oursRow}\textbf{26.0} & \cellcolor{oursRow}\textbf{31.4} & \cellcolor{oursRow}\textbf{38.5} & \cellcolor{oursRow}\textbf{46.9} & \cellcolor{oursRow}\textbf{55.4} & \cellcolor{oursRow}\textbf{61.9} \\
\midrule
\multicolumn{13}{c}{\textit{Leave-one-subject-out (target: held-out subject)}} \\
\midrule
\multirow{3}{*}{\shortstack[l]{Qwen2.5-32B\\{\scriptsize MMLU-Pro: biology}}} & \methbox{methEst}{Est-logistic} & -- & -- & 39.7 & 65.1 & 67.7 & 71.2 & 73.1 & 76.2 & 79.3 & 84.9 & 91.7 \\
 & \methbox{methConf}{WCS} & \textbf{49.1} & 53.0 & 56.3 & 57.7 & 59.9 & 63.0 & 64.3 & 65.1 & 66.0 & 66.5 & 66.8 \\
 & \methbox{methOurs}{S\textsuperscript{2}RC} & \cellcolor{oursRow}40.1 & \cellcolor{oursRow}\textbf{58.8} & \cellcolor{oursRow}\textbf{66.4} & \cellcolor{oursRow}\textbf{71.2} & \cellcolor{oursRow}\textbf{74.6} & \cellcolor{oursRow}\textbf{79.2} & \cellcolor{oursRow}\textbf{83.1} & \cellcolor{oursRow}\textbf{86.8} & \cellcolor{oursRow}\textbf{90.5} & \cellcolor{oursRow}\textbf{95.0} & \cellcolor{oursRow}\textbf{98.2} \\
\cmidrule(lr){1-13}
\multirow{3}{*}{\shortstack[l]{Qwen2.5-32B\\{\scriptsize MMLU: formal logic}}} & \methbox{methEst}{Est-logistic} & -- & 1.0 & 2.2 & 5.4 & 6.9 & 10.6 & 15.1 & 19.7 & 25.4 & 31.6 & 37.8 \\
 & \methbox{methConf}{WCS} & 8.7 & 25.0 & 36.5 & 39.8 & 45.3 & 50.1 & 50.8 & 51.1 & 52.1 & 53.4 & 55.8 \\
 & \methbox{methOurs}{S\textsuperscript{2}RC} & \cellcolor{oursRow}\textbf{52.1} & \cellcolor{oursRow}\textbf{54.4} & \cellcolor{oursRow}\textbf{57.0} & \cellcolor{oursRow}\textbf{61.2} & \cellcolor{oursRow}\textbf{63.2} & \cellcolor{oursRow}\textbf{67.4} & \cellcolor{oursRow}\textbf{72.4} & \cellcolor{oursRow}\textbf{76.0} & \cellcolor{oursRow}\textbf{80.4} & \cellcolor{oursRow}\textbf{84.2} & \cellcolor{oursRow}\textbf{91.7} \\
\cmidrule(lr){1-13}
\multirow{3}{*}{\shortstack[l]{Qwen2.5-14B\\{\scriptsize MMLU: public relations}}} & \methbox{methEst}{Est-logistic} & -- & 0.4 & 0.8 & 3.3 & 7.0 & 11.7 & 18.4 & 23.8 & 30.0 & 36.2 & 41.8 \\
 & \methbox{methConf}{WCS} & -- & -- & -- & 0.1 & 2.4 & 11.8 & 23.1 & 30.3 & 33.7 & 39.6 & 47.9 \\
 & \methbox{methOurs}{S\textsuperscript{2}RC} & \cellcolor{oursRow}\textbf{29.9} & \cellcolor{oursRow}\textbf{33.9} & \cellcolor{oursRow}\textbf{37.8} & \cellcolor{oursRow}\textbf{43.5} & \cellcolor{oursRow}\textbf{53.4} & \cellcolor{oursRow}\textbf{60.2} & \cellcolor{oursRow}\textbf{64.1} & \cellcolor{oursRow}\textbf{66.8} & \cellcolor{oursRow}\textbf{72.5} & \cellcolor{oursRow}\textbf{77.4} & \cellcolor{oursRow}\textbf{81.1} \\
\cmidrule(lr){1-13}
\multirow{3}{*}{\shortstack[l]{Qwen2.5-14B\\{\scriptsize MMLU: college CS}}} & \methbox{methEst}{Est-logistic} & -- & -- & 0.2 & 0.3 & 0.6 & 2.2 & 3.8 & 6.3 & 8.5 & 10.5 & 13.7 \\
 & \methbox{methConf}{WCS} & -- & 0.1 & 0.3 & 1.8 & 6.5 & 13.7 & 23.9 & 34.0 & 38.5 & 41.3 & 45.7 \\
 & \methbox{methOurs}{S\textsuperscript{2}RC} & \cellcolor{oursRow}\textbf{17.9} & \cellcolor{oursRow}\textbf{26.0} & \cellcolor{oursRow}\textbf{31.0} & \cellcolor{oursRow}\textbf{39.9} & \cellcolor{oursRow}\textbf{46.8} & \cellcolor{oursRow}\textbf{52.0} & \cellcolor{oursRow}\textbf{55.4} & \cellcolor{oursRow}\textbf{60.9} & \cellcolor{oursRow}\textbf{65.2} & \cellcolor{oursRow}\textbf{70.1} & \cellcolor{oursRow}\textbf{75.9} \\
\cmidrule(lr){1-13}
\multirow{3}{*}{\shortstack[l]{Qwen2.5-7B\\{\scriptsize MMLU: business ethics}}} & \methbox{methEst}{Est-logistic} & -- & -- & -- & -- & -- & -- & -- & -- & -- & -- & -- \\
 & \methbox{methConf}{WCS} & 4.7 & 5.9 & 11.4 & 21.5 & 28.1 & 31.4 & 35.3 & 44.1 & 49.6 & 51.8 & 52.0 \\
 & \methbox{methOurs}{S\textsuperscript{2}RC} & \cellcolor{oursRow}\textbf{24.7} & \cellcolor{oursRow}\textbf{40.2} & \cellcolor{oursRow}\textbf{51.1} & \cellcolor{oursRow}\textbf{54.1} & \cellcolor{oursRow}\textbf{56.3} & \cellcolor{oursRow}\textbf{59.8} & \cellcolor{oursRow}\textbf{66.3} & \cellcolor{oursRow}\textbf{71.5} & \cellcolor{oursRow}\textbf{75.6} & \cellcolor{oursRow}\textbf{79.3} & \cellcolor{oursRow}\textbf{83.7} \\
\cmidrule(lr){1-13}
\multirow{3}{*}{\shortstack[l]{Qwen2.5-7B\\{\scriptsize MMLU: prof.\ accounting}}} & \methbox{methEst}{Est-logistic} & -- & -- & -- & -- & -- & -- & -- & -- & -- & -- & -- \\
 & \methbox{methConf}{WCS} & -- & -- & -- & -- & -- & -- & -- & 0.2 & 2.2 & 10.3 & 23.1 \\
 & \methbox{methOurs}{S\textsuperscript{2}RC} & \cellcolor{oursRow}-- & \cellcolor{oursRow}\textbf{0.6} & \cellcolor{oursRow}\textbf{8.8} & \cellcolor{oursRow}\textbf{14.4} & \cellcolor{oursRow}\textbf{23.0} & \cellcolor{oursRow}\textbf{26.4} & \cellcolor{oursRow}\textbf{29.2} & \cellcolor{oursRow}\textbf{31.3} & \cellcolor{oursRow}\textbf{33.0} & \cellcolor{oursRow}\textbf{37.3} & \cellcolor{oursRow}\textbf{41.4} \\
\bottomrule
\end{tabular}
\end{adjustbox}
\caption{Acceptance (\%) for selected cross-dataset, cross-domain, and held-out subject shifts at the nominal risk level \(\alpha\). Bold marks the highest valid acceptance among deployable methods. A \ding{55} marks FDR above \(\alpha\) in more than 10\% of trials. Acceptance below 0.05\% appears as a dash unless the method fails the risk criterion.}
\label{tab:accept-natural-strict}
\end{table*}

\end{document}